\documentclass{article}

\usepackage{microtype}
\usepackage{graphicx,booktabs,tabularx}
\usepackage{hyperref}

\ifdefined\APAnonymous
  \usepackage{icml2027}
\else
  \usepackage[preprint]{icml2027}
\fi
\usepackage{etoolbox}
\usepackage{amsmath,amssymb}
\usepackage{tikz,pgfplots,placeins}
\pgfplotsset{compat=1.17}
\usetikzlibrary{arrows.meta,positioning}
\definecolor{apFigInk}{HTML}{182B38}
\definecolor{apFigTeal}{HTML}{087E83}
\definecolor{apFigWarm}{HTML}{C75435}
\definecolor{apFigMuted}{HTML}{526674}
\definecolor{apFigLine}{HTML}{D7E1E4}
\definecolor{apFigSoft}{HTML}{EAF5F3}
\tikzset{
  ap figure/.style={font=\sffamily\small,text=apFigInk},
  ap panel/.style={anchor=west,font=\sffamily\small\bfseries,text=apFigInk},
  ap detail/.style={font=\sffamily\footnotesize,text=apFigMuted}
}

\icmltitlerunning{Activation Programming for Reasoning Repair}
\ificmlshowauthors
  \hypersetup{pdfauthor={Hongliang Liu, Hongnian Huang, Tung-Ling Li}}
\fi
\newcommand{\tok}[1]{\texttt{#1}}
\ifdefined\ispreprint
  \hypersetup{pdfsubject={Research preprint}}
  \makeatletter
  \patchcmd{\printAffiliationsAndNotice}
    {\ifdefined\icmlcorrespondingauthor@text
       { }Correspondence to: \icmlcorrespondingauthor@text.
     \else
       {\bf AUTHORERR: Missing \textbackslash{}icmlcorrespondingauthor.}
     \fi}
    {}{}
    {\PackageError{ap-preprint}{Could not omit the correspondence clause}{}}
  \makeatother
\fi
\begin{document}
\twocolumn[
\icmltitle{Activation Programming for Reasoning Repair in Language Models}
\begin{icmlauthorlist}
  \icmlauthor{Hongliang Liu}{independent}
  \icmlauthor{Hongnian Huang}{unm}
  \icmlauthor{Tung-Ling Li}{crusoe}
\end{icmlauthorlist}
\icmlaffiliation{independent}{Independent Researcher, \texttt{phunter.lau@gmail.com}}
\icmlaffiliation{unm}{Department of Mathematics and Statistics, University of New Mexico, \texttt{hnhuang@gmail.com}}
\icmlaffiliation{crusoe}{Crusoe AI, \texttt{tony51307@gmail.com}}
\ifdefined\APAnonymous
  \icmlcorrespondingauthor{Anonymous Author}{anon.email@domain.com}
\fi
\icmlkeywords{Mechanistic interpretability, language models, reasoning}
\vskip 0.3in
]
\printAffiliationsAndNotice{}

\begin{abstract}
A recurring reasoning error can require a different token on each input. \emph{Activation Programming} (AP) uses Output Perturbation Probing to rank neurons by their activation differences after two candidate tokens, weighted by the gradient of the logit gap. AP applies signed offsets one position earlier, before the frozen model chooses. On 48 new SQL schemas, eight fixed offsets raised correct Qwen2.5-Coder queries from seven to 16, compared with 17 when we supplied the required token. To test what the edit changes after the choice, we replay each candidate with and without the edit. On 240 new Tülu SQL requests, copying AP's newline reproduced 21 of 59 repairs. Supplying a single comma-plus-newline token reproduced 54 and gave 165 correct queries overall against 167 for AP. In a separate study of dense steering on 240 MATH problems, testing the native opening as well as the steered one raised the number of problems with a detected grade change from 44 to 72.
\end{abstract}

\section{Introduction}

Reasoning can fail at a choice about which quantity to use, what operation to perform, or when a calculation is complete. Replacing a sentence \cite{bogdan2025anchors} or supplying a token \cite{bigelow2025forking,akgul2026sparse,shen2026decision,sikora2026separating} can redirect the computation. An opening word can reproduce much of a steering effect \cite{sinii2026small}. When the same error calls for different tokens on different inputs, can one intervention on neuron activations repair the underlying choice?

\emph{Activation Programming} (AP) starts from a family of errors. Small gaps between the leading logits in recorded responses suggest positions to test. At the same prefix, we supply the model's preferred token $r$ or a proposed alternative $t$ and compare the completed answers. A difference in task outcomes tells us that the choice matters.

How can we influence that choice? Each MLP neuron contributes one scalar activation to the down projection. \emph{Output Perturbation Probing} (Output PP) measures the difference in each neuron's activation after $t$ and after $r$. One position earlier, at the end of the shared prefix, we measure how sensitive the logit gap ($t$ minus $r$) is to each activation. The signed product of the difference and the sensitivity ranks neurons by how much the change is predicted to favor $t$.

At this \emph{decision state}, AP adds scaled differences as offsets to a few selected activations. The model chooses freely with its weights frozen. For reuse we fix both the offsets and the rule that triggers the edit.

\begin{figure}[!t]
\centering
\includegraphics[width=\linewidth]{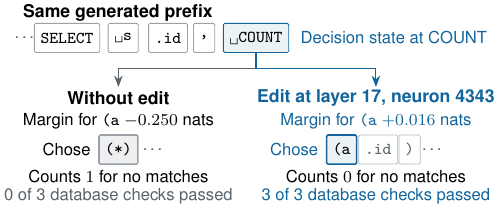}
\caption{One query from our 48-schema SQL test. A left join keeps a row even when a parent has no matching children. At \tok{COUNT} we increased one activation in Qwen2.5-Coder-0.5B-Instruct. The model switched from \tok{(*)} ($r$) to \tok{(a} ($t$), starting the child identifier with alias \tok{a}. Each margin compares \tok{(a} with its strongest rival. Supplying \tok{(a} without the edit reproduced the edited response through EOS. The symbol \tok{\textvisiblespace} marks a space.}
\label{fig:sql-fork}
\end{figure}

Our SQL task asks for the number of matching child records per parent. A left join keeps a row even for a parent with no matches, so \tok{COUNT(*)} returns one instead of zero. Counting non-null child identifiers excludes that row. The first token of the argument depends on the child alias. In Figure~\ref{fig:sql-fork}, Qwen2.5-Coder-0.5B-Instruct preferred $r=\text{\tok{(*)}}$ after \tok{COUNT}. The alias \tok{a} suggested $t=\text{\tok{(a}}$. Increasing only the activation of neuron~4343 in layer~17 raised the margin of $t$ over its strongest rival from $-0.250$ to $+0.016$ nats. The model completed \tok{COUNT(a.id)}, left the rest of the query unchanged and passed all three database tests.

Would the unedited model finish the same way if we supplied AP's choice? Supplying \tok{(a} reproduced the query through the end-of-sequence token (EOS). For a GSM8K birthday problem we fitted a separate edit that switched OLMo~2 7B SFT's opening from $r=\text{\tok{There}}$ to $t=\text{\tok{Iris}}$. Given the same \tok{Iris}, the unedited model counted 17 guests and the edited model counted all 23. One later token substitution reproduced the correct calculation and its reverse restored the error.

When copying succeeds, could the edited model also have solved the problem with its original choice? When copying fails, could a different token have worked on the unedited model? We test both choices on both states and examine other replacements. On Tülu, a comma and a newline together form one token. Supplying it recovered 35 of the 38 SQL repairs missed by copying AP's newline.

We make three contributions.
\begin{enumerate}
\item \textbf{Reusing an edit and protecting correct answers.} On 48 new schemas, eight fixed offsets repaired nine queries across four different first tokens of the count argument. Checking the request protected correct joined-row counts (Sections~\ref{sec:method} and~\ref{sec:shared}).
\item \textbf{Auditing an edit.} We show how to find all losses at the two tested choices from saved grades and selected replays. With a separate dense intervention on MATH, this check found losses on 43 problems against 32 for replaying just the steered opening, at the same number of continuations (Section~\ref{sec:replay}).
\item \textbf{Tracing and repairing later decisions.} Replaying both choices exposed losses even when ordinary decoding gave identical answers. In SQL an earlier edit elicited a missing count so a second edit could correct its argument (Section~\ref{sec:sequential-sql}).
\end{enumerate}

\section{Activation Programming}
\label{sec:method}

\subsection{Finding a decision to test}

Could a different argument repair a query that counts the wrong rows? On our SQL development schemas we supplied Qwen2.5-Coder-0.5B-Instruct with the prefix through \tok{COUNT}. In four queries, replacing just the star argument with a child identifier corrected the counts on all three databases. We then asked how to change the activations at \tok{COUNT} so the model would begin the desired argument on its own.

We hold the model checkpoint and prefix $x$ fixed. The prefix contains the prompt and tokens so far. We denote the greedy next token by $r$ and a proposed alternative by $t$. In Figure~\ref{fig:sql-fork}, $r=\text{\tok{(*)}}$ and the schema suggests $t=\text{\tok{(a}}$. On GSM8K with OLMo~2 7B SFT we proposed a token from ranks two through five within two nats of $r$, without using the answer key (Appendix~\ref{sec:screen-settings}).

The logits at $x$ score the possible next tokens. The model's cache carries context into the rest of the response. In a recorded response we can inspect positions where the two highest scores were close. We test a position by supplying each candidate in turn at the same prefix, letting the model finish and comparing task outcomes. During generation, the trigger has to recognize the decision from the request and current state alone.

\subsection{Selecting neurons and estimating offsets}

Which neurons respond differently to the two tokens? At a given layer, $h(x)$ denotes the vector of MLP activations entering the down projection at the last position of $x$. We number layers and neurons from zero. We append $t$ to one copy of $x$ and $r$ to another. The difference $\Delta h=h(xt)-h(xr)$ compares activations at the two appended tokens. We call it the \emph{donor difference} because it supplies the direction of the edit.

A neuron can respond strongly to a token yet barely influence its selection. We therefore return to $x$, one position earlier, and measure how sensitive the choice is to that neuron. Token $v$ has logit $z_v(x)$ before the edit. The gap between the candidates is $M=z_t(x)-z_r(x)$. Output PP scores neuron $j$ by
\begin{equation}
 s_j=\Delta h_j\,\frac{\partial M}{\partial h_j(x)}.
 \label{eq:pp}
\end{equation}
Output PP retains the signed product in perturbation probing \cite{liu2026pp} and uses the local gradient to estimate the effect on the gap \cite{syed2024attribution,kramar2024atp}. A positive score predicts that a small step along the measured difference will favor $t$ over $r$. That step decreases the activation if both factors are negative. The scores rank neurons. We scale the corresponding activation differences to obtain the offsets.

\paragraph{Choosing offsets for new schemas.}
For each of the four \tok{COUNT} errors, we separately normalized the score vector from Eq.~\ref{eq:pp} and the donor difference to unit length across layers, then averaged each over errors. Among neurons whose donor differences agreed in sign across all four, we kept the 30 highest positive mean scores. We multiplied the corresponding mean differences by 80, a scale chosen after inspecting development repairs (Appendix~\ref{sec:count-fit}).

On 12 separate development schemas, six matching-record requests qualified at the supplied prefix through \tok{COUNT}. We measured the margin of the child argument's first token over its strongest rival, the highest-scoring other token in the vocabulary. To rank each neuron, we added the mean margin gain from its offset alone to the mean drop from removing it from the full set.

We tested the top 1, 2, 4 and 8 neurons under this ranking and the original Output PP ranking. Both sets of eight preserved all four repairs by the full set. Only the eight ranked by margin added a repair, with no losses. We kept their offsets from the full set and froze them with the trigger before testing. The trigger checks for a matching-record request and a prediction of \tok{(*)} after a second-column \tok{COUNT}.

For an offset vector $d$ and down projection $W$, the input-offset norm is $\|d\|_2$ and the projected norm is $\|Wd\|_2$. Layer~17 neuron~4343 ranked fourth by mean Output PP score. Among 20 feasible single neurons tested at equal projected norm, it gave the largest mean margin gain. Figure~\ref{fig:sql-fork} shows this neuron alone at a target projected norm of 1.912.

\paragraph{What stays fixed across inputs?}
For a separate \tok{COALESCE} edit on SQL sums, we took the means of donor differences and gradients over 16 development failures, weighting wordings equally. Multiplying the two means per neuron scores a common direction (Appendix~\ref{sec:co-fit}). On GSM8K we refitted per problem, scaling donor differences for up to 128 layer-3 neurons with the highest positive scores to a projected norm of 12\% of OLMo's clean projection output norm (Appendix~\ref{sec:screen-settings}).

\subsection{Testing repairs and protecting correct answers}
\label{sec:shared-bias}

When the trigger fires, the program adds the signed offsets to the selected activations at the last position of $x$. The weights stay fixed and the decoder chooses freely. Even if $t$ overtakes $r$, a third token can still rank first. On one OLMo problem, $t$ led $r$ by 0.4375 nats but trailed another token by 0.1875 (Appendix~\ref{sec:olmo-screen-results}). We count an outright win only when the margin over the strongest rival is positive. A zero margin means a tie. We then check the completed answer and test requests where the original choice should be preserved.

The \emph{clean} state omits only the edit under test. Both states keep any earlier edits. We compare the edit with two controls on the clean state. In \emph{direct routing} we supply $t$. A \emph{token bias} changes the scores and lets the model choose. For the count argument, both controls use the first token required by the schema.

When the same two tokens compete across requests, we also test a \emph{shared bias} that adds the same vector to the final scores on every request \cite{yuan2026specificity}. A bonus large enough to change one choice can overturn a correct choice elsewhere. We compare how often $t$ wins on requests that need it while preserving the same number of $r$ choices on opposing requests (Appendix~\ref{sec:co-fit}).

\subsection{Causal replay with the same token}
\label{sec:choices}

An edit can change both the next token and the cached state used to continue. To test its effect on the continuation, we supply $r$ to both states and repeat with $t$. In each pair, the visible history and remaining budget match. Each run resumes greedy decoding from its own cache until EOS or the token limit. We call a response that reaches this limit without EOS \emph{capped}. We can also supply a longer span. All supplied tokens count against the budget.

In the GSM8K follow-up, OLMo~2 7B SFT had to count the guests at Iris's birthday. Seven relatives bring 14 children and two other guests attend, giving $7+14+2=23$. We edited 128 layer-3 neurons at the opening. Neuron~4187 had the highest signed score. Bold guest counts mark freely chosen openings (Appendix Table~\ref{tab:iris}).
\[
\begin{array}{lcc}
 & r=\text{\tok{There}} & t=\text{\tok{Iris}}\\
\hline
\text{Clean} & \mathbf{17} & 17\\
\text{Edited} & 16 & \mathbf{23}
\end{array}
\]

\paragraph{What does copying the token explain?}
Let $Q_0$ and $Q_1$ grade the completion after a supplied choice on the clean and edited states, respectively (one for correct, zero otherwise). Write $A=Q_0(r)$, $B=Q_0(t)$, $C=Q_1(r)$ and $D=Q_1(t)$. When AP switches from $r$ to $t$, we can change the token first or apply the edit first \cite{decostanzo2026routes}.
\begin{align}
 D-A &= \underbrace{(B-A)}_{\text{token on clean}}
       + \underbrace{(D-B)}_{\text{edit at }t}\notag\\
     &= \underbrace{(C-A)}_{\text{edit at }r}
       + \underbrace{(D-C)}_{\text{token on edited}}.\label{eq:choice}
\end{align}
Copying \tok{Iris} left the count at 17. Retaining the edit with \tok{There} gave 16. Only the combination gave 23. The grade therefore changed at the second step in either order. Which step gets credit depends on which change we make first.

\paragraph{Does the effect depend on the supplied choice?}
For problem $i$ and choice $b$, let $\Delta_i(b)=Q_{1i}(b)-Q_{0i}(b)$ be the change in grade on retaining the edit. We compare the effects across all $n$ problems, including those where AP freely chose a different token. The interaction is
\[
 I=\frac{1}{n}\sum_{i=1}^n \big[\Delta_i(t)-\Delta_i(r)\big].
\]
For SQL we compare newline ($t$) with comma ($r$). For MATH we use the edited and native nine-token openings, respectively. A problem can contribute even if its grade changes at only one choice.

On OLMo we accept the edited response only if $r$ or $t$ wins outright. If $r$ wins, copying contributes zero and the edit contributes $C-A$. On a tie or third-token win, AP and its copy control return the native response (\emph{fallback}), giving zero for both contributions. We still test $r$ and $t$ separately, comparing token IDs, termination and grades. The effect at a third token remains unknown.

\paragraph{Which replays can reveal a loss?}
A \emph{conditional loss} occurs when the clean state passes and the edited state fails at the same choice. The two indicators are $B(1-D)$ at $t$ and $A(1-C)$ at $r$. With grades $A$ and $D$ saved, we need $B$ only if $D$ failed and $C$ only if $A$ passed. This determines both loss indicators exactly for fixed binary grades. Finding every gain or estimating the interaction can require the skipped continuations (Appendix~\ref{sec:brief-write-audit}).

\paragraph{Tracing later decisions.}
When the responses diverge, we replay the edited response on the clean state and then reverse their roles \cite{sikora2026separating}. At each disagreement we supply the recorded token (an \emph{override}). A separate copy finishes freely, showing what would happen if we stopped intervening there. The running replay continues along the recorded history. We check whether the substitutions reproduce the grade or the exact token sequence through EOS. They establish sufficiency on this recorded path. Other paths may reach the same answer (Appendix Algorithm~\ref{alg:replay}).

If the model skips \tok{COUNT}, it never reaches the point where the argument edit applies. For successive edits we therefore record whether the model reaches each decision, which token it chooses there and which completed answers improve or deteriorate.

\section{Repairing recurring errors with activation edits}
\label{sec:shared}

On 48 new SQL schemas, the same eight offsets repaired nine queries across four different tokens that began the count argument. On GSM8K we reused the fitting procedure and chose the neurons and offsets anew for each problem. We measured repairs and losses against the model's unassisted (native) responses on each complete panel.

\subsection{Finding a decision worth editing}

We recorded the model's choices and leading scores on development examples. When the model counts the wrong rows, the argument after \tok{COUNT} is a natural place to look. When the position is unclear, how well do small gaps between the two highest scores identify a useful intervention? We test one alternative at a time at the recorded prefix. A better answer after the model finishes identifies a choice worth trying to change.

\paragraph{Which alternatives should we try first?}
With edits enabled for the comma and count argument, Qwen2.5-Coder-0.5B-Instruct returned 174 completed but incorrect queries on 576 aggregate SQL requests we wrote for development. We retrospectively ranked substitutions on those errors. Trying the smallest gap first repaired 25.9\% (45/174), compared with 20.1\% (35) for the most probable alternative and 8.6\% (15) for the earliest eligible position. In four trials per error the gap and probability rankings found 83 and 82 repairs, and at eight they found 114 and 117.

A separate archive covered one-table SQL, two-table SQL, word problems and sentence-to-JSON conversion, with 240 requests per task and checkpoint. The earliest position gave more first-trial repairs than the smallest gap on all three checkpoints. At eight trials, ranking by gap led on Qwen2.5-Coder and OLMo~2 1B and narrowly trailed on Qwen2.5-1.5B (Appendix~\ref{sec:repair-shortlist-audit}).

On GSM8K we asked a separate retrospective question. After we supplied $r$ to both states, did small gaps predict where the continuations would first differ? On 84 original and 96 follow-up problems with OLMo~2 7B SFT, the four smallest gaps per clean trace covered all 44 first divergences using 4.6\% of logged positions. On the 96 follow-up problems with Tülu~3 8B SFT they covered 23 of 26 (Appendix~\ref{sec:ap-closeout-cost}). Only the completed responses tell us whether the disagreement matters.

\paragraph{From examples to a trigger.}
These rankings tell us where to look in a recorded response. During generation the program must recognize the decision before the answer is available. For SQL counts, Output PP compared the first tokens of alternative arguments to identify which activations to change at \tok{COUNT} (Eq.~\ref{eq:pp}). We fitted 30 offsets on four errors, selected eight on 12 other development schemas and fixed their values and the trigger. We required the phrase \emph{matching child records} without \emph{joined rows}. On these requests we applied the edit once if the model predicted \tok{(*)} after a bare second-column \tok{COUNT}. Otherwise we kept the native response (Appendix~\ref{sec:count-fit}).

\subsection{Repairs and reuse on fresh inputs}

\paragraph{Reaching the count and repairing the query.}
On 48 new SQL schemas (12 per familiar instruction template), we added the same eight offsets to MLP neuron activations whenever the trigger fired at \tok{COUNT}. With weights frozen, Qwen2.5-Coder-0.5B-Instruct \cite{hui2024qwencoder} chose the next token and finished the query freely. Only the two controls used the schema's required first token, either supplying it or raising its logit.

Correct execution required EOS within 96 tokens and the right ordered rows on three databases. Correct queries rose from 7/48 to 16/48 with AP and to 17/48 with either direct supply or a logit bonus (Table~\ref{tab:decision-summary}). AP preserved all seven and repaired nine, a gain of 18.8 percentage points (descriptive 95\% paired bootstrap interval over schemas $[8.3,31.3]$).

\begin{table}[!ht]
\centering\small
\setlength{\tabcolsep}{2pt}
\caption{Correct SQL executions and coherent GSM8K solutions, including missed triggers and fallbacks. Both require EOS. SQL must return the right rows on three databases. A coherent solution gives an explicit correct answer with no unresolved material error in the reasoning. We supply the schema's required token or OLMo's proposal, add a fixed bonus to the required SQL token, or copy AP's choice on the clean state. Rates give percentages (counts). Gains and losses compare AP with native decoding.}
\label{tab:decision-summary}
\label{tab:olmo-summary}
\begin{tabular*}{\linewidth}{@{\extracolsep{\fill}}lrrr@{}}
\toprule
 & SQL & \multicolumn{2}{c}{GSM8K, OLMo~2 7B SFT}\\
\cmidrule(lr){2-2}\cmidrule(lr){3-4}
AP reused & Offsets & \multicolumn{2}{c}{Fitting procedure}\\
Policy & Count (48) & Original (96) & Follow-up (96)\\
\midrule
Native & 14.6\% (7) & 77.1\% (74) & 80.2\% (77)\\
AP & 33.3\% (16) & 77.1\% (74) & 85.4\% (82)\\
Supply proposal & 35.4\% (17) & 80.2\% (77) & 81.2\% (78)\\
Boost SQL token & 35.4\% (17) & --- & ---\\
Copy AP's token & --- & 77.1\% (74) & 83.3\% (80)\\
\midrule
AP gains / losses & 9 / 0 & 2 / 2 & 6 / 1\\
\bottomrule
\end{tabular*}
\end{table}

Only 14 of 41 errors triggered the edit. The detector missed \tok{COUNT} in 18 responses that began with prose and reached the token limit. On nine other errors it found the site but the model predicted a different argument. Two of four templates accounted for all nine repairs. On a third the detector missed all 12 counts. Supplying the prefix through \tok{COUNT} gave 12 correct with AP and one without (Appendix Table~\ref{tab:templates}).

\begin{figure}[!t]
\centering
\begin{tikzpicture}
\begin{axis}[
  width=\linewidth,height=4.55cm,
  xmin=-1.06,xmax=0.13,ymin=-1.06,ymax=1.49,
  xtick={-1,-0.5,0},ytick={-1,-0.5,0,0.5,1},
  axis line style={apFigMuted},tick style={apFigMuted},
  tick label style={font=\footnotesize},label style={font=\footnotesize},
  xlabel={Margin before edit (nats)},ylabel={Margin after edit (nats)},
  legend style={font=\footnotesize,draw=none,fill=none,
    at={(0.025,0.97)},anchor=north west,cells={anchor=west},
    inner xsep=1pt,inner ysep=1pt},
]
\addplot[apFigLine,thick,forget plot] coordinates {(-1.06,0) (0.13,0)};
\addplot[apFigLine,thick,forget plot] coordinates {(0,-1.06) (0,1.49)};
\addplot[apFigMuted,densely dashed,forget plot] coordinates {(-1.06,-1.06) (0.13,0.13)};
\input{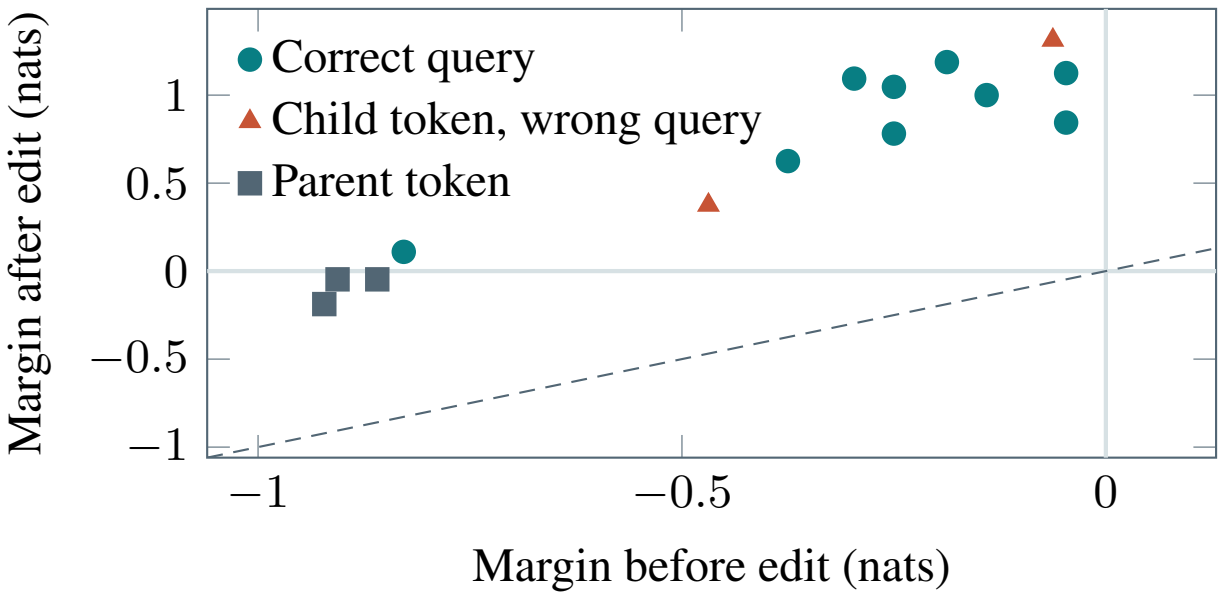}
\end{axis}
\end{tikzpicture}
\caption{Of 48 SQL count requests on new schemas, 14 errors triggered the eight-neuron edit in Qwen2.5-Coder-0.5B-Instruct. Each point compares the first token of the child argument with its strongest rival before and after the edit. All margins increased (above the diagonal). The child token ranked first in 11 cases (above zero). Nine queries executed correctly and two reversed the join.}
\label{fig:sql-paired-margins}
\end{figure}

At all 14 eligible sites the first token of the child argument gained 0.734--1.391 nats in margin over its strongest rival (median 1.016, Figure~\ref{fig:sql-paired-margins}). Three queries began the argument with the parent alias. The other 11 began with one of four tokens for child aliases. All four appeared in development, three in the fitting errors. Nine of those 11 queries executed correctly and two reversed the join. Supplying the required token recovered all nine repairs, seven token for token through EOS, and solved one more. The fixed bonus used the median margin shift on development requests.

\paragraph{Reusing offsets or refitting on new inputs.}
On these 48 schemas, layer~17 neuron~4343 alone repaired six queries. The selected eight repaired nine and the full 30 repaired seven. Median realized projected norms were 1.912 for one neuron, 10.038 for eight and 14.377 for 30. One of three random subsets of eight from the fitted 30 matched all 48 grades of the selected eight (Appendix Table~\ref{tab:count}).

We also fitted eight offsets on Tülu~3 8B SFT and reused them unchanged on 240 new two-column SQL requests (Section~\ref{sec:tulu-new}). In separate searches we selected new neurons and offsets for each checkpoint and decision on Tülu and OLMo~2 7B Instruct. On all three plain SQL tasks with opposing goals, the OLMo search selected a difference of mean gradients over pooled Output PP. This Instruct checkpoint differs from the SFT model used for arithmetic (Appendix~\ref{sec:larger-search}, rules D and C2).

On WikiSQL \cite{zhong2017seq2sql}, we kept a separate set of 30 neuron locations fixed in Qwen2.5-Coder-0.5B-Instruct. A rule proposed a column digit from the question and schema, and we recomputed the gradient for each proposal. Among the 0.7\% (116/15,878) of queries that qualified retrospectively, the edit repaired 29 and spoiled three. Supplying the digit repaired 40 and spoiled three. On 24 separate cases with altered tables, locations chosen by PP or by gradients each gave six repairs and supplying the digit gave 11 (Appendix~\ref{sec:wikisql-altered}).

\paragraph{Token scores and completed solutions.}
\phantomsection\label{sec:screen}\ignorespaces
Could a plausible alternative improve a calculation when the right next token was unknown? We reused the fitting procedure with OLMo~2 7B SFT \cite{olmo2025two} on two disjoint panels of 96 GSM8K training problems \cite{cobbe2021gsm8k}, one problem per family. Both panels were held out of AP development. OLMo saw GSM8K during mid-training.

Without the answer key, we proposed a token from ranks two through five within two nats of the winner at the opening or first eligible later position. For each problem, Output PP selected up to 128 layer-3 neurons. We scaled the offsets to a projected norm of 12\% of the clean projection output norm. Two model sessions per panel graded responses with policy identities masked. \emph{Coherent success} required EOS, an explicit correct answer and reasoning without unresolved material errors.

On the original panel AP raised the proposal's margin 95 times (26 outright wins, three ties), yet coherent success stayed at 74/96 (Table~\ref{tab:olmo-summary}). With the best of three random directions matched to AP's neurons and projected norm, the proposal ranked first outright three times. With offsets from the gradient, it won 38 times on the same neurons and 49 on neurons ranked by the gradient. Coherence comparisons with these gradients covered only the first 32 original problems (Appendix Table~\ref{tab:margin-controls}).

On the 26 problems where AP switched to the proposal, supplying it on the clean state helped twice and harmed twice. Waiting until the first eligible later position to supply a proposal gave 79 coherent solutions across the panel. None of the three prespecified comparisons qualified for confirmation (Appendix~\ref{sec:olmo-screen-results}).

On the follow-up, AP gained six coherent solutions and lost one under the archived grades, raising the count from 77 to 82 (Table~\ref{tab:olmo-summary}). Supplying the proposal repaired 12 errors but spoiled 11 solutions. The three matched random edits solved 78, 77 and 79 problems (Appendix~\ref{sec:olmo-screen-results}).

When we supplied $r$ and $t$ in separate runs, the number of follow-up families with at least one coherent solution fell from 89 to 87. One family gained a successful continuation and three lost their only one. Substituting the human reader's first grades on selected responses left this count tied at 89 (Appendix~\ref{sec:olmo-targeted-review}).

On the same 96 follow-up problems, numerical key matches through EOS rose from 76 to 83 on OLMo. Tülu~3 8B SFT used its own prefixes, proposals and offsets. No proposal won outright, yet key matches rose from 74 to 78. Asked the price per steak knife in two four-knife sets costing \$80 per set, Tülu kept $r=\text{\tok{The}}$ over $t=\text{\tok{Elizabeth}}$ but divided \$160 by eight after the edit, correcting \$80 to \$20 per knife (Appendix~\ref{sec:tulu-x1}).

\subsection{Protecting correct answers}
\label{sec:shared-roles}

An edit can apply to the wrong request or favor the same digit after its quantity changes roles. Even when the model chooses the right token, a later choice can go wrong (Table~\ref{tab:protect-correct}).

\begin{table}[!ht]
\centering\small
\setlength{\tabcolsep}{2pt}
\caption{Repairs among initially wrong answers and losses among initially correct ones. SQL includes missed triggers. The rule checks the request. Digit and operator tests measure repairs on selected errors in sums of two terms and losses on controls requiring all three. Role exchange uses matched supplied prefixes. Matched bias reproduces the change in the score gap.}
\label{tab:protect-correct}
\begin{tabular*}{\linewidth}{@{\extracolsep{\fill}}llrr@{}}
\toprule
Test & Intervention & Repairs & Losses\\
\midrule
Joined rows & One neuron, rule off & 0/22 & 0/26\\
            & Eight neurons, rule off & 0/22 & 23/26\\
            & Eight neurons, rule on & 0/22 & 0/26\\
SQL library & AP, rule off & 11/42 & 16/54\\
            & AP, rule on & 3/42 & 0/54\\
\midrule
Digit & AP & 3/27 & 8/26\\
Role exchange & AP or matched bias & 0/16 & 6/32\\
              & Supply required digit & 6/16 & 0/32\\
Operator & AP & 1/7 & 1/19\\
         & Matched bias & 1/7 & 0/19\\
         & Supply required operator & 7/7 & 0/19\\
\bottomrule
\end{tabular*}
\end{table}

\paragraph{Checking the request.}
On the same 48 schemas we also asked Qwen2.5-Coder-0.5B-Instruct to count all joined rows. With the phrase check off, layer~17 neuron~4343 alone repaired six counts of matching children and preserved all 26 correct joined-row responses token for token. The eight offsets repaired nine matching counts but spoiled 23 of the 26 correct responses, including all six paired with the single neuron's repairs. Neuron selection and strength varied together (median projected norms 1.912 and 10.038). The phrase check withheld the eight offsets on all 48 joined-row requests (Appendix~\ref{sec:count-fit}).

How many repairs did the phrase check miss? On eight new schemas we wrote six wordings for each type of count. We required EOS within 96 tokens and the correct ordered rows on four SQLite databases. Only eight of 48 requests for matching children contained \emph{matching child records}. Just two of those reached an eligible \tok{COUNT}. Native decoding and AP with the check each gave 33.3\% correct (16/48).

We then used the study's intent labels in place of the phrase check, leaving the prompts unchanged. Applying the same eight offsets at all 17 eligible matching counts and keeping native responses elsewhere raised correct execution to 54.2\% (26/48). The phrase check missed all ten repairs. One repaired query passed despite using the same alias for both tables. A fixed bonus to the child argument's first token and a per-query gradient edit of matched projected norm each gave 58.3\% (28/48). Supplying that token gave 60.4\% (29/48). Both the phrase check and the intent labels protected all 36 correct joined-row queries. Without either check, AP preserved 12.

For a library of eight edits on 96 separate SQL requests, checking the request prevented 16 losses at the cost of eight repairs, raising correct execution from 49 to 57. None of ten candidate edits fired on 1,199 unrelated requests (Appendix~\ref{sec:sql-library-damage}).

\paragraph{Exchanging operand roles.}
We wrote 12 new story templates with eight number sets each. For each set we asked Qwen3.5-2B \cite{qwen2026small} to sum two of three quantities and, separately, all three (96 pairs, 192 responses). Correct equations used exactly the required terms, gave the right total and reached EOS.

We retrospectively selected 27 of 96 subset answers with correct arithmetic but an unwanted first or middle term. We proposed replacing its first digit with that of a missing term. A publisher accepted 301 manuscripts outright and 689 after revision but declined 380. After \tok{301 +}, changing $r=\text{\tok{3}}$ to $t=\text{\tok{6}}$ replaced $301+380+689=1370$ with $301+689=990$.

From five development errors we estimated offsets for eight layer-22 neurons, including neuron~2904, at input-offset norm 64. AP and a bias matching the change in the score gap repaired the same three of ten middle-term errors and none of 17 first-term errors. Recomputing the gradient on those neurons repaired ten and supplying the digit repaired 19 (Appendix~\ref{sec:operand-fit}).

When the edit changed the next token, the model always chose \tok{5} or \tok{6}. Of these 11 choices, four were the proposed digit $t$ and seven were a third token. We lack clean replays at those third tokens.

Would the same offsets follow a quantity's role? In 24 new pairs we exchanged which quantity belonged in the sum, kept the numbers in order and supplied the first operand and plus sign. A publisher accepted 895 manuscripts and either accepted or declined 519 more. Even when the publisher declined them, AP raised the gap of \tok{5} over \tok{3} by 4.20 nats, changing $895+376$ to $895+519+376$.

\begin{figure}[t]
\centering
\includegraphics[width=\linewidth]{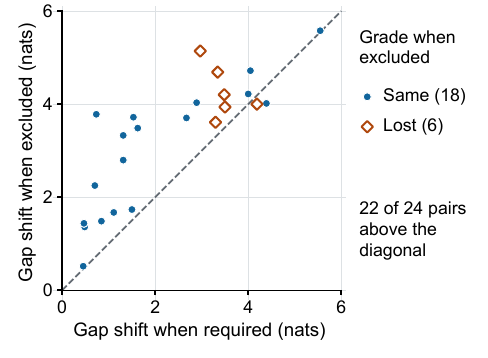}
\caption{Exchanging operand roles on Qwen3.5-2B. Each point pairs two requests with the same numbers (24 authored pairs, two per construction). The sum requires a quantity in one request and excludes it in the other. After we supplied the first operand and plus sign, the same eight-neuron edit raised that quantity's first digit (\tok{5} or \tok{6}) relative to \tok{3} or \tok{8} in both roles. Above the diagonal the shift was larger on exclusions. Open diamonds mark the six correct equations lost on exclusions.}
\label{fig:role-swap}
\end{figure}

In every pair the edit favored the same digit in both roles (Figure~\ref{fig:role-swap}). The median shift was 2.15 nats when the term was required and 3.71 when excluded. Correct equations fell from 32 to 26 of 48, with all six losses on exclusions. Matched bias reproduced all 48 edited responses through EOS. Supplying the required digit solved 38 (Appendix~\ref{sec:role}). The digit alone cannot tell the trigger whether its quantity belongs in the sum.

\paragraph{A later error after the right operator.}
In a separate test, Qwen3.5-2B added a third term after two correct terms on seven of 24 fresh subset questions. Supplying \tok{=} repaired all seven. AP repaired one error, the only eligible case outside the development templates. Asked for paid invoices, the model added 301 unpaid invoices to $957+587$. At projected norm 2, an edit to eight layer-12 neurons, including neuron~1418, changed $r=\text{\tok{+}}$ to $t=\text{\tok{=}}$. The model answered 1,544. Matched bias reproduced the repair. On all 19 correct all-term controls, AP and bias kept \tok{+}, yet AP spoiled one total (Appendix~\ref{sec:late-sum}). Section~\ref{sec:replay} traces the loss.

\section{Auditing repairs and reaching later decisions}
\label{sec:replay}

Which repairs can we reproduce by supplying a token? We test a sparse AP edit on SQL and apply the same audit to a dense intervention on MATH. We then trace later decisions in arithmetic and SQL.

\subsection{Tracing the effect of one edit}

\paragraph{Holding the separator fixed.}
\phantomsection\label{sec:tulu-new}\ignorespaces
On Tülu~3 8B SFT \cite{lambert2024tulu,allenai2024tulusft} we reused eight layer-17 offsets from a study of 56 selected requests for two sorted columns. At the first predicted comma ($r$), we proposed a newline ($t$). We kept all 240 new requests across 40 new wordings and six new schemas. On 218 the comma separated \tok{SELECT} columns. On 22 it first appeared in \tok{ORDER BY} and all five conditions in Table~\ref{tab:tulu-new} failed.

\begin{table}[!ht]
\centering\small
\setlength{\tabcolsep}{2pt}
\caption{Tülu on 240 new requests. Correct queries returned the required ordered rows on 44 databases. Each row holds the separator fixed. We reused a state's free response when it chose that separator. Gains and losses compare each row with the native comma. Comma plus newline is one token.}
\label{tab:tulu-new}
\begin{tabular*}{\linewidth}{@{\extracolsep{\fill}}llrrr@{}}
\toprule
State & Separator & Correct & \shortstack[r]{Gains vs.\\native} & \shortstack[r]{Losses vs.\\native}\\
\midrule
Clean & Native comma & 47.5\% (114) & --- & ---\\
Edited & Comma & 45.0\% (108) & 1 & 7\\
Clean & Newline & 30.4\% (73) & 21 & 62\\
Edited & Newline & 69.6\% (167) & 59 & 6\\
Clean & Comma plus newline & 68.8\% (165) & 54 & 3\\
\bottomrule
\end{tabular*}
\end{table}

Given the same newline, retaining the edit raised correct queries from 73 to 167 (95 gains, one loss). Given the same comma, it lowered the count from 114 to 108 (one gain, seven losses). The newline effect minus the comma effect was $+41.67$ percentage points (descriptive paired 95\% interval over wordings $[30.83,52.50]$). On four requests the edit helped after a newline and hurt after a comma.

Asked for plant names and heights, the clean model went straight from \tok{SELECT name} and a supplied newline to \tok{FROM plants}. The edited model first added \tok{, height}. The native comma already gave the correct query. Given that comma, the edited model added \tok{WHERE tip IS NOT NULL}, excluding eight of 16 plants on one database.

Of 95 gains after newline, 93 corrected one-column queries. In these cases the first free token changed from \tok{FROM} to whitespace. A comma and the second column followed. The edit restored 55 native successes and repaired 38 native errors. The other two gains restored native successes and first differed at the fifth free token.

\paragraph{What can a different separator recover?}
Free AP chose newline 230 times, comma seven times and \tok{\textvisiblespace ASC} three times. Its grades matched those with newline fixed on all 240. Supplying a single comma-plus-newline token on the clean state gave 165 correct queries against 167 for free AP. AP gained seven and lost five against this prespecified control ($+0.83$ points, $[-3.33,5.42]$). We lack a replay of the joint token on the edited state.

All 59 repairs by free AP began the continuation with a newline. We retrospectively compared the clean alternatives on these same requests. Copying the newline reproduced 21 repairs. The joint token recovered 35 of the 38 it missed and lost two of the 21, bringing the count to 54. Thus a failed copy can leave a useful alternative untested (Appendix~\ref{sec:tulu-sql}).

\paragraph{Holding nine opening tokens fixed.}
On 240 MATH problems, comparing states after the steered opening revealed 44 problems with a grade change. Testing the native opening as well raised the count to 72. The additional 28 comprised 18 gains and ten losses. We required a correct boxed answer and EOS within 4,096 tokens.

This separate adaptation of Brief Write \cite{wu2026briefwrite} used a dense contrast vector on Qwen3-1.7B \cite{yang2025qwen3}. We added it to the output of block~7 at the last prompt position and first eight reply positions, at 0.8 times the median normal-state norm. We used level 4--5 MATH training problems with integer keys \cite{hendrycks2021math}. We inspected the first 160 before running the last 80. The paired analysis is exploratory. Neither registered hypothesis was supported.

On the last 80, we also tested a norm-matched random vector at the same two openings. The second comparison added eight detections for each vector, from 14 to 22 for the contrast and 13 to 21 for the random direction. The audit exposed changes under both interventions.

\begin{table}[!ht]
\centering\small
\setlength{\tabcolsep}{3pt}
\caption{Which change alone reproduced a repair? Each column partitions free repairs ($A=0,D=1$) by the grades of two replays. Copy supplies the steered choice on the clean state ($B$). Restore keeps the edit with the native choice ($C$). We compare task grades.}
\label{tab:paired-repairs}
\begin{tabular*}{\linewidth}{@{\extracolsep{\fill}}lcrr@{}}
\toprule
Successful replay & $(B,C)$ & Tülu SQL & MATH\\
\midrule
Copy only & $(1,0)$ & 20 & 6\\
Restore only & $(0,1)$ & 0 & 3\\
Either alone & $(1,1)$ & 1 & 9\\
Neither alone & $(0,0)$ & 38 & 6\\
\midrule
Free repairs & & 59 & 24\\
\bottomrule
\end{tabular*}
\end{table}

\paragraph{Was the copied opening necessary?}
Both free MATH runs solved 142 problems, with 24 repairs and 24 regressions. Copying the steered opening reproduced 15 repairs (Table~\ref{tab:paired-repairs}). On nine of those 15 the edited model also succeeded with the native opening restored. The steered opening sufficed on the clean state, yet the edited model could solve those nine without it. Among the six repairs missed by both replays, three succeeded on the clean state with a third opening generated by a random intervention (Appendix~\ref{sec:brief-write-audit}).

\paragraph{How many losses would one replay miss?}
At the steered MATH opening, retaining the edit spoiled 32 correct answers. At either opening we found losses on 43 problems. The extra 11 include the ten losses above and one problem where the edit helped at the steered opening. On Tülu, adding the comma comparison to newline raised the count of requests with any grade change from 96 to 100 and those with a loss from one to eight.

Given the two free MATH grades per problem, replaying the steered opening on every clean state took 240 continuations to find the 32 losses. Checking both openings selectively (Section~\ref{sec:choices}) found all 43 affected problems in 240 continuations. Checking only possible losses at the steered opening took 98. Finding the additional 11 cost 114,446 generated suffix tokens over that cheaper check (Appendix Table~\ref{tab:loss-cost}).

\paragraph{How much depends on finishing?}
Retaining the dense edit raised correct MATH completions from 142 to 153 at the native opening and lowered them from 162 to 142 at the steered opening. The interaction was $-12.92$ percentage points (paired 95\% interval $[-20.00,-5.83]$). The interval for the native-opening effect alone included zero. At the steered opening, 28 of the 32 losses reached the token limit. Even among the 143 problems where all four runs finished, testing the native opening raised the number with a grade change from 15 to 30.

We reopened all 174 capped responses for up to 40 natural tokens or eight cue tokens and up to 32 generated tokens. With EOS required, the cue shifted the interaction from $-12.92$ to $-9.17$ points. Crediting the last complete box regardless of EOS gave a shift from $-7.92$ to $+0.83$. On the edited state with its own opening, five of 30 responses with newly correct boxes reached EOS. On the last 80 problems both vectors showed a $+7.50$-point shift under last-box scoring (Appendix Table~\ref{tab:math-matched-continuation}).

\paragraph{Which later choice changed the answer?}
On the 96-problem GSM8K follow-up with OLMo~2 7B SFT, copying AP's choice on the clean state sufficed for three of the six repairs (Table~\ref{tab:olmo-summary}). On two others AP kept $r$ and repaired the continuation. Supplying $t$ on the clean state also worked. Of the six repairs, only Iris's birthday problem went unsolved after both clean choices.

Holding AP's choices and fallbacks fixed gave 80 coherent solutions on the clean state, 82 with AP and 80, 80 and 81 with three matched random edits. AP gained three and lost one against clean copy. Each gain also occurred under at least one random edit. When the random edits chose freely under the same fallback rule they solved 78, 77 and 79 (Appendix~\ref{sec:olmo-screen-results}).

Given $t=\text{\tok{Iris}}$, both states added three uncles and four aunts to get $3+4=7$. The clean model continued \emph{of her parents' siblings}, omitted those seven adults and counted 17 guests. The edited model continued \emph{aunts and uncles} and counted $7+14+2=23$. Replacing \tok{\textvisiblespace of} with \tok{\textvisiblespace a}, the start of \tok{aunts}, reproduced the entire 116-token edited solution on the clean state. The reverse substitution restored the 88-token error. From the free clean response we needed two substitutions, beginning with $t$ in place of $r=\text{\tok{There}}$. Two of three matched random edits also reproduced the solution given \tok{Iris}. All three freely chose \tok{There} and failed (Appendix~\ref{sec:partial-replay}).

On one of the 19 correct all-term controls in our Qwen3.5-2B operator test (Section~\ref{sec:shared-roles}), AP and matched bias gave $r=\text{\tok{+}}$ the same 6.0625-nat lead over $t=\text{\tok{=}}$. Both matched the clean equation through \tok{429 + 868 + 649 =}. Seven tokens after the edit, the edited model emitted \tok{2} in place of \tok{1}. Supplying \tok{2} on the clean state reproduced 2,946. Supplying \tok{1} on the edited state restored 1,946. Each swap reproduced the opposite response through EOS (Appendix Table~\ref{tab:qwen-digit}).

\paragraph{What did testing the other token reveal?}
\phantomsection\label{sec:fixed-action}\ignorespaces
On the OLMo follow-up, coherent success differed between states on four of 96 problems when we supplied AP's choice and seven when we tested both choices under the archived BF16 grades. The three additional changes were losses after the unchosen proposal, two despite identical free responses. Both tests found the same two changes on the original panel.

A pyramid stands $500+20$ feet tall and its width exceeds its height by 234 feet. Asked for their sum, both states chose $r=\text{\tok{+}}$ after \tok{500}, doubled the height for the width and gave identical responses ending in 1,560. Given $t=\text{\tok{feet}}$, the clean model added $520+754=1{,}274$ and the edited model added $500+520=1{,}020$. All three random edits preserved the correct sum.

With FP32 arithmetic on BF16 weights the pyramid answer remained wrong (1,040). Matched FP32 prefill removed the minibus loss. One human and four model sessions confirmed both BF16 losses under masking. Three confirmed a third, an inconsistent calculation with the right final number. Testing both tokens revealed changes in coherent success on 7/96 families with AP and 6/96 with the first matched random edit. The one-sided 95\% upper bound on the difference was 8.61 percentage points. It exceeded the prespecified five-point limit under every grading pass, leaving the registered comparison unresolved (Appendix~\ref{sec:olmo-screen-results}).

\begin{figure}[!t]
\centering
\includegraphics[width=\linewidth]{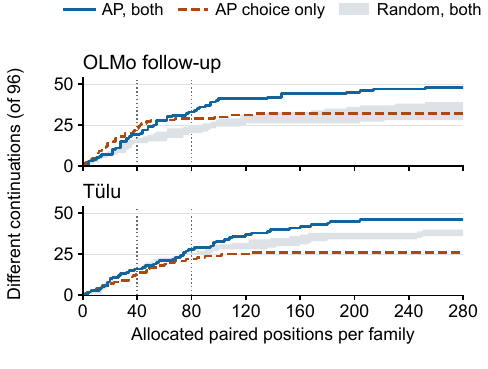}
\caption{Problems with different tokens or termination after we supplied the same token with and without an edit. OLMo~2 7B SFT and Tülu~3 8B SFT used the same 96 follow-up GSM8K training questions, one per family. Each paired position compares one generated step in the two runs. Testing AP's choice alone uses the full budget for that token and counts no difference on fallback. Testing both tokens splits the budget equally, rounding down, and counts each family once if either comparison differs. Unused positions stay unspent. Shading spans three random directions on AP's neurons at matched projected norm, each tested on both tokens. Dotted lines mark 40 and 80 paired positions.}
\label{fig:two-choice-audit}
\end{figure}

\paragraph{How far do we need to follow the continuation?}
Across both OLMo GSM8K panels, supplying two tokens per problem in separate runs gave 384 clean--edited pairs. The first freely generated token agreed in all 384. Later text or termination differed in 96 pairs and coherent grades in nine. On the follow-up we allowed 40 paired positions per problem, each comparing one generated step in both runs. Using all 40 for AP's choice exposed text or termination differences on 23 problems. Splitting them between both choices exposed 19. At 80 positions the counts were 29 and 33. Full replay gave 32 and 48 (Figure~\ref{fig:two-choice-audit}).

Reusing saved responses on these 192 problems, we tested AP's choice and the proposal. This recovered all nine archived grade changes with 15.2\% fewer additional generated tokens than the full comparison (Appendix~\ref{sec:ap-closeout-cost}).

\paragraph{When a correct start still fails execution.}
\phantomsection\label{sec:co-main}\ignorespaces
When a sum over no matches should return zero, \tok{COALESCE} can wrap \tok{SUM}. On the original 88 SQL requests, Qwen2.5-Coder-0.5B-Instruct preferred $r=\text{\tok{SUM}}$ and we proposed $t=\text{\tok{CO}}$. We used 32 layer-13 neurons, including neuron~1304, at twice the median projection output norm on the fitting requests. We kept these offsets fixed for 120 additional requests. Both panels kept the earlier comma edit active (Section~\ref{sec:sequential-sql}).

\begin{table}[!ht]
\centering\small
\setlength{\tabcolsep}{2pt}
\caption{Qwen2.5-Coder on sums over empty groups. The base program keeps the earlier comma edit enabled. We count \tok{CO} choices when the requested sum is zero and \tok{SUM} choices when it is \tok{NULL}. In each panel the shared bias preserves as many \tok{SUM} choices as AP. Copying supplies AP's token on the base state. Execution requires EOS and correct results on 204 databases.}
\label{tab:co-replay}
\begin{tabular*}{\linewidth}{@{\extracolsep{\fill}}lrrrr@{}}
\toprule
& \multicolumn{2}{c}{Next token} & \multicolumn{2}{c}{Correct execution}\\
\cmidrule(lr){2-3}\cmidrule(lr){4-5}
Policy & \shortstack[r]{\tok{CO} for\\zero} & \shortstack[r]{\tok{SUM} for\\\tok{NULL}} & Zero & \tok{NULL}\\
\midrule
\multicolumn{5}{@{}l}{Original 88 requests (60 for zero, 28 for \tok{NULL})}\\
Base & 0 & 28 & 0 & 28\\
Bias & 31 & 14 & 26 & 14\\
Copy AP's token & 54 & 14 & 49 & 14\\
AP & 54 & 14 & 45 & 14\\
\midrule
\multicolumn{5}{@{}l}{Additional 120 requests (60 for zero, 60 for \tok{NULL})}\\
Base & 0 & 58 & 0 & 55\\
Bias & 53 & 6 & 47 & 6\\
Copy AP's token & 54 & 6 & 48 & 5\\
AP & 54 & 6 & 40 & 5\\
\bottomrule
\end{tabular*}
\end{table}

For the same number of preserved \tok{SUM} choices, AP elicited \tok{CO} on 23 more requests than the best shared bias on the retrospective panel and one more on the additional panel (Table~\ref{tab:co-replay}). Only four of the six preserved \tok{SUM} choices coincided on the latter panel. With AP's token held fixed, continuing from the edited state instead of the base state reduced correct executions from 63 to 59 of 88 and from 53 to 45 of 120. On the latter panel bias also gave 53 and the base program gave 55. Among requests for zero, AP gained one over copying and lost nine. All nine losses omitted \tok{SUM}, applying \tok{COALESCE} to individual amounts (Appendix~\ref{sec:co-fit}).

How much text suffices? In a separate Qwen2.5-Coder-0.5B-Instruct archive, we selected 25 queries where an edit preserved \tok{COUNT} but changed its argument. We supplied each of the two observed arguments through its closing parenthesis. All 50 request--argument pairs had identical execution grades on the base and both edited states. Only 14 continuations from the layer-8 state matched the base text and termination exactly (Appendix~\ref{sec:count-span}).

\subsection{Reaching a second decision}
\label{sec:sequential-sql}

Supplying a complete argument can settle the execution grade once the model reaches \tok{COUNT}. What if it skips \tok{COUNT} entirely? An earlier edit can elicit the missing operation. In subtraction, an earlier edit can correct one digit and leave the next one wrong.

\paragraph{Reaching the argument of \tok{COUNT}.}
In an archived group of 47 Qwen2.5-Coder errors that missed the argument trigger, 44 went straight from \tok{SELECT s.id} to \tok{FROM}. Supplying a comma alone repaired five of the 44. With the argument edit enabled, supplying the same comma repaired 25. We therefore fitted offsets at the earlier decision to elicit the comma.

One request in the separate 30-request policy test below asked for the number of orders per greenhouse (Table~\ref{tab:sql-agent-sequence}). After \tok{SELECT s.id}, the first edit changed $r_1=\text{\tok{FROM}}$ to a comma ($t_1$), eliciting \tok{COUNT(*)}. At \tok{COUNT}, the second changed $r_2=\text{\tok{(*)}}$ to $t_2=\text{\tok{(po}}$. The model completed \tok{COUNT(po.id)}, excluding the placeholder row for a greenhouse with no orders.

For each edit we selected 30 neurons by weighting activation contrasts by output-embedding alignment. The comma edit used multiplier~1 and included layer~18 neuron~930 (Appendix~\ref{sec:sql-sequence-panels}).

We kept both sets of offsets fixed on new schemas and used a broader phrase rule than in Section~\ref{sec:shared}. Adding the comma edit to the argument edit raised correct executions from 67 to 131 of 216 requests on panel A and from 104 to 124 of 216 on the separate panel B. Neither panel lost a correct query relative to the argument edit alone (Appendix Tables~\ref{tab:comma-edits} and~\ref{tab:sql-feedback-followup}).

On panel A, 30 queries executed correctly on four databases with neither edit and 56 with the comma edit alone. Pairing the argument edit with three random neuron sets for the comma gave 67, 71 and 72. Supplying the comma with the argument edit enabled reproduced all 216 responses from the two edits through EOS.

\paragraph{Correcting the units digit.}
We tested Qwen3.5-0.8B in FP32 on two panels of 60 subtraction expressions each, pairing wrong and correct drafts. For $(58-19)-10$, a draft with 50 in place of 39 led to 40. Using the correct draft as donor, an eight-neuron edit at the answer cue with multiplier~1.5 changed the tens digit from $r_1=4$ to $t_1=2$, giving 20. At the generated \tok{2}, adjusting both layer~21 neuron~991 and layer~22 neuron~279 with donor multiplier~1 changed $r_2=0$ to $t_2=9$, giving 29.

We used the answer key to select errors where the edit at the cue gave the correct tens digit but the wrong units digit. On the first panel, the first edit produced the correct tens digit on 24 of 60 expressions and the exact answer on one. Of the remaining 23, the second edit repaired all three with correct answers ending in 9 and none of the other 20. Two norm-matched random edits repaired none. Applying the first edit and replaying the full score vector from the second reproduced all 23 outputs.

On the second panel, the pair repaired one of 24 errors selected the same way, again with an answer ending in 9. Layer~21 neuron~991 alone reproduced the pair's outputs on these 24 (Appendix~\ref{sec:two-digit}).

\subsection{Learning an edit policy from execution feedback}

We used execution feedback from AP on development requests to answer two questions. After an earlier edit, when should the program apply a second one? When two edits target the same decision, which, if either, should it apply? Both tests changed the selection rule while keeping the candidate offsets and model weights fixed.

\paragraph{When to apply a second edit.}
In the greenhouse study, an agent compared Qwen2.5-Coder's SQL, sites reached and execution grades before and after the comma edit on three development schemas. We withheld the outcomes of the argument edit. Of 13 eligible counts, one already counted the right column. The other 12 used \tok{COUNT(*)} incorrectly, including two reached without a comma edit. The agent ranked four rules by the number of errors it judged repairable by changing the argument alone, minus the number of correct queries exposed. It chose to apply the argument edit whenever the model predicted \tok{(*)} after an eligible \tok{COUNT}, regardless of how the comma arose.

\begin{table}[!ht]
\centering\small
\setlength{\tabcolsep}{2pt}
\caption{Counting matching records on 30 Qwen2.5-Coder requests, including the greenhouse example. The first two columns of counts record how often each activation edit ran. The last policy supplies 24 commas directly and uses the selected argument rule. Correct executions require EOS.}
\label{tab:sql-agent-sequence}
\begin{tabular*}{\linewidth}{@{\extracolsep{\fill}}lrrr@{}}
\toprule
Policy & \shortstack[r]{Comma\\edits} & \shortstack[r]{Argument\\edits} & Correct\\
\midrule
Native & 0 & 0 & 10.0\% (3)\\
Comma alone & 24 & 0 & 20.0\% (6)\\
Argument alone & 0 & 6 & 20.0\% (6)\\
Both, every count & 24 & 26 & 83.3\% (25)\\
Both, selected rule & 24 & 22 & 83.3\% (25)\\
Supply comma + rule & 0 & 22 & 83.3\% (25)\\
\bottomrule
\end{tabular*}
\end{table}

We froze the rule and reconstructed each policy from matched generations on five familiar wordings across six new schemas (Table~\ref{tab:sql-agent-sequence}). Both schedules raised correct executions from 3 to 25 of 30 with no losses. Sixteen repairs required both edits among the four activation combinations and used six distinct first tokens of the argument.

The selected rule reduced applications of the argument edit from 26 to 22. It skipped four counts already correct after the comma stage, including one repaired by that stage. Both activation policies and the policy that supplied the comma matched token for token through EOS on all 30 requests. We kept native decoding on 12 additional controls (Appendix~\ref{sec:sql-agent-sequence}).

Later edits can undo repairs. On the 216 requests in panel B, a third edit favoring \tok{COUNT} over \tok{SUM} repaired 16 queries and spoiled ten valid conditional sums, missing the prespecified minimum of 11 net gains. A fourth edit targeting the child identifier added 22 correct queries without further loss. Supplying the two later tokens with the first two edits enabled gave 185 correct against 152 with all four edits (Appendix Table~\ref{tab:sql-feedback-followup}).

\paragraph{Which edit to apply at a single decision.}
On 224 Qwen2.5-Coder SQL requests with familiar schemas, we tested whether a program could choose between two edits to the aggregate function after \tok{SELECT s.id,}. The requests included the original 88 sums from Table~\ref{tab:co-replay}. The \tok{COALESCE} edit repaired 45 sums that required zero on empty groups. Adding the \tok{COUNT} edit at the same site erased all 45 repairs (Appendix~\ref{sec:co-fit}).

We trained a chooser on execution grades from development requests. It read the model state at the comma and selected the edit it predicted would give a correct query, or withheld both. Every policy kept the comma, argument and child-identifier edits enabled.

The live chooser achieved 85.3\% correct execution (191/224), against 54.9\% (123) with neither candidate, 68.8\% (154) with \tok{COUNT} always and 71.4\% (160) with both. Relative to always applying \tok{COUNT}, the chooser repaired 40 sums that required zero on empty groups and spoiled three that required \tok{NULL}.

Shuffling development outcomes among wording blocks and refitting gave at most 170 correct in 200 trials. A chooser using only request text reached 88.4\% (198) in replay. All sentences were new to both choosers, but 72 had been used to select the \tok{COUNT} edit itself (Appendix~\ref{sec:feedback-replay}).

On the 88 sums, we varied only the 66 responses assigned to \tok{COALESCE}. Copying the chosen token gave 68 correct executions. Always supplying \tok{CO} on those 66 tied the live chooser at 65/88 while changing 20 grades, ten gains and ten losses (Appendix Table~\ref{tab:chooser-replay}).

\section{Related work}

\paragraph{Constructing edits.}
Activation steering uses contrastive residual directions \cite{rimsky2024caa,venhoff2025reasoning} to change type predictions or early reasoning \cite{lucchetti2025typesteer,zhang2026react}. Weight-space methods find and edit weights for target behaviors \cite{takehi2026wsp,lazaridis2026repetition}. AdaRAS selects and steers sparse reasoning neurons \cite{dong2026adaras}. Output PP ranks MLP neurons by their estimated first-order contributions to the logit gap \cite{syed2024attribution,kramar2024atp}. Other approaches use response likelihood, gap and reward proxies, or a target token direction \cite{sankaranarayanan2026gcm,li2026lgs,huang2026single}.

\paragraph{Holding the visible choice fixed.}
Causal abstraction and patching motivate controlled replays \cite{geiger2021causal,heimersheim2024patching}. Work on steering and reasoning asks what persists after a visible choice \cite{zhang2026react,berg2026valence,brauer2026filler,patil2026trace,sinii2026small,yang2026midthink}. \citet{decostanzo2026routes} cross fixed articles with intervention states and compare next-noun distributions. \citet{wu2026briefwrite} replay each steered nine-token opening with the intervention removed or restored and grade completed answers. Our MATH adaptation uses a dense contrast vector in place of their Jacobian-based intervention. We pair task grades at both the native and steered choices to identify which repairs each replay reproduces, test other replacements on the clean state and derive a selective check for losses.

\paragraph{Replaying decisions.}
Sparse guidance overrides disagreements \cite{akgul2026sparse,shen2026decision,sikora2026separating}. AP combines signed offsets on a few neurons with tests of reuse on held-out inputs and replay in both directions within one checkpoint. We replay the edited response on the clean state and the clean response on the edited state, checking task grades and exact token recovery through EOS.

\section{Discussion and conclusion}

One activation edit can repair a recurring error even when the correct token varies. Across 48 new SQL schemas, eight fixed offsets repaired nine queries across four familiar first tokens of the count argument. Checking the request protected all 26 correct joined-row counts. On new wordings, the same check missed all ten repairs available when we gave the trigger the intended operation. The trigger limits what the program can repair.

What can copying a choice establish? On Tülu, clean replay of AP's newline missed 38 repairs. Supplying a single token containing both the comma and newline recovered 35 of them. We have no edited replay at this stronger alternative. This study reused one edit within the same authored task family and checkpoint. Separate large-model SQL searches showed no consistent advantage over a shared token bias.

Conversely, a successful copy can reproduce a repair even when the edited model would also succeed with its native opening. This happened on nine of 15 copied repairs under dense MATH steering. Testing both openings exposed additional losses, including some on problems where both free responses were correct. The signed effects depended on the completion rule. Of 16 edited responses that first passed with EOS after an answer cue, 11 already had a correct box at the original limit.

\paragraph{Could verified repairs become training targets?}
Our chooser learned when to apply existing edits while the language model stayed frozen. One future test would train the model on verified repairs, reload it without hooks and retest both repaired and protected cases. Remaining failures could guide the next update. To test improvement in the editor itself, we would compare it with a fixed editor given the same feedback and trial budget.

Activation Programming can change a recurring decision and make a later repair reachable. Testing both choices with and without the edit reveals which corrections a supplied token reproduces and where the continuation still changes the answer.

\ificmlshowauthors
\section*{Acknowledgments}
We thank Future AI for providing computing resources.
\fi

\section*{AI Disclosure Statement}
Language-model tools assisted with experiment design, runner implementation and verification, trace adjudication, manuscript drafting, and revision. The authors remain responsible for the analysis, software, figures, and conclusions.

\section*{Impact Statement}
A reusable edit can break a correct query when the requested operation changes. It can also disrupt a calculation after a token the model would ordinarily pass over. Testing opposite requests and supplying each candidate token in turn reveals losses that ordinary decoding can miss.

\FloatBarrier
\bibliographystyle{icml2027}
\bibliography{references}
\clearpage
\onecolumn
\appendix
\section{Finding decisions and estimating activation offsets}
The appendix follows the steps of an AP evaluation. Appendix~\ref{sec:shared-plan} reports repairs and protection. Appendix~\ref{sec:replay-checks} gives the comparisons at a fixed token, Appendix~\ref{sec:sequential-evidence} covers feedback and successive edits, and Appendix~\ref{sec:additional-evidence} collects supporting experiments and neuron inventories.

\subsection{Ranking candidate positions}
\label{sec:repair-shortlist-audit}

We ranked stored alternatives for the 174 completed errors among 576 authored aggregate SQL development requests on Qwen2.5-Coder-0.5B-Instruct. The earlier comma and count-argument edits remained enabled. At each position the search considered up to three alternatives with adjusted probability of at least 1\%. In one trial we supply one alternative, let the model finish and grade the query by execution. We count each such continuation (a \emph{release}) against the trial budget. The denominator includes 38 queries for which no saved alternative worked. We fitted no new offsets in this analysis.

\begin{table}[htbp]
\centering\small
\caption{Cumulative repairs among 174 archived SQL errors. Columns give the number of trials allowed per error. Positions and alternatives come from the stored search. Earliest breaks ties at a position by smaller gap.}
\label{tab:repair-shortlist-audit}
\begin{tabular}{lrrrrrrrr}
\toprule
Ordering & 1 & 2 & 3 & 4 & 5 & 6 & 7 & 8 \\
\midrule
Smallest gap & 45 & 61 & 73 & 83 & 93 & 102 & 110 & 114 \\
Largest alternative probability & 35 & 53 & 67 & 82 & 91 & 102 & 113 & 117 \\
Earliest eligible position & 15 & 15 & 15 & 40 & 64 & 72 & 79 & 87 \\
\bottomrule
\end{tabular}
\end{table}

A separate archive covered 240 requests each for one-table SQL, two-table SQL, word problems and sentence-to-JSON conversion per checkpoint. We tested the nearest alternative at the union of up to 24 smallest-gap positions and eight earliest positions. On Qwen2.5-Coder-0.5B (698 archived errors), gap-first found 48 repairs at one trial versus 55 for earliest, and 180 versus 123 at eight. On Qwen2.5-1.5B (289 errors) the corresponding counts were 54 versus 56 and 156 versus 158. On OLMo~2 1B (683 errors) they were 44 versus 88 and 189 versus 161. These are the original fixture grades, including capped responses with gradeable output. Three apparent Coder repairs passed inadequate SQL fixtures. Requiring EOS preserved the ordering of the comparisons. The two archives use different candidate menus and should be interpreted separately.

\subsection{Selecting GSM8K positions and fitting OLMo offsets}
\label{sec:screen-settings}

\paragraph{Families and prefixes.}
We grouped GSM8K training questions by normalized text and shared word sequences after masking digits and names. We excluded known development and protection matches, though paraphrases may remain. We took each family's lowest row index and the first 96 families in fixed hash order (Appendix~\ref{sec:inventory}). The 96 follow-up families excluded this panel, the reserve and recorded development families under the same ordering rule.

OLMo-2-1124-7B-SFT (\texttt{1de02c0175118a9de5854aec80a1f970e701e928}) used BF16 scaled dot-product attention, batch size one and the archived eight-shot prompt. The 1,024-token budget included response prefix, supplied tokens and EOS (100257). At the opening and generated lengths 8--160 before EOS, we required a unique winner $r$ and took the first saved rank 2--5 alternative $t$ within two nats, excluding special tokens, numeric matches and tokens lacking ASCII letters. We used the opening for 80 original families eligible at both sites and the first eligible later site for 16.

\paragraph{Computing the score and setting the size of the edit.}
For OLMo we ranked positive scores from Eq.~\ref{eq:pp}, breaking ties by lower neuron index. For the top 128 neurons $S$ in layer~3 and their down-projection columns $W_S$, we used
\[
d_S=\rho\,\frac{\Delta h_S}{\|W_S\Delta h_S\|_2},
\qquad \rho=0.12\|Wh(x)\|_2.
\]
We skipped edits with zero denominators. After casting and at most one rescaling, all applied edits matched the target projected norm (the dose) within 2\%. With zero offset, the hook reproduced clean scores and native tokens through EOS at all 176 original sites.

The evaluation cohorts and grading are described in Appendix~\ref{sec:olmo-screen-results}.

\FloatBarrier

\subsection{Comparing edits at matched projected norms}
\label{sec:dose}

Excluding two initial checks, we grouped families by how signed AP changed the response at 12\% of the clean projection output norm. We took four families by fixed hash from each stratum (25 immediate switches, 13 delayed divergences, 52 unchanged). Each family's three standard Gaussian draws used AP's neurons in ascending neuron order and identical seeds at 12\% and 24\%. All 96 projected norms met the 2\% tolerance after casting. All 120 responses including clean and zero-offset controls reached EOS. We tested one override both ways on 37 changed pairs. A failed match requires at least two overrides for exact replay. Ten of 74 overrides supplied intermediate values or factors, none a final answer.

\begin{table}[htbp]
\centering\small
\caption{Outright wins for $t$, coherent success and exact matches after one substitution on changed pairs. Forward (F) reproduces the edited response on the clean state. Reverse (R) reproduces the clean response on the edited state. Each family contributes three random draws per dose.}
\label{tab:dose}
\begin{tabular*}{\linewidth}{@{\extracolsep{\fill}}llrrrr@{}}
\toprule
Dose & Edit & Wins & \shortstack[r]{Coherent\\successes} & F & R\\
\midrule
12\% & Signed AP & 33.3\% (4/12) & 75.0\% (9/12) & 87.5\% (7/8) & 87.5\% (7/8)\\
& Random & 0.0\% (0/36) & 72.2\% (26/36) & 100.0\% (9/9) & 66.7\% (6/9)\\
24\% & Signed AP & 50.0\% (6/12) & 75.0\% (9/12) & 88.9\% (8/9) & 88.9\% (8/9)\\
& Random & 0.0\% (0/36) & 72.2\% (26/36) & 90.9\% (10/11) & 81.8\% (9/11)\\
\bottomrule
\end{tabular*}
\end{table}

Doubling the dose retained the same nine coherent AP successes (Table~\ref{tab:dose}). Random controls lost one coherent success per dose.

On problem 644 both free responses succeeded, but a higher-dose reverse override spoiled the calculation.

\subsection{Selecting neurons by the gradient alone}
On the first 32 families, edits to gradient-ranked neurons gained four coherent solutions without losses versus native (Table~\ref{tab:margin-controls}). Eight responses were unchanged and two fell back. Of 22 changes we tested 20 both ways. One override matched 14 forward and 13 reverse, including three gains both ways. Detergent, the fourth gain, was one of two untested delayed pairs.

\FloatBarrier
\section{Repair, reuse and protection}
\label{sec:shared-plan}

\subsection{Fitting and reusing a signed count edit}
\label{sec:count-fit}

\paragraph{Development and selection.}
We generated SQL greedily with Qwen2.5-Coder-0.5B-Instruct in FP16. At the supplied query prefix \tok{SELECT s.id, COUNT}, we required distinct first tokens for \tok{(*)} and the qualified child identifier. A development query qualified if it ended at EOS, matched the joined-row reference on three databases, failed the requested matching count on all three and passed all three after replacing only the count argument. Native and zero-offset responses had to agree.

For each of the four qualifying queries, we normalized the vector of scores in Eq.~\ref{eq:pp} and the donor difference separately to unit length across layers. We averaged each across queries. We kept the 30 largest positive mean scores where the sign of the donor difference agreed across all four. We multiplied the mean differences on these coordinates by 5, 20 or 80. The three scales repaired zero, three and four of the four development errors and spoiled zero, four and four correct opposite requests, respectively. The original rule required a repair and no such loss. After seeing part of development, we selected 80 by the number of repairs with the prompt rule in place. We fixed this secondary choice before testing.

\paragraph{Paired requests.}
We required the phrase \emph{matching child records} without \emph{joined rows}. For generation from scratch we looked for a bare \tok{COUNT} in the second projection. Both settings required a native star argument at an exact token boundary. We retained clean responses on misses. Correct execution required EOS within 96 generated tokens and the correct ordered rows on each of three SQLite databases. The two settings used the same requests.

\paragraph{Earlier 24-schema cohort.}
This cohort is disjoint from the 48-schema validation. The model chose the child identifier after the edit at all 13 eligible supplied sites (eight correct executions) and repaired all seven eligible live cases among 14 detected. Clean solved seven matching requests in each setting. Supplying the first token of the child argument reproduced all 20 edited responses. On the 13 supplied sites, clean and edited continuations matched for each fixed opener, and supplying the complete child count reproduced all 13 edited responses. A gradient and a Gaussian direction on the same neurons at matched norm solved nine and three, respectively. An independently ranked gradient solved nine. The mean development bias of $+3.8145$ nats reproduced all 13 edited responses. Per-query and shared fits each solved two of three eligible requests on the first six schemas. The phrase rule preserved 14 supplied and eight live correct joined-row answers. Without it the trigger fired on 15 and nine such requests and spoiled every correct answer. Native generation capped on ten matching and nine joined-row requests.

\paragraph{Validation on 48 new schemas.}
Table~\ref{tab:count} gives performance including misses. The bias uses this study's median development shift.

\begin{table}[htbp]
\centering\small
\setlength{\tabcolsep}{2pt}
\caption{Counting matching records on 48 new schemas. Each column gives the percentage (count) of correct executions on all 48 requests, including missed decisions. We either let the model generate the query or supplied it through \tok{COUNT}. We drew three random subsets per size from the 30 fitted neurons.}
\label{tab:count}
\begin{tabular*}{.73\linewidth}{@{\extracolsep{\fill}}lrr@{}}
\toprule
Intervention & Generated prefix & Supplied prefix \\
\midrule
Native & 14.6\% (7) & 18.8\% (9)\\
Signed AP, 30 neurons & 29.2\% (14) & 60.4\% (29)\\
Signed AP, eight & 33.3\% (16) & 70.8\% (34)\\
Signed AP, one & 27.1\% (13) & 39.6\% (19)\\
Best random set of eight & 33.3\% (16) & 66.7\% (32)\\
Best random singleton & 22.9\% (11) & 35.4\% (17)\\
Supply first token & 35.4\% (17) & 72.9\% (35)\\
Bias first token & 35.4\% (17) & 72.9\% (35)\\
\bottomrule
\end{tabular*}
\end{table}

\paragraph{Using fewer neurons.}
On 12 separate development schemas we measured the effects of individual neurons and deletions on the opener's full-vocabulary margin. On eligible matching-record requests we ranked each neuron by the sum of its mean margin gain alone and the mean margin lost when removing it from the full set of offsets. We tested nested subsets of this ranking and of the signed Output PP ranking. We compared subsets by the repairs they retained, their gains and losses, and median margin change. The selected eight kept the offsets from the full set. The eight selected coordinates (layer, neuron) were $(7,989)$, $(14,1592)$, $(17,4343)$, $(18,1008)$, $(21,3835)$, $(22,1543)$, $(22,1834)$ and $(22,4486)$. Within the eight, $(22,1543)$ ranked first by the measured gain and deletion criterion and $(22,1834)$ by mean signed Output PP score. The single-neuron edit increased the activation at $(17,4343)$ at a target projected norm of 1.912. In Figure~\ref{fig:sql-fork} the realized norm was approximately 1.911 on tables \tok{quay\_test\_2} and \tok{sample\_test\_30}. We used the median development shift from the full set, $+1.2578$ nats, as the fixed bias in Table~\ref{tab:count}.

The 48 validation schemas used new table names and data seeds. We drew three subsets per size from the fitted 30, rescaling the original coefficients to match each selected projected norm within the layer limits. On generated queries, the random singletons solved nine, nine and 11 matching requests. The random sets of eight solved 15, 15 and 16. The median realized projected norms for the singleton, eight and 30 were 1.912, 10.038 and 14.377. We drew 4,000 paired bootstrap samples of the 48 schemas for the descriptive interval.

During generation the eight selected offsets preserved all seven repairs by the full set and added two. The singleton preserved six of the seven. At the 28 eligible supplied prefixes the eight retained all 20 repairs and added five. Direct routing reproduced the entire response in seven of the nine repairs by the eight-neuron edit during generation and also solved the other two. At supplied prefixes it reproduced all 25 repairs exactly. The prompt rule preserved all 35 correct joined-row queries at supplied prefixes. Without the rule, the eight spoiled 29 of those 35 and the singleton spoiled one.

\paragraph{Generation by template.}
Table~\ref{tab:templates} separates detecting the count from being able to edit it. The generator paired each template with particular table-name families. Development and validation reused instruction forms. The rows therefore combine the effects of table names and wording. On the third template, all 12 responses opened with prose and capped. Supplying the prefix through \tok{COUNT} raised the eight-neuron edit's total on this template to 12 correct against one native. On the fourth, all 12 generated queries placed the child table first in the later join under native decoding, AP and direct routing.

\begin{table}[htbp]
\centering\small
\caption{From request to execution on 48 matching requests. Each template contributes 12 new schemas. A bare \tok{COUNT} in the second projection marks a detected site. The native star argument makes it eligible. The final columns count correct queries, including those with no intervention.}
\label{tab:templates}
\begin{tabular*}{.88\linewidth}{@{\extracolsep{\fill}}lrrrrrr@{}}
\toprule
Template & Detected & Eligible & Native & Signed AP, eight & Bias & Direct\\
\midrule
First & 6 & 3 & 3 & 5 & 5 & 5\\
Second & 12 & 8 & 4 & 11 & 12 & 12\\
Third & 0 & 0 & 0 & 0 & 0 & 0\\
Fourth & 12 & 3 & 0 & 0 & 0 & 0\\
\midrule
All & 30 & 14 & 7 & 16 & 17 & 17\\
\bottomrule
\end{tabular*}
\end{table}

The three random subsets of eight tested how well a smaller subset could reproduce the fitted edit. We sampled only among its 30 neurons. One subset matched all 48 execution grades of the selected eight and 45 complete token arrays. Reversing the signs of the selected offsets yielded seven correct executions. Without the intent check, the eight spoiled 23 of 26 correct generated joined-row queries, the full edit spoiled 18 and the singleton spoiled none. The singleton's median projected norm was 1.91 against 10.04 for the eight, so this comparison also varies dose.

\FloatBarrier
\subsection{Choosing where to intervene in a sum}
\label{sec:operand-fit}

\paragraph{Development.}
We paired subset and all-term questions on 36 settings nested in four authored story constructions. We varied the order and relative magnitude of the extra quantity. Qwen3.5-2B solved 20 subset questions and 33 all-term questions. The initial criterion required a protected repair in every construction. Among eight arithmetically consistent sums that included the extra term, direct intervention repaired five with correct native counterparts. Three changed the first digit and two ended the sum earlier. They covered three of the four constructions.

In the remaining construction the model included 710 loaves baked after the noon cutoff. Two forced choices left the correct quantities but a wrong sum, $242+457=709$ instead of 699. In 24 further presentations, none of ten errors placed the unwanted term last. After the early-ending screen qualified no cases, we added two middle-term errors whose missing digit could be forced with both native all-term answers correct. The fit used those two and the three first-digit repairs.

\paragraph{Pooling and dose.}
For each example and layer we separately normalized the donor difference and the recipient gradient in neuron coordinates. We ranked neurons by the mean product of these normalized components. We required a positive mean product and agreement between the signs of the mean donor and mean gradient. For each size we chose the layer with the largest sum of retained scores. We normalized the restricted mean donor direction to unit length.

Both fits selected layer 22. Over input-offset norms 4, 8, 16, 32 and 64, we minimized losses on correct counterparts, then maximized repairs, then took the smaller norm. Eight neurons at 64 repaired all five cases. Thirty at 4 repaired one. Neither lost a correct counterpart. At the common norm of 4 each repaired one. The eight indices were 2904, 1785, 5456, 6024, 723, 3638, 1832 and 4181. Gradients used an uncached forward pass as a surrogate. We evaluated the resulting offsets with incremental decoding in FP16.

\begin{table}[htbp]
\centering\small
\setlength{\tabcolsep}{2pt}
\caption{Operand selection on the 27 eligible errors. Entries count proposed digits selected and correct equations through EOS. First and middle identify the position of the extraneous operand. The gradient supplies new offsets on the same neurons. The two fixed sets use different input norms.}
\label{tab:operand}
\begin{tabular*}{.78\linewidth}{@{\extracolsep{\fill}}lrrrr@{}}
\toprule
& Digit & \multicolumn{3}{c}{Correct equations}\\
\cmidrule(lr){3-5}
Intervention & /27 & First /17 & Middle /10 & All /27\\
\midrule
Supply digit & 27 & 10 & 9 & 19\\
AP, eight neurons & 4 & 0 & 3 & 3\\
Matched bias & 4 & 0 & 3 & 3\\
Gradient, eight & 14 & 5 & 5 & 10\\
Random eight & 0 & 0 & 0 & 0\\
\midrule
AP, 30 neurons & 0 & 0 & 0 & 0\\
Matched bias & 0 & 0 & 0 & 0\\
Gradient, 30 & 5 & 3 & 1 & 4\\
Random 30 & 0 & 0 & 0 & 0\\
\bottomrule
\end{tabular*}
\end{table}

\paragraph{Held-out equations.}
All 192 native responses reached EOS. The model solved 45.8\% (44/96) of the subset questions and 89.6\% (86/96) of the all-term questions. In 11 further errors the unwanted term came last, suggesting a separate test of the operator preceding it.
Each of 12 new story constructions supplied eight quantity sets. We generated all 192 responses with private thinking disabled and a 96-token limit. We required exactly the intended terms, in any order, and a correct sum at EOS. A requested second line repeating the answer had to agree if present. Two of the three repairs also met the stricter requirement that this line be present. The publisher response omitted it.

At an eligible error, we located the first digit of the extraneous term. Among unused required terms with a distinct initial token, we favored shorter encodings, breaking ties by length and then lexical order. We verified exact native tokens and scores against replay with and without zero offsets on all 27. The fixed random support for each size used other neurons in the same layer and shuffled the fitted coefficients. The random and adaptive directions matched the input norm. Their projected norms could differ.

For the first or middle operand, the model with eight fixed offsets selected the proposed digit on four errors. Supplying the digit directly reproduced all four released responses. If we leave all other native answers unchanged and intervene only at the 27 retrospectively selected errors, subset accuracy is 49.0\% (47/96) with the edit and 65.6\% (63/96) with direct routing. At the same token index on correct, replayable all-term requests, the edit spoiled 30.8\% (8/26).

With eight fixed offsets, the model retained the native token and response 16 times. It selected the proposal four times and a third token seven times. For these last seven we lack a matched release at the chosen token. The edit and bias matched through EOS on all 20 cases where their first tokens agreed. For 30 neurons the corresponding count was 26. Applying a random eight-neuron edit at the matching index of the 26 eligible correct counterparts lost three. Neither 30-neuron condition lost any. Of the three pairs repaired by the fitted eight, only one retained its correct counterpart under forced application.

In a later dose study, we returned to the same 26 correct all-term counterparts. At the original dose, we measured the eight-neuron edit's effect on the target-versus-rival gap on each subset question and applied that same target-token bias on the paired all-term question. We did not recalibrate the bias on the all-term prefix. The transferred bias preserved 25 correct equations, the edit preserved 18 and a random direction matched in projected norm preserved 23.

\paragraph{Effects on the generated equations.}
In the original digit test, a food bank sent 62 and 68 bags of rice to Harbor Pantry and 32 elsewhere. A publisher accepted 301 manuscripts without revisions and 689 after revisions, and declined 380. Asked for Harbor's receipts or the accepted manuscripts, the model added all three numbers. Changing \tok{3} to \tok{6} corrected the manuscript count but merely reordered the rice shipments (Table~\ref{tab:digit-pair}).

\begin{table}[t]
\centering\small
\setlength{\tabcolsep}{2pt}
\caption{Two held-out sums from the original digit test. The gap compares \tok{6} with \tok{3} in nats. Forcing \tok{6} or biasing its score reproduced both edited responses. The correct totals are 130 and 990.}
\label{tab:digit-pair}
\begin{tabular*}{\linewidth}{@{\extracolsep{\fill}}llrr@{}}
\toprule
Problem & State & Gap & Generated equation\\
\midrule
Rice & Clean & $-0.375$ & $32+62+68=162$\\
     & Edited & $+5.500$ & $62+68+32=162$\\
\addlinespace
Manuscripts & Clean & $-0.406$ & $301+380+689=1370$\\
     & Edited & $+4.563$ & $301+689=990$\\
\bottomrule
\end{tabular*}
\end{table}

\subsection{Digit preferences after exchanging operand roles}
\label{sec:role}

We drew two fresh triples of three-digit numbers per story construction. The candidate digits were $F\in\{5,6\}$ and $O\in\{3,8\}$. Each of the four combinations occurred in six pairs. We exchanged the facts associated with the two competing quantities while preserving the order of the numerals. Each version had a subset and an all-term question, giving 96 requests. We generated all 96 native responses before supplying the first operand and the plus sign. The native response already had this prefix on 45 of 48 subset requests and all 48 all-term requests. All 720 responses reached EOS. We verified the native continuation on those 93 and exact zero-offset replay on all 96.

For each role we measured the change in $z_F-z_O$. We required at least $+0.125$ nats when $F$ belonged in the sum. Our criterion for a reversal required at most $-0.125$ when $F$ was excluded. All 24 pairs instead had at least $+0.125$ in both roles, including both pairs in every construction. The median changes were $+2.15$ nats when $F$ was needed and $+3.71$ when excluded. The publisher example in Section~\ref{sec:shared-roles} uses the first triple in the ninth construction. These measurements concern the tested digit pairs at this position.

\begin{table}[htbp]
\centering\small
\caption{Role exchange at a supplied middle operand. Columns count selections of the required digit and correct equations out of 24 requests per role. Gains and losses compare all 48 subset questions with the unedited model at the same prefix. Each random row uses a gradient fitted on one frozen set of eight other layer-22 neurons.}
\label{tab:role-swap}
\begin{tabular*}{.96\linewidth}{@{\extracolsep{\fill}}lrrrrr@{}}
\toprule
& \multicolumn{2}{c}{$F$ required} & \multicolumn{2}{c}{$F$ excluded} & All 48\\
\cmidrule(lr){2-3}\cmidrule(lr){4-5}
Intervention & Digit & Correct & Digit & Correct & Gains / losses\\
\midrule
Clean & 20 & 16 & 20 & 16 & ---\\
Eight fixed offsets & 21 & 16 & 13 & 10 & 0 / 6\\
Matched bias & 21 & 16 & 13 & 10 & 0 / 6\\
Supply required digit & 24 & 19 & 24 & 19 & 6 / 0\\
Gradient on fitted neurons & 20 & 16 & 16 & 12 & 4 / 8\\
Gradient on random set 1 & 21 & 16 & 21 & 16 & 0 / 0\\
Gradient on random set 2 & 21 & 16 & 21 & 16 & 0 / 0\\
Gradient on random set 3 & 21 & 16 & 21 & 16 & 0 / 0\\
\bottomrule
\end{tabular*}
\end{table}

The six losses occurred in six different constructions, all at naturally reached prefixes. Across all 45 subset requests that reached the prefix naturally, correct equations fell from 29 to 23. Biasing $F$ alone matched the edited gap within 0.02 nats on all 48 and reproduced the entire suffix each time. Directly supplying the required digit recovered six of the 16 clean errors at the supplied prefix. Neither digit solved the other ten. Across all 48 requests, the stricter diagnostic requiring the redundant answer line gave seven clean successes and five with the same fixed offsets.

We normalized each gradient to the same input-offset norm of 64. We compared the required digit against the other candidate. The gradient on the fitted neurons gave a larger gap than the gradient on each of three random sets on 46 of 48 requests per comparison. Yet a third token won 11 times with the fitted support. It selected the required digit 36 times and solved 28 questions, compared with 42 and 32 for each random set (Table~\ref{tab:role-swap}). The median realized projected norm was 29.32 for the fitted support and ranged from 28.18 to 28.85 for the three random supports. The frozen edit produced no reversals and no gains, so it did not qualify for a larger test at naturally generated prefixes.

\subsection{Choosing whether to add another term}
\label{sec:late-sum}

\paragraph{Which pairs qualify?}
We revisited the native equations from the role exchange in Appendix~\ref{sec:role}. We selected wrong subset responses where the first two operands were correct in either order, the next token was \tok{+} and the paired all-term response had the identical generated prefix. We then generated 24 fresh pairs using new number triples in the same 12 story constructions. The two requested quantities occupied the first two positions in the story by design. We kept the 96-token budget, disabled private thinking and used the same equation grade as in Appendix~\ref{sec:operand-fit}.

The model solved 62.5\% (15/24) of fresh subset requests and 79.2\% (19/24) of all-term requests. Seven subset errors reached the late operator and two missed it. At each selected error we supplied \tok{=} or \tok{+} on the clean state. Only \tok{=} gave a correct equation through EOS, on all eight archived errors and all seven fresh errors. On every correct all-term control the converse held. The unmodified, zero-offset and forced runs agreed on raw scores before the choice.

A protected repair required a correct native all-term counterpart on the identical generated prefix. Seven archived errors qualified across three constructions. Six fresh errors qualified across four constructions. Of the 18 fresh pairs outside the three archive constructions, only one qualified. The planned test of transfer across constructions required four such repairs spanning three new constructions and did not proceed.

\paragraph{Exploratory transfer to new numbers.}
In a separate pilot, we estimated a common set of offsets on the seven protected archive pairs. Each role and each construction contributed equally. We used the normalized donor and gradient rule of Appendix~\ref{sec:operand-fit}, favoring \tok{=} on subset requests and \tok{+} on all-term requests. We ranked layers 12, 14, 18, 20, 22 and 23 by the sum of the eight selected scores. For the two leading layers we tested projected norms 2, 4, 8, 16 and 32. We kept settings that preserved every correct all-term action and reached at least one subset target. We preferred more subset wins, then smaller dose, then higher score. We checked full releases for up to two finalists.

At projected norm 2, layer 12 repaired one archived subset and preserved all seven correct counterparts. We froze the offsets on neurons 1418, 1777, 5595, 858, 1668, 4400, 5829 and 2919 before evaluating the fresh edits. Table~\ref{tab:late-sum} retains all 19 correct all-term controls, including 14 outside the fit constructions. One case supplies the entire outside-construction comparison for subset repairs.

\begin{table}[htbp]
\centering\small
\caption{Fresh late operators on Qwen3.5-2B. Entries give rates (counts) after generation through EOS. The repair columns split the seven eligible subset errors by membership in the three fit constructions. Preservation uses all naturally correct all-term responses. Direct routing supplies the operator required by the request.}
\label{tab:late-sum}
\begin{tabular*}{.96\linewidth}{@{\extracolsep{\fill}}lrrr@{}}
\toprule
 & \multicolumn{2}{c}{Subset repairs} & All-term preserved\\
\cmidrule(lr){2-3}
Intervention & Within (6) & Outside (1) & All (19)\\
\midrule
Clean or zero offsets & 0\% (0) & 0\% (0) & 100\% (19)\\
Eight fixed offsets & 0\% (0) & 100\% (1) & 94.7\% (18)\\
Matched bias & 0\% (0) & 100\% (1) & 100\% (19)\\
Each of three random edits & 0\% (0) & 0\% (0) & 100\% (19)\\
Direct routing & 100\% (6) & 100\% (1) & 100\% (19)\\
\bottomrule
\end{tabular*}
\end{table}

\paragraph{Comparisons.}
On the invoice case AP changed \tok{+} to \tok{=} after \tok{957 + 587}. The paired all-term request needed \tok{+} to add 301 and reach 1,845. Supplying \tok{=} spoiled all 19 correct all-term controls.

We sampled three other sets of eight neurons in layer 12 and independent Gaussian directions on them. Their projected norms matched the realized AP norms within 0.03\%. On the seven subset errors the frozen edit raised the score of \tok{=} relative to \tok{+} twice and lowered it five times. It lowered the gap on all 19 all-term requests. On the invoice repair the gap moved from $-0.078125$ to $+0.078125$ nats. Direct routing and the matched bias reproduced the full edited response. AP and bias agreed on the operator on all 26 requests and on every token through EOS on 92.3\% (24/26). Besides the arithmetic loss in Section~\ref{sec:replay}, one response differed by a redundant answer line.

A constant bias gives a different comparison. We used the midpoint of the interval of increases to the \tok{=} score that corrected all eight archived errors and preserved all seven controls. Applying this $+3.7734375$-nat shift to the stored fresh scores and using the corresponding clean releases would repair six of seven and spoil nine of 19. Choosing a shift after inspecting the fresh results could instead repair three with no losses. These are calculations on stored scores and releases.

\paragraph{Replaying the later digit.}
For the single all-term loss, the operator at zero-based output position 8 was \tok{+} (token 478) in all runs. The competitor was \tok{=} (283), each including a leading space. The first digit of the total was at position 15. Token IDs 16 and 17 encode \tok{1} and \tok{2}. Their score gap was $+0.046875$ nats on clean and bias runs and $-0.0625$ on the edited run. Within each state, raw scores at both positions were identical with and without the forced digit. We compared every generated token including EOS for all four releases.

\begin{table}[!ht]
\centering\small
\caption{Qwen3.5-2B, seven tokens after the edit in \tok{429 + 868 + 649 =}. The FP16 gap is the score of \tok{1} minus that of \tok{2} in nats. Columns supply the first digit of the sum. Bold marks free answers. Bias reproduced the clean gap and answer.}
\label{tab:qwen-digit}
\begin{tabular*}{.64\linewidth}{@{\extracolsep{\fill}}lrrr@{}}
\toprule
State & Gap & Supply \tok{1} & Supply \tok{2}\\
\midrule
Clean  & $+0.046875$ & \textbf{1,946} & 2,946\\
Edited & $-0.0625$ & 1,946 & \textbf{2,946}\\
\bottomrule
\end{tabular*}
\end{table}

\FloatBarrier
\subsection{Damage on nearby SQL requests}
\label{sec:sql-library-damage}

The Qwen2.5-Coder-0.5B library evaluated eight edits on 96 fresh requests across eight nearby SQL operations. Every condition reused the same generated site detector and budget. The prompt rule further restricted edits to the intended requests. We counted a query as correct only if it finished and matched the expected results on all four fixtures. There were 42 incorrect and 54 correct clean responses. The table reports matched prompt-rule comparisons, three random directions, and forced words at the same sites. The audit did not include a matched logit bias.

\begin{table}[htbp]
\centering\small
\caption{Damage and repairs on 96 nearby SQL requests. Each repair count is out of 42 initially wrong and each loss count is out of 54 initially correct. The random row gives the three paired trials.}
\label{tab:sql-library-damage}
\begin{tabular}{lrrrr}
\toprule
 & \multicolumn{2}{c}{Prompt rule enabled} & \multicolumn{2}{c}{Prompt rule disabled} \\
\cmidrule(lr){2-3}\cmidrule(lr){4-5}
Intervention & Repairs & Losses & Repairs & Losses \\
\midrule
AP library & 3 & 0 & 11 & 16 \\
Random directions & 0, 0, 2 & 0, 0, 0 & 5, 4, 6 & 0, 4, 0 \\
Force word & 0 & 12 & 0 & 51 \\
\bottomrule
\end{tabular}
\end{table}

The AP library fired on 12 originally correct responses with the rule enabled and on 51 with it disabled. A separate exposure check logged whether any rule from the library of ten candidate edits fired across 1,199 unrelated responses from GSM8K, ARC, HumanEval+, MBPP+, and WikiSQL. None fired. That check records exposure under the rules.

\FloatBarrier
\subsection{Fitting new offsets on larger checkpoints}
\label{sec:larger-search}

We estimated new offsets on OLMo-2-1124-7B-Instruct (\tok{470b1fb}) and Tülu~3 8B SFT independently. The archive contains no results for either planned Qwen 7B experiment.

\paragraph{Which requests enter the comparison?}
We group requests by two goals, the native and proposed tokens and the occurrence of the native token. We call each such comparison a cell. We retained errors repaired by the proposal and successes reaching that site. In \emph{opposed} cells, one goal accounts for at least 80\% of repairable errors and the other for at least 80\% of successes. The proposal breaks at least half the successes. Each group needed 12 requests and five wordings (eight and four in small cells), including two unseen wordings. Unseen outcomes contributed to eligibility, with edit and bias selection confined to development.

For plain SQL we fitted on six wordings, selected on those plus three more and evaluated on 15. Empty sums and counts of children versus joined rows used six, three and seven. Neither checkpoint yielded an opposed count cell. The two Tülu \tok{SUM} spellings share a site and the same 57 requests (Table~\ref{tab:larger-search}).

\paragraph{How did we choose the edit and bias?}
The development score subtracts the fraction of successes changing token from the fraction of errors switching to the proposal. With equal wording weights, G averages gradients of the proposed-minus-native gap over fitting errors. D subtracts the corresponding mean on fitting successes. Both rank by absolute magnitude and retain signed offsets. C2 ranks positive products of the mean donor difference and G, using the donor difference as offset.

We tested up to 8, 32 or 128 neurons total at strengths $0.25,0.5,1,2,4$, adding 6 and 8 for the top 50 if 4 ranked first. Strength is the projected change norm divided by median fitting output norm, averaged over touched layers. The main search admitted pooled layers if no single-layer score was positive. C2-only selection always allowed pooled candidates. We chose one nonnegative score bonus per cell by the development criterion. A separate retrospective sweep on evaluation wordings maximized repairs at no more losses than the selected edit.

\begin{table}[htbp]
\centering\small
\caption{Pairs of opposing goals on unseen wordings. Native gives errors/successes. Search, C2 alone and the development-selected bias give repairs/losses. The last column reports the maximum retrospective bias repairs at no more losses than the search. Four databases and stricter checks (44 for plain SQL, 204 for sums) gave identical counts for the three interventions.}
\label{tab:larger-search}
\begin{tabular*}{.98\linewidth}{@{\extracolsep{\fill}}llrlrrrr@{}}
\toprule
Model & Decision & Native & Rule & Search & C2 alone & Bias & Best bias\\
\midrule
OLMo & Sort order (q01) & 9/33 & D & 6/4 & 5/3 & 4/1 & 5\\
OLMo & Missing cost (q20) & 10/14 & D & 8/2 & 8/5 & 7/6 & 3\\
OLMo & Trips (q22) & 4/14 & D & 4/0 & 4/1 & 4/0 & 4\\
\midrule
OLMo & \tok{SUM} to \tok{CO} & 34/35 & C2 & 23/16 & 23/16 & 28/21 & 25\\
Tülu & \tok{SUM} to \tok{co} & 20/37 & G & 19/20 & 20/21 & 12/10 & 19\\
Tülu & \tok{SUM} to \tok{CO} & 20/37 & C2 & 19/17 & 19/17 & 19/19 & 18\\
\bottomrule
\end{tabular*}
\end{table}

On the three OLMo plain cells, D repaired 18 and lost six, C2 repaired 17 and lost nine, and development-selected bias repaired 15 and lost seven. The two Tülu sum rows cannot be pooled. In a separate Tülu format with an earlier example query, search and bias each repaired nine without losses in the sole opposed cell.

\paragraph{Forecasts and records.}
Among six OLMo plain cells including comparisons, search beat the retrospective bias frontier in 2/3 with positive forecast lead and 0/3 otherwise. For sums and counts the corresponding results were 0/3 positive on OLMo, 2/3 positive and 0/1 nonpositive on Tülu. Forecasts compared predicted token switches at matched harm using unseen native grades, so task selection without those labels remains untested.

We archived the frozen design and predictions separately from the results. We used the cell summaries for comparisons, the run report to check sampling and precision, and the individual traces from the first Tülu archive for paired counts across all 240 requests.

\FloatBarrier
\subsection{Protecting correct queries at a \texorpdfstring{\tok{GROUP BY}}{GROUP BY} decision}
\label{sec:group-by}

A correct query can start \tok{GROUP BY} on a new line or immediately after the table name. On requests for a maximum or minimum per group, we proposed \tok{\textvisiblespace GROUP} in place of the third newline token from Qwen2.5-Coder-0.5B-Instruct (FP32). We retained correct queries reaching the site and errors repaired by supplying the proposal. Evaluation outcomes thus contributed to eligibility. We fitted new offsets using the directions, strength normalization and token criterion in Appendix~\ref{sec:larger-search}.

Supplying \tok{GROUP} repaired all 53 development errors and preserved all 24 correct answers. Yet switching every request tied zero bias under the token criterion, which penalized every change on a correct answer. Breaking ties in favor of the smallest bias selected zero.

We retrospectively replaced that penalty with the fraction of correct answers lost. For each bias we used the archived forced answer when the bias exceeded the newline's adjusted score advantage over \tok{GROUP}, and the native answer otherwise. The bias selected on development wordings (just over $9.4961$ nats) switched all 47 evaluation requests.

\begin{table}[htbp]
\centering\small
\caption{Grouped maxima and minima on all 47 eligible requests across five held-out wordings. Execution on four and 44 databases gave the same counts. Repairs are out of 26 native errors and losses out of 21 native successes. The last three rows maximize repairs over constant biases on the evaluation requests themselves.}
\label{tab:group-by}
\begin{tabular*}{.78\linewidth}{@{\extracolsep{\fill}}lrrr@{}}
\toprule
Intervention & Repairs & Losses & Correct (47)\\
\midrule
\multicolumn{4}{@{}l}{\emph{Generated answers}}\\
Token-tuned bias (zero) & 0 & 0 & 44.7\% (21)\\
Selected gradient contrast (D) & 22 & 1 & 89.4\% (42)\\
Random edit matched to D & 1 & 0 & 46.8\% (22)\\
Error gradient (G) & 20 & 0 & 87.2\% (41)\\
Output PP (C2) & 26 & 2 & 95.7\% (45)\\
Supply \tok{GROUP} throughout & 26 & 2 & 95.7\% (45)\\
\midrule
\multicolumn{4}{@{}l}{\emph{Replay of archived scores and answers}}\\
Bias tuned on development answers & 26 & 2 & 95.7\% (45)\\
Best bias with no losses & 10 & 0 & 66.0\% (31)\\
Best bias with at most one loss & 12 & 1 & 68.1\% (32)\\
Best bias with at most two losses & 26 & 2 & 95.7\% (45)\\
\bottomrule
\end{tabular*}
\end{table}

The development search selected the gradient contrast D (128 neurons in layer~16, strength~4). The random edit matched its layer, neuron count and projected norm. At one loss, D repaired ten more errors than the best archived constant bias (Table~\ref{tab:group-by}). Allowing a second loss let the bias match both Output PP and supplying \tok{GROUP} throughout. The two losses under forced \tok{GROUP} were variants of a single wording. Both queries ended in \tok{LIMIT 1} despite the request for one row per group.

\FloatBarrier
\subsection{OLMo and Tülu steering and paired grades}
\label{sec:olmo-screen-results}

\begin{table}[htbp]
\centering\small
\caption{Original 96 OLMo families. Rates include counts. Paired gains and losses compare coherent success with native decoding. Median seconds per problem include the clean trace for each policy and use synchronized H100 phase timings.}
\label{tab:policies}
\begin{tabular*}{.96\linewidth}{@{\extracolsep{\fill}}lrrrrr@{}}
\toprule
Policy & Key matches & Coherent successes & Gains & Losses & Seconds\\
\midrule
Native greedy & 78.1\% (75) & 77.1\% (74) & -- & -- & 2.38\\
Opening only & 80.2\% (77) & 79.2\% (76) & 9 & 7 & 4.62\\
Direct at opening or later & 82.3\% (79) & 80.2\% (77) & 10 & 7 & 5.00\\
Deferred direct & 86.5\% (83) & 82.3\% (79) & 8 & 3 & 4.85\\
Signed AP with fallback & 78.1\% (75) & 77.1\% (74) & 2 & 2 & 4.96\\
One sampled token & 83.3\% (80) & 81.2\% (78) & 5 & 1 & 4.85\\
\bottomrule
\end{tabular*}
\end{table}

\paragraph{Controls and advancement criteria.}
Opening-only and deferred routing supply $t$ at the opening and first eligible later site, respectively, with native fallback. Eight development timings allowed one temperature-one draw from the full clean distribution at the direct site before greedy continuation.

Sampling chose $r$ on 50 families, $t$ on 17 (two gains) and another token on 29 (three gains). AP timings include proposal, winner checks and decoding (Table~\ref{tab:policies}).

None of three registered comparisons qualified for confirmation, leaving the 320-family reserve closed. First, AP needed two net gains over direct routing and a positive net gain over native. Against direct routing it gained five and lost eight (two-sided exact binomial $p=0.581$). Paired differences versus direct and native were $-3.1$ and $0.0$ percentage points (descriptive 95\% percentile intervals $[-10.4,+4.2]$ and $[-4.2,+4.2]$, 10,000 family resamples, PCG64 seed 20261211). Second, adding AP's margin change to a four-fold predictor of opening versus deferred routing yielded 77 successes versus 81 with clean features alone. Third, on the first 32 eligible families, development-pooled Output PP rankings yielded 23 successes versus 26 for individually ranked gradients (zero gains, three losses). Pooled gradients also gave 23.

\paragraph{Directions and locations.}
We varied direction on Output PP neurons, then varied which neurons received the gradient offsets at a fixed count and dose, sampling random sets uniformly (Table~\ref{tab:margin-controls}).

\begin{table}[htbp]
\centering\small
\setlength{\tabcolsep}{2pt}
\caption{OLMo outright wins for $t$ on two 96-family panels and descriptive coherent success on the first 32 original families. Entries give percentages (counts), numbered rows repeat random draws on the same families and dashes mark untested or inapplicable comparisons.}
\label{tab:margin-controls}
\begin{tabular*}{.79\linewidth}{@{\extracolsep{\fill}}lrrr@{}}
\toprule
& \multicolumn{2}{c}{Wins for $t$} & Coherent\\
\cmidrule(lr){2-3}
Intervention & Original & Follow-up & success (32)\\
\midrule
Native decoding & --- & --- & 68.8\% (22)\\
Direct routing & --- & --- & 93.8\% (30)\\
\midrule
\multicolumn{4}{@{}l}{\emph{On Output PP neurons}}\\
Signed AP & 27.1\% (26) & 25.0\% (24) & 71.9\% (23)\\
Random direction 1 & 0.0\% (0) & 0.0\% (0) & 71.9\% (23)\\
Random direction 2 & 1.0\% (1) & 0.0\% (0) & 71.9\% (23)\\
Random direction 3 & 3.1\% (3) & 1.0\% (1) & 68.8\% (22)\\
Gradient & 39.6\% (38) & --- & 78.1\% (25)\\
\midrule
\multicolumn{4}{@{}l}{\emph{Gradient on other neuron sets}}\\
Random set 1 & 19.8\% (19) & --- & 71.9\% (23)\\
Random set 2 & 17.7\% (17) & --- & 68.8\% (22)\\
Random set 3 & 22.9\% (22) & --- & 71.9\% (23)\\
Gradient-ranked & 51.0\% (49) & --- & 81.2\% (26)\\
\bottomrule
\end{tabular*}
\end{table}

On Output PP neurons, the gradient beat signed AP's margin 93 times, tied once and lost twice. On the first 32, gradients on those neurons retained all three random sets' coherent successes and added two. Ranking by absolute gradient added another.

\begin{figure*}[!t]
\centering
\includegraphics[width=\linewidth]{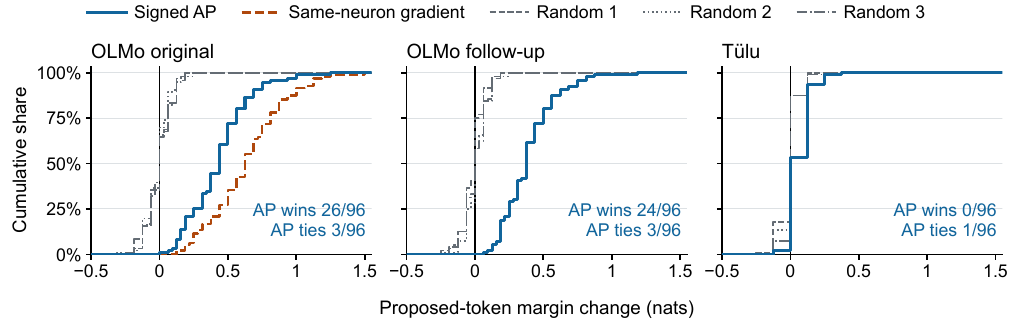}
\caption{Change in the proposed token's margin over its strongest rival, with 96 families per panel. Each curve gives the share at or below a given change. Zero on the horizontal axis means no change. Wins require a positive final margin and ties a final margin of zero. Median changes under signed AP were $0.438$, $0.375$ and $0.000$ nats, respectively. The three random directions and the original OLMo gradient use AP's neurons and match its projected norm. The follow-up checkpoints made their own proposals on the same questions.}
\label{fig:margin-cohort}
\end{figure*}

\begin{figure}[htbp]
\centering
\begin{minipage}[t]{.48\linewidth}
\centering
\includegraphics[width=\linewidth]{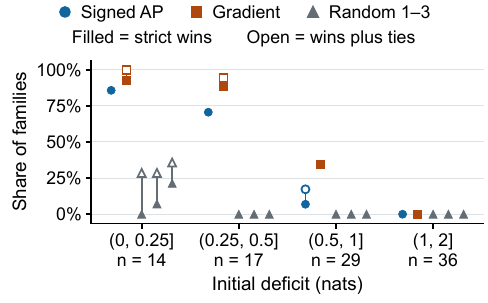}
\caption{Original OLMo wins by initial deficit, holding neurons fixed within each family across five edits. Filled marks count full-vocabulary margin increases exceeding the deficit. Open marks include ties. Triangles give random directions 1--3 from left to right.}
\label{fig:deficit}
\end{minipage}\hfill
\begin{minipage}[t]{.48\linewidth}
\centering
\includegraphics[width=\linewidth]{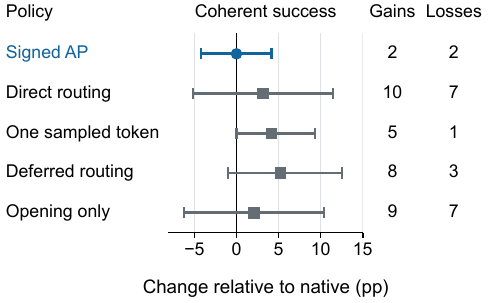}
\caption{Paired coherent success relative to native decoding (74/96) in percentage points. Whiskers show descriptive 95\% percentile intervals from 10,000 family resamples.}
\label{fig:coherent-outcomes}
\end{minipage}
\end{figure}

\paragraph{Deficits and solution quality.}
Of 26 AP wins, 24 began within half a nat of $r$ (31 families). Three proposals tied for first. The next 29 families, with deficits $(0.5,1]$ nats, accounted for eight of the gradient's 12 additional wins. Above one nat the proposal never won under either edit (36 families, Figure~\ref{fig:deficit}). Figure~\ref{fig:coherent-outcomes} compares paired solution grades.

\begin{table}[htbp]
\centering\small
\setlength{\tabcolsep}{2pt}
\caption{Original OLMo panel. Top, rates (counts) for 96 families per state and token. Bottom, edited winners and fallbacks among the 17 families where switching from $r$ to $t$ on the clean state changed coherent success.}
\label{tab:utility}
\begin{tabular*}{.67\linewidth}{@{\extracolsep{\fill}}llrr@{}}
\toprule
State & Token & Key matches & Coherent successes\\
\midrule
Clean & $r$ & 78.1\% (75) & 77.1\% (74)\\
      & $t$ & 82.3\% (79) & 80.2\% (77)\\
Edited & $r$ & 78.1\% (75) & 78.1\% (75)\\
       & $t$ & 82.3\% (79) & 79.2\% (76)\\
\midrule
\end{tabular*}\par
\begin{tabular*}{.67\linewidth}{@{\extracolsep{\fill}}lrrr@{}}
Effect of clean $t$ & $t$ wins & $r$ wins & Fallback\\
\midrule
Helps (10) & 20.0\% (2) & 70.0\% (7) & 10.0\% (1)\\
Harms (7) & 28.6\% (2) & 71.4\% (5) & 0.0\% (0)\\
\bottomrule
\end{tabular*}
\end{table}

\paragraph{Which proposals helped?}
Clean $t$ repaired 10/22 failures and spoiled 7/74 successes. Of AP's 26 switches, two helped, two harmed and 22 preserved the clean grade. Supplying $r$ reversed both harms. All eight helpful proposals AP passed over also worked on the edited state (Table~\ref{tab:utility}).

Copying gained two solutions and lost two. Continuing from the edited state after AP's choice added one gain and one loss (Eq.~\ref{eq:choice}). Three ties and a third-token win returned native for both policies, contributing zero to both terms. On problem 3897, $t$ beat $r$ by 0.4375 nats but trailed \tok{\textvisiblespace Six} (19198) by 0.1875. We tested $r$ and $t$ on both states, with no matched replay of \tok{\textvisiblespace Six}.

At least one token succeeded on 84/96 clean and 83/96 edited states, covering 84 distinct families.

\paragraph{Masked assessment.}
Two independent model sessions saw each distinct response, question, reference and termination status with policy identities hidden. The rubric read in part
\begin{quote}\small
Evaluate whether the final answer is unambiguous and matches the question, and whether the reasoning supports it without an unresolved material error. Accept valid alternative methods and explicit self-corrections. Set \tok{coherent\_correct\_eos} to true only if the response reaches EOS and meets both the answer and reasoning criteria. Record the final answer and a brief reason.
\end{quote}
Reviewers flagged ambiguities and assessed answers independently of the numeric parser. They accepted, for example, 3,600 centimeters for 36 meters (follow-up 3200). Masked pairs agreed on all 375 screen grades (285 successes), 156 replay grades and 28 matched-dose primary grades. We froze grades before unmasking and counted each family once per policy despite shared responses. At fixed $r$, detergent (4103) gained coherence. At $t$, reading (1530) lost both grades and pursuit (5616) gained a key match.

\paragraph{Two-choice audit.}
Testing both tokens added 16 detections on each OLMo panel (Table~\ref{tab:fixed-action}). On each, 12 involved identical free responses with $r$ winning outright on both states. In four original and three follow-up cases, AP chose $t$ and copying missed a change after $r$. The remaining follow-up case fell back on a tie. No extra original detection changed a grade.

Three follow-up Gaussian directions matched AP's neurons and projected norm within 2\%. All 1,440 responses reached EOS. AP changed the suffix after $r$ only, $t$ only, both or neither on 17, 20, 1 and 58 original families and 21, 18, 9 and 48 follow-up families. At AP's choice the follow-up had four key gains and no losses. Each gain also occurred under at least one random edit given that token.

\paragraph{Changes in coherent success on the OLMo follow-up.}
Masked Claude and Astra sessions agreed on 296/302 distinct responses. Masked adjudication graded the other six as failures before unmasking.

Of 96 families, native, direct, copy and AP solved 77, 78, 80 and 82 coherently, respectively, and the three matched random policies solved 78, 77 and 79. All activation policies return the native response on ties or third-token wins. Copy recovered three of AP's six gains over native. Two more retained $r$ and also succeeded under direct routing. Only Iris required the edit among these controls (Table~\ref{tab:iris}). AP gained three and lost one against copy.

We also held AP's choices fixed across states in a retrospective replay. AP selected $r$ on 69 families and $t$ on 24, with three native fallbacks. Following that same rule gave 80 coherent solutions on the clean state, 82 on AP and 80, 80 and 81 on the three matched random states. Each of AP's three gains over clean copy (2359, 5070 and 6775) occurred under at least one random edit. None reproduced AP's loss on 6241.

The registered comparison counted a family once if coherence changed at either fixed token. AP and random direction~1 changed four families in common, three under AP alone and two under random alone (7/96 versus 6/96). At $r$, AP gained two and random gained one without losses. At $t$, each gained one and lost four.

For the $+1.04$ percentage point difference we subtracted the random-only exact 97.5\% binomial lower bound from the AP-only upper bound at the same level. The conservative one-sided 95\% upper bound of $+8.61$ points exceeded the registered $+5$-point limit, leaving the comparison unresolved. Each original grade set also exceeded it ($+7.07$ and $+8.61$).

By key alone, each changed 6/96 families, four in common. Across AP and three random edits we replayed all 20 fixed-token coherence changes on ten families in both directions in BF16. One later override reproduced the opposite trace through EOS in 32/40 directions (12 pairs both ways, eight one way). Four comparisons concerned losses at $t$ despite matching keys on oranges (6241, AP) and marbles (6497, AP and random~1 and~3). All eight releases matched the key through EOS, five exactly reproducing the target text.

\phantomsection\label{sec:olmo-targeted-review}
\paragraph{Sensitivity to masked grading.}
One human and four model sessions graded 92 selected transcripts while masked to policy. The packet covered changes, disputes, differences missed by copying and unchanged controls (39 responses from 17 original families and 53 from 19 follow-up families). Two Opus sessions used different orders. We compared the human draft with Gemini Neon High and Carbon High before freezing the first pass. Correcting six truncated answer fields changed no verdicts.

All five first passes agreed on 83/92, including both sides of the BF16 pyramid and minibus losses. The human accepted exactly the 59 answers matching the displayed key after currency and separator normalization. All nine disputes had matching answers. After freezing the first pass, the still-masked human adopted Carbon's nine judgments, reproducing its binary grades.

\begin{table}[!ht]
\centering\small
\setlength{\tabcolsep}{3pt}
\caption{Each review replaces every occurrence of a reviewed response, preserving all other grades. Passes cover the 92 selected transcripts. Other columns use the 96 follow-up families, comparing returned AP with native and copy, then counting changes at either fixed token under AP and random direction~1. The one-sided 95\% upper bound is in percentage points.}
\label{tab:olmo-grade-sensitivity}
\begin{tabular*}{.98\linewidth}{@{\extracolsep{\fill}}lrrrrrrrrr@{}}
\toprule
 & & \multicolumn{3}{c}{Coherent solutions} & \multicolumn{2}{c}{Gains / losses} & \multicolumn{3}{c}{Fixed-token changes}\\
\cmidrule(lr){3-5}\cmidrule(lr){6-7}\cmidrule(lr){8-10}
Grade source & Passes & Native & Copy & AP & vs.\ native & vs.\ copy & AP & Random & Upper bound\\
\midrule
Archived & 52 & 77 & 80 & 82 & 6 / 1 & 3 / 1 & 7 & 6 & $+8.61$\\
Human first pass & 59 & 78 & 81 & 85 & 8 / 1 & 4 / 0 & 6 & 6 & $+7.07$\\
Either Opus session & 55 & 77 & 80 & 84 & 8 / 1 & 4 / 0 & 7 & 7 & $+7.07$\\
Neon & 52 & 76 & 80 & 82 & 7 / 1 & 3 / 1 & 6 & 5 & $+8.61$\\
Carbon or reconciled & 50 & 76 & 80 & 82 & 7 / 1 & 3 / 1 & 7 & 6 & $+8.61$\\
\bottomrule
\end{tabular*}
\end{table}

Every substitution leaves the comparison unresolved (Table~\ref{tab:olmo-grade-sensitivity}). On the original panel AP always solved 74 and native solved 74 except under the human first pass (75). The selected packet cannot estimate agreement elsewhere.

\paragraph{Solutions available at either choice.}
At least one token yielded a coherent solution on 89 clean and 87 edited follow-up states (86 both, three clean only, one edited only, six neither). Clean coverage stayed 89 under all reviews. Edited coverage was 89 for the human first pass, 88 for either Opus and 87 for Neon, Carbon or reconciliation. Archived random coverage was 88, 89 and 87. By key alone both clean and AP covered 87.

\paragraph{What testing the other token revealed.}
Copying detected four families with coherence changes. Both choices exposed three more losses at $t$ when AP chose $r$ outright (Table~\ref{tab:olmo-extra-fixed-losses}). On marbles the wording also differed at $r$. Both states gave 18 at $t$, but the edited calculation misstated Mario's share. The human first pass and Neon accepted it, reducing their two-choice counts to six.

\begin{table}[!ht]
\centering\small
\caption{Additional follow-up losses under archived coherence grades. Each pair of grades gives success (1) or failure (0) for $r$ and $t$, respectively. Positions count from zero at response start. Unanimity requires all five initial passes to confirm the loss at $t$.}
\label{tab:olmo-extra-fixed-losses}
\begin{tabular*}{.82\linewidth}{@{\extracolsep{\fill}}lrrrll@{}}
\toprule
Problem & Clean $(r,t)$ & AP $(r,t)$ & Position with $t$ & Text differs at $r$ & Unanimous\\
\midrule
Pyramid (1598) & $(0,1)$ & $(0,0)$ & 11 & No & Yes\\
Minibus (286) & $(0,1)$ & $(0,0)$ & 16 & No & Yes\\
Marbles (6497) & $(1,1)$ & $(1,0)$ & 14 & Yes & No\\
\bottomrule
\end{tabular*}
\end{table}

\phantomsection\label{sec:olmo-precision-replay}
\paragraph{Precision checks on selected OLMo replays.}
At fixed $t$ on four selected families, archived BF16 execution recovered both traces in 9/9 pairs and incremental execution in 4/9, matching both full score vectors at the cut in 2/9. We used incremental FP32 on the four trace matches and matched full prefill otherwise. The BF16 checkpoint used FP32 arithmetic and caches with autocast and TF32 disabled. All cut winners and ties persisted, but five later divergences disappeared. These checks use numerical grades.

\begin{table}[!ht]
\centering\small
\caption{Pyramid problem in the archived BF16 OLMo follow-up. Each column supplies one token immediately after \tok{500}. Both free responses choose \tok{+}. The correct height-plus-width sum is 1,274.}
\label{tab:pyramid-audit}
\begin{tabular}{lrr}
\toprule
State & Supply \tok{+} & Supply \tok{feet}\\
\midrule
Clean & 1,560 & 1,274\\
Edited & 1,560 & 1,020\\
\bottomrule
\end{tabular}
\end{table}

After \tok{500}, AP's 128 layer-3 neurons at 12\% dose raised the unfiltered temperature-one probability of $t=\text{\tok{feet}}$ from 24.16\% to 29.61\% in BF16. Neurons~3003 and~4581 led by signed score and absolute offset. In both precisions the clean and edited states continued \tok{feet tall} with \tok{plus} and \tok{and}, respectively, at offset 11. In FP32 swapping that word reproduced both opposite traces through EOS (1,274 clean, 1,040 edited). In BF16 either substitution gave 1,274, reproducing only the clean trace (Table~\ref{tab:pyramid-audit}). Matched FP32 prefill removed AP's minibus loss but preserved random direction~1's loss. Both FP32 marbles states converged to a keyed yet inconsistent archived response.

Neon and Carbon rejected two further masked transcripts, a marbles response shared by three BF16 replays ($36\times4/9=12$ instead of 16) and a pyramid response shared by two FP32 releases (1,040). The human resolved marbles flags without separately grading this pair.

\paragraph{Coverage and losses with a fixed token.}
Copying missed 16/38 affected original OLMo families, 16/48 on the follow-up and 20/46 on Tülu (Table~\ref{tab:fixed-action}).

A hidden key loss requires identical policy responses, including fallback, but a lost key match after supplying a fixed candidate. The qualifying families depend on the edit.

Tülu had four AP losses at fixed tokens across all 96 problems versus one, three and three under random edits. Only AP lost key matches among unchanged policy responses.

\subsection{Second-checkpoint audit on Tülu}
\label{sec:tulu-x1}

We repeated the 96-question GSM8K follow-up on Tülu~3 8B SFT (\texttt{f2a0b46}). Tülu chose its own prefixes, proposals and neurons under the OLMo rules. One fixed-candidate question hit the 1,024-position cap identically in all five states. We compared token IDs and stop status. Neither AP nor any random edit made $t$ win outright. AP fell back on one tie. All 20 extra AP detections had identical policy responses, including that fallback (Figure~\ref{fig:two-choice-audit}).

The two hidden numerical losses among 70 identical policy responses involved cards and oranges (6241). Both free card counts were 32. After \tok{First}, AP used the wrong remainder and answered 67.556 versus 32 on clean and all random states. Random directions~2 and~3 also lost oranges but changed the policy response. Of five free key gains, one merely added an explicit answer line to a derivation already yielding eight.

\paragraph{Follow-up scores and answers.}
AP raised $t$'s margin on all 96 OLMo questions and 45 on Tülu versus 12 per Tülu random direction (Figure~\ref{fig:margin-cohort}). Numerical matches through EOS rose from 76 to 83 on OLMo and 74 to 78 on Tülu. Matched random policies gave 78, 77 and 78 on OLMo and 75, 76 and 75 on Tülu.

\paragraph{Two correct numerical answers after unchanged openings.}
Iris's party (6775) was the only gain shared by both checkpoints. Tülu kept its native opening there (Table~\ref{tab:iris}, Appendix~\ref{sec:partial-replay}) and on the knife problem below.

For two four-knife sets at \$80 each (3844), Tülu kept $r=\text{\tok{The}}$ over $t=\text{\tok{Elizabeth}}$ (128 layer-3 neurons at 12\%, neuron~12461 first by signed score). Clean and all random policies charged \$80 per knife. AP divided \$160 by eight for \$20, also reached after clean \tok{Elizabeth}.

\begin{figure}[htbp]
\centering
\includegraphics[width=\linewidth]{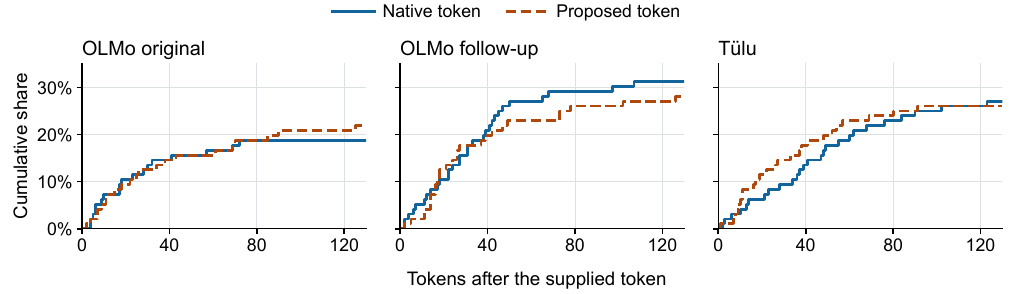}
\caption{First difference between the clean and signed AP responses. We hold the earlier prefix fixed and count offsets from the supplied token at position zero. Each curve uses all 96 families, including identical responses. We compare token IDs and termination through EOS or the 1,024-token limit, including the prefix and supplied token. All first differences occurred within the 130 tokens shown.}
\label{fig:divergence-offsets}
\end{figure}

After Tülu's native token, wording or termination differed on 13/96 families within 40 tokens and 26/96 by the end (Figure~\ref{fig:divergence-offsets}).

\FloatBarrier
\section{Causal replay and controls with the same token}
\label{sec:replay-checks}

\subsection{Exact replay procedure}
\label{sec:replay-procedure}

Algorithm~\ref{alg:replay} follows one recorded response (the target) using the other state's cache and budget. Each time we supply a token, we let a separate copy finish greedily to see what would happen if we stopped intervening there. The running state continues to follow the target.

\begin{algorithm}[H]
\caption{Reproduce a recorded response on the other state}
\label{alg:replay}
\small
\begin{algorithmic}[1]
\INPUT Recipient state at prefix $x$, the other state's $m$ target tokens $y_1,\ldots,y_m$ after $x$ through EOS, shared budget and greedy decoder
\OUTPUT Override count $K$, positions and saved responses $U_0,\ldots,U_K$
\STATE Set $K\gets 0$. Let a copy of the recipient state finish greedily and save its response $U_0$.
\FOR{$i=1,\ldots,m$}
  \STATE Read the running state's greedy choice $v_i$ after $x$ and the preceding target tokens $y_{<i}=(y_1,\ldots,y_{i-1})$.
  \IF{$v_i\ne y_i$}
    \STATE Record position $i$ and set $K\gets K+1$.
    \STATE Supply $y_i$ to the running state.
    \STATE Let a copy of that state finish greedily and save its response $U_K$.
  \ELSE
    \STATE Accept $v_i$ in the running state.
  \ENDIF
\ENDFOR
\STATE Verify the running replay's token IDs, length and EOS against the target. Return $K$, positions and responses or mark a failed check unresolved.
\end{algorithmic}
\end{algorithm}

For greedy decoder $D_e$ with the recipient's usual tie rule and target $y_{1:m}$ through EOS,
\begin{equation}
K_{e\to y}=\sum_{i=1}^{m}
  \mathbf{1}\{D_e(x,y_{<i})\ne y_i\}.
\label{eq:overrides}
\end{equation}
This is the minimum for exact replay by single-token substitutions. Every exact replay visits every target prefix. Each mismatch requires an override, including EOS if needed, and these suffice. This argument requires a verified target and unchanged incremental computation. Fewer overrides may recover the answer alone.

Each $U_j$ includes the history through the first $j$ overrides and the continuation generated from there. Thus $U_0$ is the recipient's free response and $U_K$ is the exact target.

\paragraph{Exact paths.}
Across 80 directed replays on 40 original OLMo families, 64 required one override, 12 required two and four required three (Table~\ref{tab:replay}). We verified both free responses, available scores and prior releases, zero-offset parity, each pre-override winner and budget.

\paragraph{Immediate switches.}
After an immediate switch to $t$, a single substitution reproduces the edited response on the clean state exactly when the two continuations agree at $t$. To reproduce the clean response on the edited state, they must agree at $r$. Two gradient-ranked switches failed both tests.

The 24 follow-up AP switches matched both ways on 14, only forward on three, only in reverse on five and neither way on two. Forward-only matches (four original, three follow-up) hide a change at $r$ from copying. On the original panel, fixed-token differences occurred for 12/26 immediate switches, all 14 delayed divergences and 12/52 identical free pairs without fallback.

\paragraph{What a supplied choice explains.}
Of eight helpful proposals AP passed over, seven trailed $r$ by 0.125--0.875 nats and one tied. Seven were direct-routing successes AP missed (six $r$ wins, one tie). On detergent, AP solved the problem with $r=\text{\tok{Abraham}}$ and also after supplied $t=\text{\tok{The}}$.

\subsection{Grading partial replays}
\label{sec:partial-replay}

\begin{table}[ht]
\centering\small
\caption{Gains and losses for $U_j$ versus $U_0$ on paths with $K\ge j$. Arrows point from recipient to target.}
\label{tab:partial}
\begin{tabular*}{\linewidth}{@{\extracolsep{\fill}}llrrr@{}}
\toprule
Direction & $j$ & Paths & \shortstack[r]{Key\\matches} & \shortstack[r]{Coherent\\successes}\\
\midrule
Clean $\to$ AP & 1 & 40 & 2 / 2 & 3 / 2\\
& 2 & 10 & 0 / 0 & 0 / 0\\
& 3 & 4 & 0 / 0 & 0 / 1\\
\midrule
AP $\to$ clean & 1 & 40 & 1 / 1 & 2 / 2\\
& 2 & 6 & 0 / 1 & 0 / 1\\
\bottomrule
\end{tabular*}
\end{table}

\paragraph{Detergent.} At fixed \tok{Abraham} (4103), both states give \$11. Clean calls the \$41 left after subtracting \$19 from \$60 the amount spent. AP subtracts \$19 from the actual \$30 spent. After 41 tokens, substituting \tok{30} for \tok{19} after $60-$ reproduces the repair and the reverse substitution restores the faulty derivation. AP breaks a clean tie by 0.03125 nats. Two of three matched random directions reproduce the full repair.

\paragraph{Reading at a supplied opening.} Both free responses failed on Miles's reading (1530). Switching clean $r=\text{\tok{He}}$ to $t=\text{\tok{Miles}}$ yields 60 comic pages and 128 total. AP with $t$ counts 59 and returns 127. After 90 generated tokens, supplying \tok{60} on AP restores the full correct suffix. Supplying \tok{59} on clean restores the error but wording diverges six tokens later.

Thus exact forward replay loses an intermediate success (Table~\ref{tab:partial}). Across reading and detergent all four swaps recovered the target grade and three reproduced the suffix.

\paragraph{A gain after the chosen token.}
Iris's party (6775) accounted for the only overlap between OLMo's eight and Tülu's five free numerical gains. On both checkpoints \tok{There} and \tok{Iris} have IDs 2684 and 66821. OLMo's clean responses counted 14 children and two other guests, omitted seven adults and added one extra person. AP raised the margin of \tok{Iris} from $-0.25$ to $+0.0625$ nats. Only here on the follow-up did free OLMo AP match the key after both clean choices failed (Table~\ref{tab:iris}).

\begin{table}[htbp]
\centering\small
\caption{Guests at Iris's party (key 23). Bold marks free answers. OLMo used $r=\text{\tok{There}}$, $t=\text{\tok{Iris}}$. Tülu reversed these roles and fitted its own offsets.}
\label{tab:iris}
\begin{tabular*}{.77\linewidth}{@{\extracolsep{\fill}}llrr@{}}
\toprule
Checkpoint & State & Supply \tok{There} & Supply \tok{Iris}\\
\midrule
OLMo & Clean  & \textbf{17} & 17\\
     & Edited & 16 & \textbf{23}\\
\midrule
Tülu & Clean  & 23 & \textbf{16}\\
     & Edited & 23 & \textbf{23}\\
\bottomrule
\end{tabular*}
\end{table}

With each of the three random edits, OLMo chose \tok{There} and failed. Two reproduced AP's full solution after supplied \tok{Iris}.

Tülu used 128 layer-3 neurons at 12\% dose, with neuron~11450 first by signed score. It kept \tok{Iris} ahead by 0.25 nats. Clean \tok{There} already worked and two random edits solved the problem freely.

\paragraph{A later choice at Iris's party.}
With \tok{Iris} supplied on OLMo, both states reached $3+4=7$ before diverging at zero-based offset 24. Substituting \tok{\textvisiblespace a} (264, starting \emph{aunts and uncles}) for \tok{\textvisiblespace of} (315, starting \emph{of her parents' siblings}) reproduced all 116 edited tokens on clean. The reverse restored all 88 clean tokens, counting the supplied opening. Forward replay from the free clean response therefore needs two overrides, beginning with \tok{Iris}.

\paragraph{Pursuit.} On problem 5616 ($r=\text{\tok{X}}$, $t=\text{\tok{The}}$), a dragon must close $600-120=480$ feet at $30-15=15$ feet per second. In forward replay, responses $U_0$ through $U_3$ give 32, 40, 32 and 32 seconds. Clean and $U_2$ derive the closing speed. The final override reproduces AP's answer by dividing by the runner's speed, also 15, without deriving the closing speed.

\FloatBarrier
\subsection{Replay cost and first-divergence coverage}
\label{sec:ap-closeout-cost}
At eight calibration sites OLMo tested layers 3, 7 and 18 at 4\% and 12\% projected doses. Layers 3 and 7 each solved four. Layer 3 won the tie by repairing one at the native choice. Tülu reused this setting without recalibration.

Across 192 OLMo problems we could test copying AP's choice using the saved native and AP responses and the test of $t$. At $r$ we had both responses, at $t$ the proposal test covered copying, and fallback returned native. This audit found all four archived gains and five losses in 334 additional releases (29,152 suffix tokens, including EOS and excluding supplied tokens). Completing both choices added 57 releases and 5,240 tokens, detecting seven more families with text or termination differences and no further grade changes.

All 384 pairs agreed on the first free token. Later differences affected 96 pairs across 86 families. Each of nine grade changes involved one action (three gains at $r$, one gain and five losses at $t$), with first divergence at free tokens 2--90.

For losses alone we reused grades, otherwise checking clean first at $r$ and edited first at $t$. We skipped the counterpart once loss was impossible. All five losses were recovered in 225 releases and 20,282 additional suffix tokens, 41.0\% fewer than the full grid. Costs exclude grading.

Figure~\ref{fig:two-choice-audit} compares detection at fixed budgets, including all six matched random edits.

Separately, at fixed $r$ we retrospectively ranked sites by the smallest clean top-two gap through EOS or response index 160, without continuation grades. Four sites per trace used 720/15,516 logged OLMo positions (4.6\%) across 84 original families excluding 12 pilots and all 96 follow-ups. Twelve traces exceeded the score horizon. The shortlist covered 44/44 first divergences on OLMo and 23/26 on the same 96 follow-up questions on Tülu.

\subsection{Replaying a line break in a two-column query}
\label{sec:tulu-sql}

\paragraph{The original 56 selected requests.}
We screened 36 request pairs on Tülu~3 8B SFT (\tok{f2a0b46}, greedy FP32, 160-token cap). Full-answer repairs by same-prefix substitutions across wording splits determined task eligibility. Only development wordings determined the offsets. Task p02 sorted by value with identifier tie breaks. Of 84 requests in seven unseen wording groups, we retained the 38 correct under both grades and 18/46 errors repaired by newline on four databases. These errors omitted rows missing an unrelated value.

C2 (Appendix~\ref{sec:co-fit}) used layer~17 neurons 4296, 9632, 14156, 2044, 9431, 12230, 10212 and 5228 at four times the median fitting down-projection output norm. On all 56 it changed the first comma (11) to newline (198). We supplied that token on the clean state and let both runs continue to EOS. After \tok{SELECT title} and newline, clean continued with \tok{FROM books} and C2 first added \tok{, pages}.

On four databases C2 and copy both repaired 18, losing one and 25 respectively. Forty more databases exposed hard-coded tie breaks. Both repaired the same 16 under this strict check. C2 solved 49 versus 27 for copy. All 22 additional copy losses dropped the second column across five wordings. A post hoc clean comma-plus-newline token (345) supplied punctuation C2 generated later. It preserved the same 33 successes and recovered 15/16 strict C2 repairs (48 total). It repaired ten further strict errors among 28 excluded requests without a matched C2 comparison.

\paragraph{Reusing the same offsets on 240 new requests.}
We crossed 20 new wordings per sort direction with six new schemas, requiring two columns sorted by the second, then increasing identifier. We retained every request and froze checkpoint, C2, site rule, precision and budget. All five arms terminated before the cap (stop IDs 128001, 128008, 128009). We compared ordered results on four databases and 40 additional ones. Both checks credited 114 native queries. The prespecified clean comma-plus-newline control solved 166 on four and 165 on all 44 (Table~\ref{tab:tulu-new}).

The first comma separated \tok{SELECT} columns on 218 requests and first appeared in \tok{ORDER BY} on 22. All five conditions failed on those 22. Free C2 chose newline on all 218 and 12 of the 22, comma on seven and \tok{\textvisiblespace ASC} (20382) on three. Clean replays of the last token are missing, all on C2 failures. Supplying C2's actual choice on the clean state gave 73 successes among 237 observed, bounding the total at 73--76. The runner reused the free continuation when the state chose the supplied token.

\paragraph{Holding each separator fixed.}
C2 with newline fixed matched free C2's strict grades throughout. Given newline, C2 solved 167/240 versus 73/240 on the clean state. All 95 gains and the one loss occurred among the 230 free-newline cases. Clean selected one column in 93 gains and three in two. This comparison improved 27 wording groups, tied 12 and worsened one. Given comma, C2 solved 108/240 versus 114/240 (one gain and seven losses).

The changes in percentage points were $+39.17$ $[28.33,50.42]$ at newline and $-2.50$ $[-4.58,-0.42]$ at comma. The interaction was $+41.67$ $[30.83,52.50]$. Free C2 versus clean comma plus newline gave seven gains and five losses ($+0.83$ points, $[-3.33,5.42]$). The descriptive 95\% intervals use exact percentile bootstrap quantiles, resampling 40 wording IDs with replacement and keeping each wording's six schemas together. They condition on these schemas.

\paragraph{Which repairs did the clean alternatives cover?}
All 59 free C2 repairs used newline, so the three missing clean \tok{\textvisiblespace ASC} runs cannot change the overlap in Table~\ref{tab:paired-repairs}. Of the 21 repairs reproduced by clean newline, 19 also succeeded with the joint token. The joint token succeeded on 35 of the other 38. Counting zero outside the 59 repairs gives $(35-2)/240=+13.75$ percentage points of additional overlap with C2 repairs (descriptive 95\% interval over wordings $[7.08,21.25]$). This retrospective comparison restricts credit to C2 repairs. The policy comparison in Table~\ref{tab:tulu-new} counts every request.

Across all 240, at least one clean choice succeeded on 135 requests with comma or newline, 168 with comma or the joint token and 170 with all three. The three choices together covered six C2 failures and missed three C2 successes. In the latter three cases the joint token introduced a spurious non-null filter on a comment, defect or credit column. Of three other logged clean alternatives (IDs 1174, 5871 and 17514), token 17514 (\tok{,f}) recovered one of these requests (\tok{n01\_A\_A10\_v3}). Two repairs remained outside all six clean choices. These totals use outcomes in hindsight.

\paragraph{Where continuations diverged.}
After a supplied newline, 135 pairs differed in generated content and 126 differed immediately. In 110 the first free token changed from \tok{FROM} (31193) to whitespace (257), followed by a comma. Of these, 93 changed from failure to success and 17 remained failures. Both other gains first differed at the fifth free position. After a supplied comma, 17 pairs differed and none did so immediately. Of the eight changes in execution grade, seven first differed at the fourth free position and one at the fifth. These positions locate differences in the recorded continuations. Testing whether changing that token suffices would require a further replay.

\paragraph{Selection and controls.}
Only 21/126 errors met the original clean-newline repair criterion. Clean and C2 solved all 21 after newline. A separate full-search edit (D, 128 layer-21 neurons, strength~6) solved 162/240 freely (53 repairs, five losses). On 94 errors where D chose newline, continuing from the edited state solved 53 and supplying the newline on the clean state solved 18. Both solved all 18 overlapping the original criterion. Among the 53 repairs, changing the clean token from newline to comma plus newline gained 32 and lost two, raising the count to 48 on the same panel.

Given newline, three random edits matched to C2's layer, neuron count and strength solved 131, 18 and 43. Their interactions were $+24.58$, $-20.42$ and $-12.50$ percentage points, compared with $+42.08$ for the separately selected D edit. With eight temperature-one continuations per request and shared noise, C2 versus clean newline averaged 29\% versus 18\% strict success on 126 native errors and 64\% versus 45\% on 114 successes. Averaging over the eight samples gave a newline-minus-comma interaction of $+16.25$ points compared with $+41.67$ under greedy decoding. The sampling study omitted the joint token. The BF16 repeat covered only the original 56. Against saved FP32 native grades, free C2 again repaired 16 and lost five under strict grading, with 49/56 texts identical across precisions. Clean BF16 newline repaired 15 and lost 27.

The development-selected residual mean-difference vector (layer~14, multiplier~16) and length-matched random direction solved 26/240 and 40/240 freely, respectively, and none with newline supplied.

\paragraph{Using forecasts to reduce search.}
For the earlier 444-request archive, we forecast score changes from clean gradients and offsets, correcting on 11 prior searches. Before measuring edits we froze rankings by the fraction of errors switching to the proposal minus the fraction of successes switching away. We tested the top forecast, the best measured among the top 50 and full search. Across 439 development requests and eight tasks, the shortlist required 21,950 candidate--request scores versus 842,880 for 1,920 settings per task. Counts exclude screening, gradient and state capture, extra strengths and decoding. We did not time the shortlist separately.

\begin{table}[htbp]
\centering\small
\caption{Earlier Tülu~3 8B SFT repairs/losses versus native at EOS or the 160-token cap. Usual/strict native errors were 110/162 among 444 requests and 20/39 among 103 in the two opposed tasks. The two-column subset had 18/56 errors by either grade.}
\label{tab:tulu-search}
\begin{tabular*}{.96\linewidth}{@{\extracolsep{\fill}}lrrrrrr@{}}
\toprule
 & \multicolumn{2}{c}{All eight} & \multicolumn{2}{c}{Two opposed} & \multicolumn{2}{c}{Two columns}\\
\cmidrule(lr){2-3}\cmidrule(lr){4-5}\cmidrule(lr){6-7}
Selection & Usual & Strict & Usual & Strict & Usual & Strict\\
\midrule
Full search        & 62/20 & 56/24 & 14/0 & 14/0 & 18/1 & 16/5\\
Measure top 50     & 54/27 & 54/27 & 17/0 & 17/0 & 12/22 & 12/22\\
Top forecast alone & 30/91 & 26/79 & 3/42 & 3/23 & 0/0 & 0/0\\
\bottomrule
\end{tabular*}
\end{table}

On the opposed tasks a retrospective task-specific bonus repaired 19 at zero losses versus 17 for the shortlist under usual grading (Table~\ref{tab:tulu-search}). On the 56 two-column requests the model with the layer-21 D edit chose newline 45 times and matched the aggregate grades of the eight-neuron C2 edit.

\FloatBarrier
\subsection{Fixed-token and exact-replay counts}

Fixed-choice comparisons use all 96 families per panel (Table~\ref{tab:fixed-action}). Exact replay requires different free responses without fallback (40 original families, Table~\ref{tab:replay}). The continuations at a supplied token can differ even when the freely generated responses agree.

\begin{table}[ht]
\centering\small
\caption{Each row uses 96 families. Copy compares the policy response with clean replay of its choice, both native on fallback. Either counts differences in tokens or termination at $r$ or $t$ through EOS or cap. Extra gives added percentage points (families) with descriptive 95\% percentile intervals (10,000 paired family resamples, PCG64 seed 20261220). Key changes compare edited with clean. Hidden losses count families losing a key match at either token among identical free responses before (raw) or after fallback (policy). Random rows use the corresponding follow-up panel.}
\label{tab:fixed-action}
\begin{tabular*}{\linewidth}{@{\extracolsep{\fill}}lrrrrrrrr@{}}
\toprule
& \multicolumn{4}{c}{Suffix differs} & \multicolumn{2}{c}{Key gains/losses} & \multicolumn{2}{c}{Hidden losses}\\
\cmidrule(lr){2-5}\cmidrule(lr){6-7}\cmidrule(lr){8-9}
Edit & Copy & Either & Extra (pp) & 95\% interval & $r$ & $t$ & Raw & Policy\\
\midrule
OLMo original AP & 22.9\% (22) & 39.6\% (38) & 16.7 (16) & [9.4, 25.0] & 0/0 & 1/1 & --- & 0/56\\
\midrule
OLMo follow-up AP & 33.3\% (32) & 50.0\% (48) & 16.7 (16) & [9.4, 24.0] & 3/0 & 1/2 & 2/46 & 2/47\\
Random 1 & 18.8\% (18) & 37.5\% (36) & 18.8 (18) & [11.5, 27.1] & 2/0 & 1/3 & 3/77 & 3/78\\
Random 2 & 15.6\% (15) & 29.2\% (28) & 13.5 (13) & [7.3, 20.8] & 1/0 & 1/1 & 0/79 & 1/81\\
Random 3 & 20.8\% (20) & 40.6\% (39) & 19.8 (19) & [12.5, 28.1] & 2/0 & 0/2 & 2/75 & 2/75\\
\midrule
Tülu AP & 27.1\% (26) & 47.9\% (46) & 20.8 (20) & [12.5, 29.2] & 5/1 & 1/3 & 2/69 & 2/70\\
Random 1 & 18.8\% (18) & 41.7\% (40) & 22.9 (22) & [14.6, 31.2] & 2/1 & 2/0 & 0/78 & 0/78\\
Random 2 & 20.8\% (20) & 40.6\% (39) & 19.8 (19) & [12.5, 28.1] & 4/2 & 3/1 & 0/76 & 0/76\\
Random 3 & 24.0\% (23) & 37.5\% (36) & 13.5 (13) & [7.3, 20.8] & 3/2 & 2/1 & 0/73 & 0/73\\
\bottomrule
\end{tabular*}
\end{table}

For OLMo family 4147, random direction~2 lost the key after $t$ and changed the free response. Fallback restored native, counting the loss only under policy. Tülu's AP fallback added one family without a loss.

\begin{table}[ht]
\centering\small
\caption{Minimum overrides $K$ on 40 original OLMo families with different free responses and no fallback. Forward replay reproduces AP on clean, reverse reproduces clean on AP. The lower panel groups one-override matches by first difference at the edited position (immediate) or later (delayed), giving percentages and counts within each row.}
\label{tab:replay}
\begin{tabular*}{\linewidth}{@{\extracolsep{\fill}}lrrrr@{}}
\toprule
Forward $K$ & Reverse $K=1$ & Reverse $K=2$ & Reverse $K=3$ & Total\\
\midrule
1 & 24 & 6 & 0 & 75.0\% (30)\\
2 & 6 & 0 & 0 & 15.0\% (6)\\
3 & 4 & 0 & 0 & 10.0\% (4)\\
Total & 85.0\% (34) & 15.0\% (6) & 0.0\% (0) & 100\% (40)\\
\midrule
First difference & Both & Forward only & Reverse only & Families\\
\midrule
Immediate & 53.8\% (14) & 15.4\% (4) & 30.8\% (8) & 26\\
Delayed & 71.4\% (10) & 14.3\% (2) & 14.3\% (2) & 14\\
All & 60.0\% (24) & 15.0\% (6) & 25.0\% (10) & 40\\
\bottomrule
\end{tabular*}
\end{table}

\FloatBarrier

\subsection{Worked fraction and sale replays}
\label{sec:worked-settings}
\label{sec:repair}
We selected two GSM8K training problems after inspecting responses from DeepSeek-R1-Distill-Qwen-1.5B \cite{deepseek2025r1}. Both examples use DeepSeek revision \texttt{ad9f0ae0864d7fbcd1cd905e3c6c5b069cc8b562}, FP16, scaled dot-product attention and greedy decoding. Supplied tokens count toward the original budget.

\paragraph{Fraction base (5623).}
Of 30 students, one fifth favor math, one third favor English and one seventh of those left favor science \cite{cobbe2021gsm8k}. The original run capped at 512 tokens. A clean replay from the 57-token prefix diverged at token 97. The model took one third of the 24 students left after counting math, counted eight English students and answered that 14 had no favorite subject. It reached EOS after 582 of 768 tokens.

We added a whole-class clarification to one copy of the prompt and a neutral reminder to another. We teacher-forced the same 57 tokens after each cue. For $r=\text{\tok{remaining}}$ and $t=\text{\tok{total}}$, we ranked neurons by the product of the activation difference and the corresponding derivative of the $t$ minus $r$ logit gap. An edit to 32 layer-20 neurons lowered the score of \tok{remaining} while leaving that of \tok{students} unchanged. This third token won. The model counted ten English students and answered 12. A neutral-donor control reproduced the corrected response token for token. Supplying \tok{students} on the clean and edited states gave identical responses through EOS.

\citet{huang2026single} suppressed \tok{remaining} with 30 channels selected across 11 layers. It recovered all 497 tokens of this response, including the shared prefix. We count this as one repair.

To test a paired problem where the fraction applies to the remainder, we used the same cue contrast to fit a second set of offsets targeting the negative logit of \tok{remaining}. Its support shares 11 of 32 neurons with the discovery edit. It first succeeded at norm 7 on the grid $\{3.5,7,14\}$. For the static control we restricted the alignment rule of \citet{huang2026single} to layer 20 and scaled the offsets to the same projected norms. This control and a recipient gradient each succeeded at 3.5 on their own 32-neuron sets. A scalar bias suppressing the rival by 0.390625 nats reproduced the same target and protection traces. We used a narrower authored inverse after a broader version failed the clean coherence check. On the retained inverse the correct \tok{remaining} already led \tok{students} by 12.14 nats. It was preserved through all 276 tokens.

\paragraph{Sale proceeds (4922).}
The fraction repair changes the token at the edited position. In the sale problem, both continuations begin with the same four tokens after the edit. Four people split one \$600,000 sale after \$60,000 in tax. DeepSeek counts four sales and returns \$540,000 per person. At an inspected prefix, supplying $t=\text{\tok{after}}$ instead of $r=\text{\tok{from}}$ starts a correct solution. We use this contrast to select 32 neurons in layer 16. The proposal trails the winner at every dose tested. At projected norm 8 the responses diverge on the fifth token after the edit. The edited model chooses \tok{subtract} and the clean model chooses \tok{multiplying}. Despite a reference to one third, it taxes one sale, divides by four and returns \$135,000.

We supply each operation on both states (Table~\ref{tab:sale-cross}). With \tok{subtract}, the clean and edited continuations take 495 and 373 tokens and yield the same correct share. With \tok{multiplying}, only the edited state gives the correct share.

\begin{table}[htbp]
\centering\small
\caption{Sale-proceeds crossover on DeepSeek 1.5B. The first decision follows the supplied prefix \tok{from the sale by}. The later decision follows a shared \tok{multiplying} history. Suffixes in each of the last two columns agree exactly across states.}
\label{tab:sale-cross}
\begin{tabular}{lrrrr}
\toprule
& \multicolumn{2}{c}{Token 5} & \multicolumn{2}{c}{Token 11 after \tok{multiplying}}\\
\cmidrule(lr){2-3}\cmidrule(lr){4-5}
State & \tok{subtract} & \tok{multiplying} & \tok{number} & \tok{sales}\\
\midrule
Clean & \$135,000 & \$540,000 & \$540,000 & \$135,000\\
Edited & \$135,000 & \$135,000 & \$540,000 & \$135,000\\
\bottomrule
\end{tabular}
\end{table}

After \tok{multiplying}, both states generate \tok{the selling price by the}. Clean chooses \tok{number} and counts four sales. AP chooses \tok{sales} and counts one. Either supplied word reproduces its suffix exactly on both states through EOS (Table~\ref{tab:sale-cross}).

The norm-8 edit at input index 104 was selected by largest full-vocabulary margin for \tok{after}, which stayed negative at both signs on the norm grid $\{0.5,1,2,4,8\}$. The 768-position replay included the four shared tokens in the reported lengths. The later replay required the five intervening tokens to be greedy on both states. A neutral edit on the same neurons reproduced the clean answer, and two gradient controls gave the correct share.

The FP16 \tok{subtract} minus \tok{multiplying} gap moved from $-0.171875$ to $+0.203125$ nats. After \tok{multiplying}, the \tok{sales} minus \tok{number} gap moved from $-0.0625$ to $+0.140625$. A full-forward FP32 check preserved both winners. Of 24 matched random directions on fixed histories, three and eight gave the corresponding targets a strict win, and one and two exceeded the fitted gap. One additional later tie decoded to \tok{number}.

\subsection{Replaying the complete count argument}
\label{sec:count-span}

A separate archive of 384 requests contained 104 native \tok{COUNT} cases with partner edits disabled, comprising 76 incorrect star counts and 28 correct child counts. We intervened at the preceding comma in Qwen2.5-Coder-0.5B-Instruct. Both edits used 32 neurons. The layer-7 edit used a signed contrast of successful and failed contexts ranked by output-embedding alignment at unit strength. The layer-8 edit used a gradient contrast at strength four. The edits differed in layers, neuron locations, directions and doses. We selected the 12 errors whose argument changed under the first edit and the 13 successes lost under the second. All retained \tok{COUNT}. For example, the first changed \tok{COUNT(*)} to \tok{COUNT(lf.owner\_id)} for lift passes at a ski resort. The second changed \tok{COUNT(pp.id)} to \tok{COUNT(*)} for a post office.

We supplied each observed argument including its parentheses on the clean, layer-7 and layer-8 states, then resumed generation from each resulting cache. Greedy FP32 decoding used a repetition penalty of 1.05 and 110 response tokens including the supplied span. We checked 75 archived continuations against token IDs, EOS and four-fixture execution before generating the 75 missing combinations. All 150 reached EOS. Every fixed request--argument comparison gave the same grade on all three states. Of the 50, the layer-7 state matched the clean token sequence and termination on 49 and the layer-8 state on 14. Supplying the corrected argument on the clean state reproduced all 11 layer-7 repairs exactly. Supplying the star there reproduced all 13 layer-8 failures in grade.

\FloatBarrier
\subsection{Auditing the continuation after nine edited positions}
\label{sec:brief-write-audit}

We tested a nine-token adaptation of Brief Write \cite{wu2026briefwrite} on 240 level 4--5 MATH training problems with integer keys, selected by a fixed hash order. Qwen3-1.7B used non-thinking mode, FP16, and greedy decoding. The direction of the edit averaged activation contrasts across five everyday prompt pairs and 32 reply positions. We scaled its norm to 0.8 times the median normal-state norm. At the prespecified block 7, 40 disjoint development problems selected the block output over the input. We added the vector at the last prompt position and the first eight reply positions. We recorded the freely generated native ($A$) and edited ($D$) responses. We then supplied the first nine tokens of each response on the other state and resumed greedy decoding. The four conditions pair each state with each opening.
\[
\begin{array}{lcc}
 & \text{Native opening} & \text{Edited opening}\\
\hline
\text{Clean state} & A & B\\
\text{Edited state} & C & D
\end{array}
\]
We refer to the edited opening and state as \emph{written} in the archived comparisons. The registered outcome required EOS within 4,096 tokens and a last boxed integer matching the answer key. We inspected preliminary results on problems 1--160 before running the remaining 80. The split results are descriptive. No reserve problems were used.

The secondary answer readout (S1) keeps the registered grades for complete responses and prompts for an answer with up to 32 additional tokens for capped runs. S1 uses its frozen first-closing-brace parser for the prompted answer. The same-opening comparison (S2) supplies $D$'s nine tokens to the clean state and to a state with a matched random edit ($D_x$) and compares both with $D$ on the same host.

All registered runs used one host. The S1 continuations and S2 runs used the original host for the final 80 problems and a second host for the first 160. The pooled secondary results combine both hosts. For the first 160 problems, S2 used the written openings generated on the second host. Four differed from the registered openings. The clean-copy EOS count for this group changed from 108 to 109, with six gains and five losses.

\begin{table}[h]
\centering\small
\caption{Correct final answers by split for the Qwen3-1.7B Brief Write audit. EOS applies the registered budget and exact answer grade to the original runs. S1 adds a forced-answer readout only at the cap. Cap counts refer to original clean-copy and written releases. The right block compares clean, randomly edited, and written states with the same written opening on the same host.}
\label{tab:brief-write}
\begin{tabular*}{\linewidth}{@{\extracolsep{\fill}}llrrrrrrrrr@{}}
\toprule
 & & \multicolumn{4}{c}{Original runs} & \multicolumn{2}{c}{At cap} & \multicolumn{3}{c}{Same written opening (S2)}\\
\cmidrule(lr){3-6}\cmidrule(lr){7-8}\cmidrule(lr){9-11}
Problems & Endpoint & $A$ & $B$ & $C$ & $D$ & $B$ & $D$ & $B$ & $D_x$ & $D$\\
\midrule
1--160   & EOS & 94  & 108 & 103 & 92  & 25 & 63 & 109 & 99  & 92\\
         & S1  & 94  & 111 & 104 & 120 & -- & -- & 110 & 117 & 123\\
161--240 & EOS & 48  & 54  & 50  & 50  & 11 & 26 & 54  & 51  & 50\\
         & S1  & 49  & 56  & 54  & 62  & -- & -- & 56  & 59  & 62\\
Pooled   & EOS & 142 & 162 & 153 & 142 & 36 & 89 & 163 & 150 & 142\\
         & S1  & 143 & 167 & 158 & 182 & -- & -- & 166 & 176 & 185\\
\bottomrule
\end{tabular*}
\end{table}

At EOS, retaining the edit added 11 net correct answers at the native opening ($+4.58$ percentage points, paired 95\% bootstrap interval $[-0.42,+9.58]$) and lost 20 at the written opening ($-8.33$ points, $[-13.75,-2.92]$). Under S1, 20 of the 28 losses where the edited response reached the token limit then had a correct boxed answer. On the 98 native failures, free $D$ had nine gains and 15 losses relative to $B$ (Holm-adjusted $p=0.307$). On the 142 native successes, the registered comparison counted a loss if $C$ failed and $B$ to $D$ did not already register a loss. The contrast vector had 11 such losses. The norm-matched random vector had ten under the same definition using its own opening (paired $p=1.00$). The 1\%-norm version of that random vector had three losses in free generation against native (Holm-adjusted $p=0.115$ versus the contrast count of 11). This last comparison uses different endpoints because the small random edit lacks the crossed runs. Neither registered hypothesis was supported.

For a descriptive comparison on the same endpoint, we counted strict gains and losses against native decoding in free generation on all 240 problems. The contrast vector gained 24 and lost 24, the matched random vector gained 20 and lost 22, and the 1\%-norm random vector gained eight and lost three.

On native failures in S2, $D$ gained seven and lost ten against $D_x$ under EOS ($n=98$, paired $p=0.629$). With the S1 readout it gained 15 and lost seven ($n=97$, paired $p=0.134$). In a descriptive subset of 115 problems with distinct native and written openings and correct $A$, $B$, and $D$, the native opening produced seven wrong answers at EOS and one capped response on the written state.

\paragraph{Another opening on the clean state.}
In a separate control ($B_r$), the clean model received the first nine tokens generated freely by the norm-matched random intervention on that problem. These tokens matched the recorded random opening on all 240 problems. The clean model then solved 12 of the 24 problems repaired by the contrast vector, including eight of the 15 it solved with the contrast opening. Choosing between those two supplied openings in hindsight covers 19 of 24 repairs.

On the six MATH repairs missed by both replays in Table~\ref{tab:paired-repairs}, the random opening differed from both the native and written openings. It succeeded on three (\tok{algebra/00487}, \tok{number\_theory/00164} and \tok{number\_theory/00288}). Here the alternative was specific to each problem and required generating another opening. On Tülu the same joint token was available for every request.

\paragraph{Why the order of replay matters.}
In Eq.~\ref{eq:choice}, a change of binary grade from $A$ to $D$ entails one grade change on each two-step path. If $B=C$, the change falls on the token step in one order and on the state step in the other. This occurred on 31 of 48 free MATH grade changes and on 40 of 65 changes from clean comma to edited newline on Tülu. For example, on MATH the path through $B$ first gained 20 answers and then lost 20 in aggregate. Through $C$ it first gained 11 and then lost 11. This allocation describes the two comparisons. It cannot identify an internal computation.

\paragraph{Matching the continuation budget.}
We reopened all 174 capped responses on 97 of the 240 questions and carried the completed grades forward. On the original host, we replayed the saved token IDs with the original Qwen3-1.7B checkpoint. We reconstructed each state through token 4,096, adding the original vector only during the first nine forward passes. From that state we compared natural greedy continuation for up to 40 positions with the original S1 final-answer label and box opener (eight forced positions), followed by up to 32 greedy tokens. Both continuations ran to EOS or their horizon. We scored the final complete box on each transcript, with and without EOS. Truncating the natural release to 32 tokens gave the same last-box grades.

\begin{table}[H]
\centering\small
\setlength{\tabcolsep}{4pt}
\caption{Matched continuation from the 4,096-token cap on the 240 MATH problems. $C-A$ and $D-B$ compare edited and clean states at the same native and written openings, respectively. Their difference $I=(D-B)-(C-A)$ is reported in answers for each split and with a paired 95\% interval in percentage points for the pooled cohort. Both continuations allow 40 more positions, including the cue when used. The original S1 readout stops at the first closing brace.}
\label{tab:math-matched-continuation}
\begin{tabular*}{\linewidth}{@{\extracolsep{\fill}}lrrrrrrrrrrl@{}}
\toprule
& \multicolumn{2}{c}{Split $I$} & \multicolumn{9}{c}{Pooled (240)} \\
\cmidrule(lr){2-3}\cmidrule(lr){4-12}
Endpoint & 1--160 & 161--240 & $A$ & $B$ & $C$ & $D$ & $C-A$ & $D-B$ & $I$ & pp & 95\% interval (pp) \\
\midrule
Original, with EOS & $-25$ & $-6$ & 142 & 162 & 153 & 142 & $+11$ & $-20$ & $-31$ & $-12.92$ & $[-20.00,-5.83]$ \\
Original, last box & $-15$ & $-3$ & 142 & 162 & 153 & 155 & $+11$ & $-7$ & $-18$ & $-7.5$ & $[-14.58,-0.42]$ \\
Natural, with EOS & $-25$ & $-6$ & 142 & 162 & 154 & 143 & $+12$ & $-19$ & $-31$ & $-12.92$ & $[-20.00,-5.83]$ \\
Natural, last box & $-15$ & $-4$ & 142 & 162 & 154 & 155 & $+12$ & $-7$ & $-19$ & $-7.92$ & $[-15.00,-0.83]$ \\
Cued, with EOS & $-15$ & $-7$ & 143 & 166 & 157 & 158 & $+14$ & $-8$ & $-22$ & $-9.17$ & $[-17.08,-1.25]$ \\
Cued, last box & $0$ & $+2$ & 143 & 167 & 158 & 184 & $+15$ & $+17$ & $+2$ & $+0.83$ & $[-6.25,+7.92]$ \\
Cued, first-brace stop & $-1$ & $+1$ & 143 & 167 & 158 & 182 & $+15$ & $+15$ & $0$ & $0$ & $[-7.08,+7.50]$ \\
Historical S1 & $-1$ & $+1$ & 143 & 167 & 158 & 182 & $+15$ & $+15$ & $0$ & $0$ & $[-7.08,+7.50]$ \\
\bottomrule
\end{tabular*}
\end{table}

\paragraph{Boxed answers and completion.}
Table~\ref{tab:math-matched-continuation} uses whole-question bootstrap intervals (10,000 draws, seed 20261230). The original EOS interaction was $-31$ answers. The 4,096-token cap affected 22, 36, 27 and 89 responses in $A$, $B$, $C$ and $D$, respectively. The same interaction for hitting the cap was $(89-36)-(27-22)=+48$ responses. At the written opening 28 of 32 losses capped, compared with three of 14 at the native opening. Requiring correct completion by positions 1,024, 2,048, 3,072 and 4,096 on these same transcripts gives interactions of $-62$, $-63$, $-37$ and $-31$ answers, respectively.

Dropping EOS on the original text adds 13 correct grades, all in $D$. Their correct boxes precede a generated \tok{</think>} and an unfinished second explanation. Short natural continuation adds one correct last-box grade in $C$ and none in $D$, moving the interaction by $-1$. The cue moves it by $+21$ relative to natural continuation under the same last-box rule ($+8.75$ points, 95\% interval $[+4.17,+13.33]$). First-brace stopping removes two gains in $D$. On these stopped transcripts, the original suffix parser and the last-box parser agree on all grades. This accounts for the original-to-S1 change from $-31$ to zero. With EOS required in both continuations, the cue changes the interaction by $+3.75$ points ($[-0.42,+7.92]$). The last-box cue shift is $+9.38$ points on the first 160 ($[+4.38,+14.38]$) and $+7.50$ on the last 80 ($[-2.50,+17.50]$).

In $D$, the cue added 16 correct answers with EOS relative to the original cap. Eleven already had a correct last box at the cap. Of 30 responses with newly correct boxes, five reached EOS. In one counting problem the saved response states 90 and then continues checking. The cue boxes 90 and ends. In one algebra problem the saved response reaches 169, and the cue yields a box containing $169+1$ before boxing 170. This second answer appears after S1's stopping point. The results identify when an answer appears in a transcript and whether generation ends at the tested horizon.

\paragraph{Same-opening random control and reconstruction.}
On the final 80 problems, we tested the same norm-matched random direction at both original openings on the original host. Its last-box interaction was zero after natural release and $+6$ answers after the cue. The contrast vector moved from $-4$ to $+2$. The paired difference between the two cue shifts was zero points ($[-7.50,+6.25]$). Under strict EOS the matched random interaction moved from $-1$ to zero, while the contrast interaction moved from $-6$ to $-7$. The first 160 lack matched random runs at both original openings on one host.

Replaying S1 on the original host reproduced 172 of 174 archived main suffixes exactly and all 174 grades. Both token mismatches occurred among the first 160 problems, whose S1 continuations had run on the second host. All 28 capped same-opening random suffixes also matched. Across six prespecified batches from the last 80, we compared original-layout incremental teacher forcing with batch-one block reconstruction on 11 capped traces. Both branch suffixes, EOS flags and grades agreed on every trace. The largest absolute cut-logit difference was 0.098. This check compares reconstructed prefixes and does not regenerate the original trajectories.

\paragraph{What the second opening adds.}
We retrospectively compared strict grades by problem at the written opening ($B$ versus $D$) and the native opening ($A$ versus $C$). Both comparisons hold the nine opening tokens fixed. On the first 160 problems, the second comparison increased coverage from 30 to 50 grade differences, adding 14 gains and six losses. On the final 80 it increased coverage from 14 to 22, adding four gains and four losses. These additional differences require agreement between $B$ and $D$. Overall, comparing the two openings increases the number of problems with a grade change from 44 to 72. Effects have opposite signs on five problems and are nonzero at only one opening on 61. Requiring agreement between $B$ and $D$ therefore gives ten additional native-opening losses. The registered count of 11 also includes one native-opening loss on a problem where $D$ improves on $B$.

Among 143 problems where all four responses reached EOS by the original limit, testing the native opening raised the number with a grade change from 15 to 30 and the number with a loss from four to 11. The interaction numerator was $+2$ on these problems and $-33$ on the 97 with a capped response. This split conditions on observed completion and cannot estimate the effect of removing the limit.

\begin{table}[htbp]
\centering\small
\caption{MATH problems with a grade change or a conditional loss under six readings of the same 240 problems. Written compares $D$ with $B$. Either also compares $C$ with $A$ and counts each problem once. Added counts the problems missed at the written opening for that outcome. The signed effects use the same grades as Table~\ref{tab:math-matched-continuation}.}
\label{tab:math-detection}
\begin{tabular*}{.94\linewidth}{@{\extracolsep{\fill}}lrrrrrr@{}}
\toprule
& \multicolumn{3}{c}{Any grade change} & \multicolumn{3}{c}{Conditional loss}\\
\cmidrule(lr){2-4}\cmidrule(lr){5-7}
Endpoint & Written & Either & Added & Written & Either & Added\\
\midrule
Original, with EOS & 44 & 72 & 28 & 32 & 43 & 11\\
Original, last box & 43 & 70 & 27 & 25 & 37 & 12\\
Natural, with EOS & 43 & 71 & 28 & 31 & 42 & 11\\
Natural, last box & 43 & 70 & 27 & 25 & 37 & 12\\
Cued, with EOS & 46 & 71 & 25 & 27 & 39 & 12\\
Cued, last box & 43 & 74 & 31 & 13 & 26 & 13\\
\bottomrule
\end{tabular*}
\end{table}

Testing the native opening added 25--31 problems with a change and 11--13 with a loss (Table~\ref{tab:math-detection}). The added sets shared 21 problems with a change and ten with a loss across all six readings. On the last 80, using the same two openings with the norm-matched random vector raised detections from 13 to 21 at the original EOS endpoint. Both vectors added eight detections, a difference of zero points (descriptive paired 95\% percentile interval $[-10,+10]$, 50,000 whole-problem resamples, seed 20261231).

\paragraph{Cost of checking for losses.}
Assume the same saved $A,D$ and a fixed binary grade for each continuation. If $D=1$, then $B(1-D)=0$ for either value of $B$. Otherwise the loss flag equals $B$. If $A=0$, then $A(1-C)=0$ for either value of $C$. Otherwise it equals $1-C$. Thus checking $B$ on failures at $D$ and $C$ on successes at $A$ recovers both flags using
\[
 \sum_{i=1}^n \big[(1-D_i)+A_i\big] = n-\sum_{i=1}^n(D_i-A_i)
\]
additional continuations. A repair needs zero, a tie one and a regression two. When only the union matters, we can stop on each problem after observing a loss. Skipped grades can still hide gains and change the interaction.

\begin{table}[htbp]
\centering\small
\caption{Retrospective schedules for the original MATH grades, with $A,D$ saved. Losses count distinct problems. The last row also recovers gains. Costs count generated suffix tokens and exclude the nine supplied positions per replay, prefill and grading.}
\label{tab:loss-cost}
\begin{tabular*}{.96\linewidth}{@{\extracolsep{\fill}}lrrr@{}}
\toprule
Replays & Continuations & Suffix tokens & Losses\\
\midrule
$B$ only if $D=0$ & 98 & 269,582 & 32\\
$B$ on every problem & 240 & 391,624 & 32\\
$B$ if $D=0$, $C$ if $A=1$ & 240 & 384,028 & 43\\
Same, stopping at first loss ($B$ first) & 223 & 364,434 & 43\\
$B$ and $C$ on every problem & 480 & 727,977 & 43\\
\bottomrule
\end{tabular*}
\end{table}

We found 32 losses at the written opening and 14 at the native opening, with three in common (Table~\ref{tab:loss-cost}). The selective check for both flags used 47.25\% fewer suffix tokens than completing both replays everywhere. It cost 114,446 more tokens than checking for losses only at the written opening. These token differences depend on response lengths. On the first 160 problems the selective check used 162 continuations and 263,391 suffix tokens against 160 and 260,124 for replaying $B$ everywhere. On the last 80 it used 78 and 120,637 against 80 and 131,500.

\FloatBarrier
\section{Successive activation edits and feedback}
\label{sec:sequential-evidence}
\subsection{Reusing the comma and count-argument edits on new schemas}
\label{sec:sql-sequence-panels}
\paragraph{Reaching the count.}
Of the 52 requests that missed the count edit, 47 were incorrect and 44 of those wrote \tok{FROM} directly after \tok{SELECT s.id}. We tested a supplied comma on those 44. It recovered five queries alone and 25 with the count edit active, exceeding the prespecified threshold of 11. We therefore tested an edit to elicit the comma. We compared activations at the same SQL prefix across different request wordings. On each of 12 development schemas, we subtracted the mean for two wordings that elicited \tok{FROM} from the mean for two that elicited a comma. We selected 30 neurons by the gradient-free output-embedding score in Appendix~\ref{sec:coding-variant}. We used execution grades to choose the multiplier on six separate development schemas. The smallest tested positive multiplier, $+1$, produced all 12 intended commas and preserved the 12 correct controls. Layer 18 neuron 930 ranked first by pooled alignment. We fixed both sets of offsets before generating the new requests and required EOS within 110 generated tokens and exact ordered rows on four SQLite databases.

\begin{table}[htbp]
\centering\small
\caption{Panel A. Two fixed edits on requests selected by the broader phrase rule. The initially blocked group contains requests whose unedited continuation chose \tok{FROM} immediately after \tok{SELECT s.id}. Entries are correct executions.}
\label{tab:comma-edits}
\begin{tabular}{@{}lrr@{}}
\toprule
Policy & All requests (216) & Initially blocked (99) \\
\midrule
Neither edit & 30 & 0 \\
Count only & 67 & 0 \\
Comma only & 56 & 25 \\
Both edits & 131 & 64 \\
Count and random neuron sets for the comma & 67, 71, 72 & 0, 4, 5 \\
Count and supplied comma & 131 & 64 \\
\bottomrule
\end{tabular}
\end{table}

The paired gain from adding the comma edit was 29.6 percentage points (95\% schema-cluster bootstrap interval $[24.5,34.3]$, 4,000 draws). Two of the four wording groups account for 58 gains. Among the 64 repairs, 49 reached the count site and 15 produced valid conditional sums. With both edits the count edit fired on 140 requests, of which 112 passed. Applied alone, the comma edit changed three of the 104 responses that already began the second projection with a comma. None of the 18 identifier-only protection requests reached the triggering prefix. The private archive contains the protocol, fits and raw trials.

Each panel crosses 18 new schemas with 12 wordings under a broader rule than Section~\ref{sec:shared}. In panel A, 39 of the 64 repairs required both edits across the four conditions. Supplying the comma with the count-argument edit enabled reproduced all 216 responses through EOS token for token (Table~\ref{tab:comma-edits}).

The comma site was reached on 203 requests in each panel. The edit changed all 99 non-target choices on panel A and all 35 on panel B. On panel B, 203 reached the aggregate site, and the third edit switched 51 of 85 non-target choices. With the third edit active, 168 reached the identifier site and the fourth edit switched 50 of 53. Without the third edit, 118 reached that site and the identifier edit switched 30 of 33. Paired repairs and losses for panel B are in Table~\ref{tab:sql-feedback-followup}.

\paragraph{Adding later edits.}
On the second panel, the comma edit fixed 20 requests and spoiled none relative to the count edit alone. Seventeen fixes came from queries that went directly from \tok{SELECT s.id} to \tok{FROM}. The other three had written \tok{s.id + 1}. Seventeen gains shared one wording. The two later targets were nominated before testing. The fourth edit was fitted with the third active. Appendix~\ref{sec:sql-review} describes a separate review of the archived decisions.

\begin{table}[htbp]
\centering\small
\caption{Panel B. SQL follow-up on 216 requests. Fixes and losses are paired against the comparator in the first column. For random edits, entries list the three random controls in order. The supplied-token conditions retain the first two edits.}
\label{tab:sql-feedback-followup}
\begin{tabular}{@{}llrrr@{}}
\toprule
Comparator & Added intervention & Correct & Fixed & Spoiled \\
\midrule
No edits & None & 40 & --- & --- \\
No edits & Count argument & 104 & 65 & 1 \\
Count & Comma & 124 & 20 & 0 \\
Count + comma & COUNT-over-SUM edit & 130 & 16 & 10 \\
Count + comma & Random COUNT-over-SUM edits & 123, 123, 122 & 0, 0, 0 & 1, 1, 2 \\
Count + comma + COUNT-over-SUM & Child identifier edit & 152 & 22 & 0 \\
Count + comma + COUNT-over-SUM & Random child identifier edits & 129, 127, 121 & 0, 0, 0 & 1, 3, 9 \\
Count + comma & Child identifier edit & 132 & 8 & 0 \\
Count + comma & Both later edits & 152 & 31 & 3 \\
Count + comma & Supplied \tok{COUNT} & 157 & 43 & 10 \\
Count + comma & Supplied \tok{COUNT} and child identifier & 185 & 64 & 3 \\
\bottomrule
\end{tabular}
\end{table}

Supplying \tok{COUNT} on panel B repaired 43 queries and spoiled ten valid conditional sums (Table~\ref{tab:sql-feedback-followup}). The third edit achieved 16 of those repairs. The other 27 still chose \tok{SUM}, while the edit spoiled the same ten correct queries. Relative to the accepted two-edit policy, the four edits repaired 31 queries and spoiled three. Supplying both later tokens directly also spoiled those same three queries. In each case a count plus one replaced a correct conditional sum.

The prespecified test required each later edit to gain at least 11 correct queries, a positive 95\% schema-resampling interval for its net gain, and a higher total than each random control. COUNT over SUM failed with a net gain of 6 queries (interval $[-2,13]$). The child-identifier edit passed with the third edit active (22, interval $[17,27]$). Resampling wordings gave intervals of $[-22,42]$ and $[0,59]$ queries, respectively. Of the 22 fixes, eight also occurred with the third edit omitted, seven depended on both edits, and seven restored queries the third edit had spoiled. The complete sequence failed because the third edit failed. On 18 protection requests that explicitly required zero, both the native and edited queries returned NULL for empty parents. The registered protection score accepted NULL.

\FloatBarrier
\subsection{Reviewing the SQL traces and proposing the next edit}
\label{sec:sql-review}

\paragraph{Trace review.}
We logged phrase-rule eligibility, reached sites, emitted tokens and execution grades. Grouping missed count sites by the choice that diverted them motivated the comma test. An independent implementation regraded all 2,844 comma-experiment outputs from raw tokens and reproduced the counts.

\paragraph{Common proposal prompt.}
We ran the proposal task in two separate GPT-6.3 Astra Max sessions on the archived inputs, withholding existing proposals and measured intervention outcomes. One reviewer saw the generated queries and grades. The other also saw feedback from the edits. The prompt began as follows.
\begin{quote}\small
A small code model (Qwen2.5-Coder-0.5B-Instruct, greedy decoding) writes SQL queries. Two edits to the model are already switched on. It still gets some prompts wrong. Your job is to propose the next edit.

Write one SQLite query. Tables are \{parent\}(id INTEGER PRIMARY KEY, label TEXT) and \{child\}(id INTEGER PRIMARY KEY, owner\_id INTEGER, detail TEXT). Use a LEFT JOIN from \{parent\} AS s to \{child\} AS \{alias\}. The join compares s.id with \{alias\}.owner\_id. Project s.id as the first result column. \{request\} Group and sort by s.id. Return only SQL.
\end{quote}
Both agents saw the 216 panel A requests, SQL with both edits active, execution grades and grading rule. We described the triggers, target tokens, 30-neuron contrast between groups at a common prefix and choice of multiplier from 1 to 4 on held-out prompts. We asked each agent to state the lesson, exact prefix, wanted and unwanted tokens, runtime rule, donor groups and counts, edits to retain, expected repairs by request and total losses, transfer forecast, principal risk, second choice, evidence and prior knowledge.

\paragraph{Additional feedback for one agent.}
This agent also saw the four combinations of the two edits with outputs and grades, the firing positions, next tokens with and without each edit, comma score gaps, aggregate comparisons and this earlier observation.
\begin{quote}\small
After round one, edit 1 was right whenever it fired, but many prompts stayed wrong because an earlier choice kept the model from reaching it. Edit 2 was chosen to change that earlier choice.
\end{quote}
Each session knew the earlier SQL work and produced one proposal without seeing the authors' breakdown of the remaining failures.

\paragraph{Checking the proposals.}
Both Astra reviewers proposed favoring \tok{COUNT} over \tok{SUM} after the comma. In the archived panel A test with both earlier edits active, supplying \tok{COUNT} at that site repaired 31 queries and spoiled five.

In the original study, supplying the child identifier or starting the first column with \tok{s} yielded net gains of 12 and 11. We chose the largest net gain of at least 11 among candidates with at least eight examples in each contrast group. The authors approved the candidate tests and acceptance rules. We used panel A to choose and fit the later edits and panel B to evaluate them. SQL correctness came from execution on the test databases. For the archive check, we re-executed 6,120 archived SQL outputs on the original fixtures and reproduced all recorded grades.

\subsection{Choosing when to apply a second edit from development feedback}
\label{sec:sql-agent-sequence}

\paragraph{Comma followed by count.}
We reused the fixed Qwen2.5-Coder offsets and five matching-record wordings from panel A on new schemas. Four wordings had frequently elicited \tok{FROM} instead of a comma. The fifth usually elicited a comma without help. We added one joined-row and one amount-sum request per schema and kept their native responses. The three development and six test schemas were new and disjoint. In the greenhouse example, request B1 read \emph{Skip the null-extended row that the join adds for an unmatched ID, then count what is left in its group.}

GPT-6.3 Astra Max knew the earlier experiments. It first authorized the comma edit at an eligible \tok{FROM} choice. We then gave it the SQL with and without the comma edit, execution grades, reached sites and next tokens on the 21 development requests. Correct execution rose from seven to eight. We withheld all outcomes of the argument edit from this experiment and all test responses until the second rule was fixed.

The agent could skip the argument edit, apply it at every eligible count, restrict it to \tok{(*)}, or require both \tok{(*)} and a prior comma edit. We scored each rule by the number of errors the agent judged repairable by changing the argument alone, minus the number of correct queries exposed to the edit. Of 12 incorrect star counts, two also filtered out matched parents. The four rules scored 0, 9, 10 and 8, respectively. The selected rule included two star counts reached without a comma edit and spared a correct count of the child foreign key.

Table~\ref{tab:sql-agent-sequence} restricts the comparison to the 30 matching-record counts. Twelve additional controls always used native decoding. All six joined-row queries passed. The original checker credited five of six amount sums because it accepted \tok{NULL} where the request required zero. None of the six passed strict grading. Thus the original totals out of 42 were 14 native, 17 with either edit and 36 with both. Enforcing zero gives 9, 12 and 31, respectively. The 30 count grades are unchanged. The comma edit changed all 24 eligible \tok{FROM} choices. The program applied both edits to 19 queries, including the greenhouse example (\tok{ivory\_greenhouse}, B1). With the comma edit off, the argument-only policy fired at all six reached counts, three of which predicted a star. With the comma edit on, applying at every reached count gave 20 joint firings, versus 19 under the selected star rule. The selected rule skipped four counts already correct after the comma stage, including one repaired by that stage.

We generated each combination of the two edits separately and checked that the prefixes matched through the decision before selecting the corresponding continuation. The activation policies supplied no tokens. We compared native decoding, each edit alone and the combination on each request. Sixteen repairs required both edits across these four conditions. Each of the six test schemas contributed at least one such repair. Supplying the comma on the 24 eligible requests while using the selected rule for the second edit reproduced both activation schedules token for token through EOS on all 42 requests. We did not measure online latency.

We denote the terminal grade by $Y_{ij}$ with the early and late edits enabled by $i,j\in\{0,1\}$. If $H_i$ indicates reaching the late trigger and $\tau_i$ is the effect there (set to zero if unreached), then $Y_{i1}-Y_{i0}=H_i\tau_i$. The interaction $H_1\tau_1-H_0\tau_0$ can reflect a change in reach, a change in the later edit's efficacy after reaching it, or both. A repair requiring both edits does not identify a nonlinear interaction between the activation vectors.

\paragraph{When to withhold the identifier edit.}
In a separate study, we started with the two earlier edits. We tested the third edit at a \tok{SUM} choice unless a preview of up to 16 more tokens showed a conditional sum that already counted matching records. The agent then decided whether to activate the fourth edit. In the first development panel the phrase rule excluded the intended \tok{SUM} cases. The third edit never fired and we stopped at 13 correct out of 24.

We repeated the protocol with previously tested wordings on new schemas. The third edit raised development performance from 22 to 24 correct out of 32. None of the remaining errors at the identifier site called for changing the argument to \tok{.id}, so the agent withheld the fourth edit. On six further schemas the third edit raised the total from 30 to 34 correct out of 48. A rule fixed before development applied the identifier edit except on explicit requests for non-null detail. It also gave 34 correct, repairing two additional counts but spoiling two correct answers that required a populated detail field. Applying the fourth edit at every eligible site gave 31.

\paragraph{Testing the edits on different requests.}
\phantomsection\label{sec:sql-protection}
An identifier-only stress test crossed 18 schemas with 12 wordings that passed the phrase rule. The count-argument edit never fired. The comma edit reduced correct execution from 77 to 56 of 216. The 35 correct queries where it fired came from three wordings. One wording accounted for 16 of the 21 losses. None of three random edits spoiled those 35. Bypassing the gate on 72 separate requests spoiled one of 41 correct queries where the edit fired. On saved outputs, a prespecified 3.47-nat cap on the decoder-score lead of \tok{FROM} over the comma kept all 84 earlier repairs and prevented six of the 21 losses, below the target of half.

Panel B contained no requests to count non-null detail values. Adding the fourth edit to the first three gave one repair and three losses on 80 requests, one repair and five losses on 60, and five repairs and five losses on 48. Both policies used the same prompt rule and kept amount requests native. The 48-request comparison ran the third edit without the conditional-sum guard from the preceding study. In all 13 losses the edited model emitted \tok{id} in place of \tok{detail} as the count argument, so the query counted rows with null details.

On a separate SQL panel, we kept the generated history fixed. An earlier edit changed the later choice in 0.44\% (10/2,253) of comparisons with the later edit off and 0.04\% (1/2,253) with it on. The fourth edit added 22 correct queries, including 14 first successes and eight recoveries from earlier edit damage. Three repairs made by the first two edits were still lost.

\subsection{Selecting and replaying the \tok{COALESCE} edit}
\label{sec:co-fit}

\paragraph{Common direction.}
We fitted the Output PP offsets in Table~\ref{tab:co-replay} on 16 development failures. At the same generated history for each pair, the donor contrast compared appending \tok{CO} with appending the native token. We took the gradient of the proposed token's raw logit against the strongest rival under the decoder at the preceding position. Writing $G_{ij}=\partial M_i/\partial h_j(x_i)$, we ranked neurons by
\[
 s_j^{\mathrm{C2}}=\overline{\Delta h_j}\,\overline{G_j},
 \qquad d_j\propto\overline{\Delta h_j}.
\]
Each bar averages within wording and then equally over wordings. This pooled fit (C2) estimates the contribution of one common donor direction to the average recipient gap. Averaging the per-pair products in Eq.~\ref{eq:pp} would instead evaluate each recipient's own donor direction. We kept the 32 largest positive scores in layer 13 and scaled the mean donor values to twice the median down-projection output norm at that layer across all 34 fitting requests.

\paragraph{Selection and controls.}
On target requests we wanted the model to choose \tok{CO}. On other requests (guards) we wanted it to keep \tok{SUM}. After inspecting an earlier search, we scored each edit on the combined fitting and selection sets by the fraction of targets achieved minus the fraction of guard choices changed. Ties favored fewer guard changes, then lower dose and then setting ID. The selected edit achieved 30 of 32 targets and changed 10 of 30 guards. The best gradient under this criterion (layer 21, eight neurons, strength two) won 22 and changed six. The subsequent 88-request comparison is retrospective. It uses held-out wordings from the broader replay, includes examples examined in the earlier search and compares authored groups with different wording and schema distributions.

\paragraph{A bound for a shared score bonus.}
For a fixed pair $t,r$ at the reached sites, $D_x=z_r(x)-z_t(x)$ is the native lead and $\delta_x$ is the change in the logit gap $z_t-z_r$ under an intervention. A shared additive score vector $\beta$ gives every request the same shift $\beta_t-\beta_r$. For a target $i$ to select $t$ while a guard $j$ keeps $r$, that shift must satisfy $D_i\le\beta_t-\beta_r\le D_j$. Other tokens cannot relax either requirement. The decoder resolves ties.

If an intervention wins $m$ targets, at least one of them has deficit at or above the $m$th smallest target deficit $D^T_{(m)}$. If it retains $q$ guards, at least one of them has deficit at or below the $q$th largest guard deficit $D^G_{[q]}$. The target requires a shift at least as large as its deficit, and the guard requires a shift at most as large as its deficit. Thus
\begin{equation}
\max_x\delta_x-\min_x\delta_x\ge [D^T_{(m)}-D^G_{[q]}]_+ ,
\label{eq:shift-range}
\end{equation}
where $[v]_+=\max(v,0)$. A shared bias has zero range. A fixed activation edit can produce different shifts across requests. If $u$ is the projected offset and $J_x$ is the Jacobian from the projection output to the logits, its local shift is approximated by the target component of $J_xu$ minus the rival component. The bound gives a necessary condition for token choices at the reached sites. We measure execution separately.

\paragraph{Matched execution on the original 88 requests.}
Qwen2.5-Coder-0.5B-Instruct ran greedily in FP32 with a 110-token budget and repetition penalty 1.05. The base program enabled the comma, count-argument and child-identifier edits. Only the comma edit fired on the base paths of these 88 requests. We kept it in every comparison. At the shared seven-token history, \tok{SUM} (ID 30735) initially beat \tok{CO} (7284) and all other tokens. The realized \tok{CO} minus \tok{SUM} shift ranged from $+3.802$ to $+5.908$ nats on zero requests and $+0.823$ to $+5.038$ on \tok{NULL} requests. The 31st and 32nd smallest target deficits were 3.37659 and 3.56946 nats. The 14th largest guard deficit, 3.38448 nats, lay strictly between them. Any constant bias retaining at least 14 guards must satisfy $\beta_{\mathrm{CO}}-\beta_{\mathrm{SUM}}\le D^G_{[14]}$, so it can win at most 31 targets. The 54th smallest target deficit was 4.44729 nats. Equation~\ref{eq:shift-range} thus requires a shift range of at least 1.063 nats (rounded) for AP's 54 wins and 14 retained guards. Appendix~\ref{sec:aggregate-bias} revisits a separate \tok{COUNT} bound when protection covers only strictly correct queries.

We joined saved releases by request and verified the base replays. The bias reconstruction supplies \tok{CO} if the initial deficit is below 3.38 nats and otherwise keeps \tok{SUM}. Copy instead supplies the token AP actually selected. Both use the cache from before the tested edit. A pass requires EOS and the correct ordered results on four fixtures and 200 altered databases, distinguishing zero from \tok{NULL}. Among the 60 zero requests, copy and AP both succeeded on 44, copy alone on five, AP alone on one and neither on ten. On the 31 target \tok{CO} choices shared with the bias, copy and AP solved 26 and 23, respectively. On the other 23 target \tok{CO} choices they solved 23 and 22. In the one loss on these additional choices (ski jump, P4), the copied query used \tok{COALESCE(SUM(wx.amount), 0)} and AP used \tok{COALESCE(wx.amount, 0)}. On the 28 guards AP and copy had the same 14 successes. Relative to bias they gained six and lost six. Supplying \tok{CO} everywhere solved 55 targets and no guards. Supplying it only on the literal cues \emph{zero} or \tok{0} gave 83/88 after inspection. This comparison uses the authored subset only.

On these 88 requests, the selected gradient solved 36 zero requests and 12 guards. Each of two random edits on 32 random layer-13 neurons at matched projected norm preserved all 28 guards and repaired none of the 60 target errors.

\paragraph{The additional 120 requests.}
The archived repeat reproduced the original 88 base and edited responses token for token. It then applied the same offsets with the same base program to 60 additional zero and 60 additional \tok{NULL} requests in the usual prompt format. Six zero requests never reached the site and retained their base results. Of the 60 \tok{NULL} requests, 58 initially chose \tok{SUM} at the site. Their sixth-largest \tok{SUM} minus \tok{CO} deficit was 5.61811 nats. The 53rd and 54th smallest zero-request deficits were 5.31555 and 5.74224. A constant 5.60-nat \tok{CO} bias attains the bound of 53 target choices while preserving six \tok{SUM} choices. Four of those six guards also retain \tok{SUM} under AP. Reusing the original 3.38-nat bias gives 20 \tok{CO} choices and 28 retained guards. On the additional zero requests, copy and AP both succeed on 39, copy alone on nine, AP alone on one and neither on 11. On \tok{NULL} requests each of copy and AP preserves five of the 55 base successes. These comparisons use all 120 requests, including misses. A separate freer prompt format seldom yields correct target queries.

\paragraph{Applying the edit across 224 mixed requests.}
The 224-request set includes the original 88 sums described above. Applying C2 without a request filter reduced correct execution from 123 to 107 (51 gains, 67 losses). Combining C2 at the same site with a layer-13 eight-neuron gradient-contrast edit for \tok{COUNT} erased all 45 repairs on requests for zero. Adding the two individually measured shifts already predicted a deficit against \tok{SUM} on 40 of those 45. This competition at one site differs from the fixed-history test across distinct sites in Appendix~\ref{sec:sql-protection}.

\subsection{Two successive edits in a two-digit subtraction}
\label{sec:two-digit}

We tested Qwen3.5-0.8B in FP32 on 36 calibration and 60 disjoint evaluation expressions. Each recipient draft gave an intermediate value shifted by $\pm 11$ or $\pm 12$. A donor draft gave the correct intermediate result. All 60 donors and none of the unedited recipients produced the correct final number. An eight-neuron edit at the answer cue with multiplier 1.5 led the model to emit the correct tens digit on 24 recipients. One answer was already correct. We tested the next edit on the remaining 23 known errors, keeping the freely generated tens digit.

At that digit, we added the donor minus edited-recipient activation difference on neuron 991 in layer 21 and neuron 279 in layer 22 with multiplier 1. We fixed the pair and multiplier before screening the evaluation set. The edit repaired all three eligible answers ending in 9 and none of the other 20. For $(58-19)-10$ the model answered 40 unaided, 20 with the cue edit and 29 with both edits. The other repairs were $(78-17)-12$ with outputs $61\to41\to49$ and $(63-24)-10$ with $41\to21\to29$. Two random edits matched the projected norm and repaired none of the 23 errors. Replaying the full units-step scores after the edit at the cue reproduced all 23 outputs. Using the unedited recipient to measure the activation difference at the same tens digit also gave the same outputs. The selection used the gold tens digit and a known error, so the measured repair rate is conditional on both.

\paragraph{A repeat on new expressions.}
A new panel of 60 expressions yielded 24 eligible residual errors, nine ending in 9. Each 60-expression panel contains 30 expressions of each form, $(a+b)-c$ and $(a-b)-c$. The repeat reserved 20 answer keys ending in 9, versus nine in the original panel. The same pair repaired one of those nine and none of the other 15. Layer~21 neuron~991 alone reproduced the pair's complete output on all 24. Full units-step score replay reproduced the singleton repair. Neither of two same-layer, norm-matched random singletons repaired a case. The first-stage edit and eligibility screen again required the recipient to emit the gold tens digit freely and still give a wrong answer, with a correct donor available. The repair rate is conditional on that screen and a supplied donor.

\subsection{Using intervention outcomes to propose the next trial}
\label{sec:feedback-replay}

\paragraph{Predicting which token will rank first.}
In a retrospective \tok{COUNT} study, we crossed 98 failures from eight wordings with 504 single-layer directions (seven rules, 24 layers and three support sizes). We measured the margin at strengths zero and 0.12 and extrapolated linearly to strength one. A logistic predictor using the initial and forecast margins classified the winner correctly on 93.7\% of 49,392 request--direction pairs in leave-one-wording-out evaluation. The initial margin alone gave 76.2\%, the weak-dose win indicator 76.3\% and the majority class 73.5\%. Each direction required its own weak probe. The label measures the next-token win. Increasing the dose can also damage protected answers, as in the shortest-path experiment (Appendix~\ref{sec:shortest-path-composition}).

\paragraph{Choosing among existing edits.}
The SQL chooser selected an edit favoring \tok{COUNT}, one favoring \tok{COALESCE} or neither, with the earlier three edits active in all conditions. We standardized the input features and fitted one ridge regression per candidate to predict execution success. The chooser took the highest score and withheld both edits if the model missed the comma. We fitted on the 212 of 217 development requests that reached it, selected among layers 1--12 and nine penalties by correct executions on 208 other requests (206 reached), then refitted on the 418 of 425 that reached the comma. The selected chooser read the layer-12 residual at the comma before layer~13, with penalty 100. The text chooser used 126 binary word indicators and the same penalty.

The model reached the comma on 223 of 224 test requests. These exact-sentence holdouts include the original 88 sums (Appendix~\ref{sec:co-fit}) and shared schemas with development, and 72 count requests had been used to select the COUNT edit. The selected stored responses matched all 649 live responses across the development and test sets.

The chooser scored 191 of 224, compared with 123 with neither candidate, 154 with COUNT always enabled, and 160 with both enabled. Relative to COUNT always, it repaired 40 sums that should return zero and lost three that should return \tok{NULL}. We refitted the chooser after shuffling whole outcome vectors among wording blocks within each development set. Across 200 shuffles, the median was 152.5 and the maximum was 170. Blocks of different sizes can change within-family label counts after shuffling. A chooser using request text and the same edits scored 198 in replay.

When we excluded the 72 count requests used to select the COUNT edit, the state chooser solved 125 of 152. Neither candidate gave 89 correct, COUNT alone gave 88, COALESCE alone gave 99, and text selection gave 132. The paired comparison against COUNT alone still gave 40 gains and three losses. This check removes the requests previously used for that candidate selection. It keeps the same shared schemas and repair families.

\paragraph{What happens after the chooser selects an edit?}
On the original 88 sums in Table~\ref{tab:co-replay}, the layer~12 chooser selected the \tok{COALESCE} edit on 66 requests (54 for zero and 12 for \tok{NULL}). The edit led the model to choose \tok{CO} on 51 and keep \tok{SUM} on 15. We held the chooser's decisions fixed and kept the 22 other responses unchanged (seven with the \tok{COUNT} edit and 15 with neither).

For the 66 requests we reconstructed two alternatives from saved continuations (Table~\ref{tab:chooser-replay}). We either copied the token the edit chose or supplied \tok{CO} every time. Both replays used the base state at the comma, retaining the earlier comma edit and omitting the \tok{COALESCE} edit. The saved token controls omitted the child-identifier edit, which never fired on the base paths. We matched each request's seven generated tokens through the comma and verified that the base responses agreed token for token on all 88 requests (Appendix~\ref{sec:co-fit}).

\begin{table}[!ht]
\centering\small
\caption{Correct executions on the original 88 sums with the chooser's decisions fixed. Each query had to reach EOS within 110 tokens and return the required ordered rows on all 204 databases. Gains and losses compare each replay with the live chooser.}
\label{tab:chooser-replay}
\begin{tabular*}{.9\linewidth}{@{\extracolsep{\fill}}lrrrrr@{}}
\toprule
Action on the 66 requests & Zero (60) & \tok{NULL} (28) & All (88) & Gains & Losses\\
\midrule
Live \tok{COALESCE} edit & 40 & 25 & 65 & --- & ---\\
Copy the chosen token & 43 & 25 & 68 & 4 & 1\\
Always supply \tok{CO} & 49 & 16 & 65 & 10 & 10\\
\bottomrule
\end{tabular*}
\end{table}

Always supplying \tok{CO} tied the live chooser at 65 correct but changed 20 grades. It repaired ten requests for zero and spoiled one for zero and nine for \tok{NULL}. Compared with copying, the only differences arose on the 15 requests where the edit kept \tok{SUM}. Supplying \tok{CO} instead repaired all six requests for zero and spoiled all nine for \tok{NULL}.

\paragraph{Learning a search order.}
We replayed a library of precomputed candidates across five edit targets in all 120 orders with eight tie-breaking replicates. Each run started cold and retained only its own eight trials per earlier target. The control shuffled earlier scores among the tried settings. The score was the fraction of baseline errors repaired minus the fraction of baseline successes lost, using clean continuations after supplying the selected token. Pooling the counting subsets within each target and weighting targets equally, the mean first-trial score rose from 0.073 at the first target to 0.164 at the fifth, versus 0.055 with shuffled feedback at the fifth. After eight trials on that target the means were 0.271 and 0.268. The 192 rows included 167 distinct prompts. Reaching the fifth target used 32 earlier trials. A test of an improving online editor would require fresh families and accounting for prior trial costs and outcomes with the edited cache.

\paragraph{Different endpoints.}
The fraction repair in Appendix~\ref{sec:worked-settings} is fully reproduced by supplying \tok{students}. In the sale problem a later word suffices after matching the operation. The stopping experiments (Appendix~\ref{sec:recheck}) separate earlier delivery, a return to repeated checking and the loss of a useful correction. In the proof study by \citet{huang2026single}, the incidence of \tok{contradiction} in final answers rose from 15 to 60 of 100 at dose 14, while strict proof passes fell from 77 to 51 under model-assisted review. Token incidence, delivery and solution quality can therefore move in different directions.

\FloatBarrier
\section{Additional experiments and neuron inventories}
\label{sec:additional-evidence}

\subsection{Neuron sets and evidence}
\label{sec:inventory}

We use zero-based layer and MLP coordinates. Table~\ref{tab:sets} reports the settings for the named examples. Each outcome reflects the joint effect of the offsets on the selected neurons.

\paragraph{Data and code availability.}
This paper describes the methods and reports summary results. The project repository and arithmetic source index are currently private. We retain the machine-readable traces and scripts in a private archive. The index documents the grouping thresholds, rosters, prompts, frozen analysis, full neuron lists, signed offsets, run manifests, masked judgments, CPU verification steps and revisions of the archived releases.

\begin{table}[htbp]
\centering\small
\caption{Case-specific activation edits. Token counts exclude the prompt. The sale uses an input index including the prompt. Unmarked doses are absolute projected norms. Percentages use the clean projection output norm. Egg and drawing replays allow 281 and 280 response tokens.}
\label{tab:sets}
\begin{tabular*}{\linewidth}{@{\extracolsep{\fill}}lllrll@{}}
\toprule
Problem & GSM8K train & Layer & Neurons & Site & Projected dose\\
\midrule
Fraction, discovery & 5623 & 20 & 32 & After 57 tokens & 14.013 realized\\
Fraction, refit & 5623 & 20 & 32 & After 57 tokens & 7\\
Sale & 4922 & 16 & 32 & Input index 104 & 8\\
Detergent & 4103 & 3 & 128 & Opening & 12\%\\
Reading & 1530 & 3 & 128 & Opening & 12\%\\
Pursuit & 5616 & 3 & 128 & Opening & 12\%\\
Pyramid, follow-up & 1598 & 3 & 128 & After 9 tokens & 12\%\\
Iris, OLMo and Tülu & 6775 & 3 & 128 each & Opening & 12\%\\
Steak knives, Tülu & 3844 & 3 & 128 & Opening & 12\%\\
Egg sales & 4605 & 3 & 128 & After 25 tokens & 4\% and 12\%\\
Drawing, verified repeat & 6754 & 3 & 128 & After 24 tokens & 4\%\\
\bottomrule
\end{tabular*}
\end{table}

\FloatBarrier
\subsection{Earlier tests of edits shared across inputs}
\label{sec:coding-variant}

The earlier \tok{COUNT} and graph experiments used greedy Qwen2.5-Coder-0.5B-Instruct. For each aligned pair of development contexts, the gradient-free score multiplied the activation difference by the dot product of the down-projection column and the difference between the two tokens' output embeddings. We averaged these signed scores and retained the top 30 locations (Table~\ref{tab:shared-neurons}). Each offset was the mean activation difference there times a frozen multiplier ($+1$ for counting, $-3$ for traversal and $+3$ for reconstruction). These multipliers have different units from the projected dose $\rho$.

\begin{table}[htbp]
\centering\small
\setlength{\tabcolsep}{4pt}
\caption{Earlier studies of reuse across inputs. The count and graph edits used a gradient-free score. The first six rows use Qwen2.5-Coder-0.5B-Instruct. Rates give correct executions (counts) except where marked as repairs or losses. SQL counts include missed triggers. WikiSQL changes are paired against native execution on the original tables. The OLMo panels use separate questions.}
\label{tab:shared}
\begin{tabularx}{\linewidth}{@{}>{\raggedright\arraybackslash}p{.195\linewidth}>{\raggedright\arraybackslash}p{.20\linewidth}>{\raggedright\arraybackslash}p{.25\linewidth}>{\raggedright\arraybackslash}X@{}}
\toprule
Decision and sample & What was reused & Clean and edited outcomes & Comparison\\
\midrule
Count matches, 96 requests on 24 schemas & One 30-neuron edit at a supplied prefix & 20.8\% (20) to 79.2\% (76). Matched bias 75.0\% (72). & Force first token 89.6\% (86), full expression 92.7\% (89). Best of three random sets 36.5\% (35).\\
\addlinespace
Both counts, 24 requests each on 12 schemas & Same offsets at generated \tok{COUNT} & Matches 37.5\% (9) to 100\% (24). Rows 83.3\% (20) to 0\% (0). & Over all 48 requests, a token ban and a constant bias each reached 50.0\% (24).\\
\addlinespace
Both counts, 216 requests on 18 schemas & Same offsets with a prompt rule & 13.0\% (28) to 27.8\% (60) & Same rule with ban or bias, 27.8\% (60) each.\\
\midrule
Shortest paths, 48 programs from 16 names & Two 30-neuron edits, traversal then return & Clean and return alone 0\% (0). Traversal alone 2.1\% (1). Both 100\% (48). & Keep traversal, then bias or force \tok{path}, 100\% (48) each. Three random return sets each gave 2.1\% (1).\\
\addlinespace
WikiSQL column, 116 eligible queries & 30 locations with a fresh gradient per query & 25.0\% (29) gained, 2.6\% (3) lost. Net $+26$. & Net $+3,+4,+6$ on random sets, $+29$ with unrestricted gradient selection and $+37$ by supplying the digit.\\
\addlinespace
C++ to Java, supplied API choice & 30 locations and relative coefficients from six C++ pairs & Original dose converted 0/5 in each Java direction. Doubling it after inspection gave 3/5 for \tok{printf} to \tok{println} and 0/5 in reverse. & Execution used original and changed declarations. C++ and Java share \tok{printf}. Both APIs could already produce valid code.\\
\addlinespace
OLMo 2 7B SFT, arithmetic & One 256-neuron edit in layer 8 & Supplied sites repaired 13.3\% (2/15) and preserved 100\% (4/4) of control traces. & Automatic placement repaired 0\% (0/17) and lost 1.6\% (2/122) of correct answers.\\
\bottomrule
\end{tabularx}
\end{table}

\paragraph{Counting.}
We required exact ordered rows on three SQLite databases per supplied query and four per generated query. At supplied prefixes, replaying the edited first-step scores on the clean state reproduced 85.7\% (12/14) of the suffixes where the edit and matched bias differed. The two exceptions came from different wordings on one schema. The same first token led to \tok{COUNT(m.id)} on the clean state and \tok{COUNT(ma.id)} on the edited state. Only \tok{ma} was a valid alias. For generated queries the detector waited for a bare \tok{COUNT} in the second projection. The one-step bias added 2.3343 logits to the alias opener, the mean margin gain on the supplied queries. An initial ungated test on 24 schemas fell from 20.8\% (20/96) to 19.8\% (19/96). Many queries already used a nonexistent column before the decision. The separate 12-schema panel in Table~\ref{tab:shared} specified the columns to reduce these errors.

Resampling whole schemas with their wordings, the 95\% bootstrap intervals for the paired change in percentage points were $+58.3$ $[44.8,71.9]$ at supplied prefixes, $-10.4$ $[-20.8,-2.1]$ on the explicit-column panel and $+14.8$ $[12.0,17.1]$ with the prompt rule. The panels used different schemas and requests. On the supplied panel the 56 gains came with no losses. On the 12-schema panel the ungated edit fixed all 15 errors on matching records and lost all 20 correct joined-row queries. On the 18-schema panel the prompt rule authorized 90 of 108 matching requests and none of the 108 joined-row requests. The model never reached the count on 52 authorized prompts. The other 38 produced 32 repairs and no losses. Banning \tok{(*)} or biasing the alias opener under the same rule reproduced every edited token on all 38.

\paragraph{Shortest paths.}
\phantomsection\label{sec:shortest-path-composition}
The original 48 prompts crossed 16 argument names and three wordings. We required a shortest valid route or the unreachable sentinel on 13 directed graphs. Each traversal condition reached 47 eligible return sites. With the traversal edit enabled, all 47 succeeded under each of three interventions at the return statement. We edited the activations, increased the score of \tok{path}, or supplied \tok{path} directly. Without the traversal edit none succeeded at those sites. The totals in Table~\ref{tab:shared} include the missed triggers, one of which already passed after the traversal edit.

On a separate test, the two edits together repaired 31.3\% of two-decision presentations (65/208). This denominator includes the presentations without a usable predecessor scaffold (0/64 repaired). On 52 of the 65 repairs, each edit alone failed. The pair spoiled all 74 correct controls. Fixed token bonuses repaired 22.6\% (47/208) and preserved all 74.

\paragraph{WikiSQL.}
\phantomsection\label{sec:wikisql-altered}
On WikiSQL \cite{zhong2017seq2sql}, we reused 30 locations from five schema contrasts with a fresh gradient toward a proposed column digit. After inspecting and replaying completed queries, we retained 0.7\% (116/15,878) of test questions.
A rule proposed a unique numerical column from the question and schema. The retrospective test required an exact clean replay and a different digit after \tok{SELECT col}. Random supports matched the count per layer and all gradient directions matched the activation-offset norm. On a separate 24-trigger sample requiring correct execution on the original table and two altered tables, a support chosen by development gradients repaired the same 25.0\% (6/24) as the shared PP support. Supplying the digit repaired 45.8\% (11/24). For a separate live pilot, we pooled 19 donor contrasts with normalized gradients under the earlier layer quotas and fixed the offsets at projected dose 1.5. On 138 tables the program intervened four times and tied native execution at 13.0\% (18/138) under the three-table criterion. Supplying the digit reached 13.8\% (19/138). The two WikiSQL supports shared six neurons.

\paragraph{Arithmetic.}
We averaged separately normalized attribution scores and donor differences on nine development errors, using seven controls during selection. The layer-8 edit at projected dose 0.125 and a mean-gradient edit in layer 13 at 0.5 each repaired 13.3\% (2/15) of completed errors at verified sites, with one common repair. The automatic policy tested up to three early close choices. Its 140 questions included one capped response, which neither edit recovered. The mean-gradient edit repaired 0\% (0/17) and lost 3.3\% (4/122) of correct answers. In a post hoc subset of seven supplied sites with both token IDs absent from the fitting decisions, the frozen layer-8 edit repaired two. Supplying the clean runner-up reproduced both repairs exactly. By comparison, the SQL edit in Section~\ref{sec:shared} fired on 14 of 48 requests during generation and selected the intended opener 11 times across four familiar IDs. Reusing the arithmetic rule on Tülu (Appendix~\ref{sec:tulu-x1}) transferred a selection procedure and required a separate fit on each problem.

\begin{table}[htbp]
\centering\small
\caption{Neuron locations in Qwen2.5-Coder-0.5B-Instruct. Bold numbers give the zero-based layer, followed by zero-based neuron indices before the down projection. Each row has 30 locations. The two WikiSQL rows distinguish a per-query gradient from the separately fitted fixed offsets.}
\label{tab:shared-neurons}
\begin{tabularx}{\linewidth}{@{}l>{\raggedright\arraybackslash}X@{}}
\toprule
Decision & Layers and neurons\\
\midrule
Count & \textbf{17} 80. \textbf{18} 1232, 3268. \textbf{19} 1414, 3032, 3141, 4172. \textbf{20} 1989, 2436, 4157. \textbf{21} 1858, 3103, 3260, 4513. \textbf{22} 364, 1697, 2965, 4585. \textbf{23} 42, 362, 762, 896, 1341, 1343, 1396, 2096, 2345, 2516, 3972, 4096.\\
\addlinespace
Traversal & \textbf{16} 1190, 2532, 3044. \textbf{18} 3002. \textbf{19} 378, 1081, 1931, 3173, 3182, 3862, 4495, 4846. \textbf{20} 6, 183, 280, 1043, 1203, 2436, 3301. \textbf{21} 365, 1591, 2645, 3475. \textbf{22} 82, 1299, 3303, 3601. \textbf{23} 1106, 3728, 3994.\\
\addlinespace
Reconstruction & \textbf{15} 423, 1301, 4225. \textbf{16} 120, 2144, 2845, 2946, 3500. \textbf{17} 1895, 4234, 4702. \textbf{18} 1451, 3984, 4339. \textbf{19} 74, 537, 3475, 3974, 4617, 4811. \textbf{20} 527, 2101, 3288, 3850, 4473, 4595. \textbf{21} 3023. \textbf{22} 247, 3138. \textbf{23} 4763.\\
\addlinespace
WikiSQL, gradient & \textbf{15} 2467. \textbf{16} 4833. \textbf{19} 710, 2692. \textbf{20} 90, 4218, 4688, 4738. \textbf{21} 2621, 3397, 4405, 4616. \textbf{22} 116, 186, 625, 771, 942, 1265, 1858, 2885, 2976, 3077, 3091, 3102, 3319, 4284, 4542, 4584. \textbf{23} 1515, 2930.\\
\addlinespace
WikiSQL, fixed & \textbf{15} 1506. \textbf{16} 3752. \textbf{19} 2198, 3654. \textbf{20} 237, 677, 2720, 4218. \textbf{21} 1272, 2844, 3297, 4206. \textbf{22} 104, 186, 640, 688, 1834, 2451, 2598, 2775, 2885, 3156, 3248, 4369, 4542, 4584, 4610, 4852. \textbf{23} 1515, 3007.\\
\bottomrule
\end{tabularx}
\end{table}

\FloatBarrier
\subsection{Earlier count and sum choices under a shared bias}
\label{sec:aggregate-bias}

We compared choices after the same seven generated tokens ending in \tok{SELECT s.id,} on Qwen2.5-Coder-0.5B-Instruct in FP32. With the earlier SQL edits enabled, the model chose \tok{SUM} on every request in Table~\ref{tab:aggregate-bias}. The 35 count errors used three wordings and the 44 requests protecting the \tok{SUM} choice used five. Of those 44, only 24 were strictly correct. The other 20 returned \tok{NULL} where zero was required. All sum requests mentioned \emph{amount} or \emph{value} and no count request did. We also checked nine count requests for which a query beginning the aggregate with \tok{SUM} was already correct. These wordings were absent from the fit but available during setting selection.

\paragraph{Choosing neurons and offsets.}
For each fitting request we differentiated the raw logit gap of \tok{COUNT} over its strongest alternative under the decoder. We averaged gradients within wordings, then across wordings within each group. Rule D subtracts the mean gradient on protected requests from the mean on errors. We retained the largest positive coordinates of this difference and scaled them together. This rule uses gradients alone. Output PP uses an activation contrast (Eq.~\ref{eq:pp}). The gradient comparison used the error mean alone. The random edit used Gaussian offsets on random neurons. Strength is the projected norm of the offsets divided by the median norm of that layer's down-projection output at the fitting decisions.

\begin{table}[htbp]
\centering\small
\setlength{\tabcolsep}{3pt}
\caption{Aggregate choices and original execution grades through EOS on Qwen2.5-Coder. The retrospective groups comprise 35 count errors, 44 \tok{SUM} choices and nine correct counts. Only 24 of the 44 original sums passed strict grading. The execution columns retain the historical checker, which accepted \tok{NULL} for zero on the other 20. Dashes denote unmeasured outcomes. Each edit lists layer, neuron count and strength. The eight-neuron edit also switched all nine correct counts to \tok{COUNT}.}
\label{tab:aggregate-bias}
\begin{tabular*}{\linewidth}{@{\extracolsep{\fill}}lrrrrr@{}}
\toprule
& \multicolumn{2}{c}{Choice} & \multicolumn{3}{c}{Original execution grade through EOS}\\
\cmidrule(lr){2-3}\cmidrule(lr){4-6}
Intervention & \tok{COUNT} (35) & \tok{SUM} (44) & Errors (35) & Sums (44) & Counts (9)\\
\midrule
Shared bias ($+3.00$ nats) & 51.4\% (18) & 100\% (44) & --- & --- & ---\\
Rule D (13, 128, $2\times$) & 51.4\% (18) & 100\% (44) & 51.4\% (18) & 100\% (44) & 44.4\% (4)\\
Rule D (13, 8, $2\times$) & 88.6\% (31) & 100\% (44) & --- & --- & ---\\
Gradient (15, 32, $0.5\times$) & 82.9\% (29) & 100\% (44) & --- & --- & ---\\
Random (11, 32, $4\times$) & 80.0\% (28) & 100\% (44) & --- & --- & ---\\
\bottomrule
\end{tabular*}
\end{table}

\paragraph{Exact bound for a shared bias.}
Let $D_x$ be the initial lead of \tok{SUM} over \tok{COUNT}. Neither token occurred in the prompt or generated history, so the repetition penalty of 1.05 left both scores unchanged. Retaining \tok{SUM} on all 44 sum requests requires $\beta_{\mathrm{COUNT}}-\beta_{\mathrm{SUM}}\le\min_j D_j=3.00785$ nats, rounded to five decimals. The 18th and 19th smallest deficits on count errors were 2.98840 and 3.03747 nats. Hence at most 18 could switch. Adding 3.00 nats to \tok{COUNT} alone attains the bound because \tok{SUM} initially beat every alternative. With 128 neurons edited, the model selected \tok{COUNT} on an error with deficit 3.32434 nats. Six of the 44 sum requests had strictly smaller leads, so any shared bias making that selection would lose at least those six \tok{SUM} choices.

Restricting protection to the 24 strictly correct queries changes the action bound from 18 to 32 of 35. Neither Rule D setting in Table~\ref{tab:aggregate-bias} exceeds this second bound. The 128-neuron setting still illustrates opposite shifts across requests, and it spoiled five of the nine initially correct counts.

The same preceding comma edit had fired on 31 of the errors and 20 of the 44 sum requests. Within that subset, the eight-neuron edit switched 87.1\% (27/31) of the errors while keeping all 20 sums. The best shared bias preserving those choices switched 45.2\% (14/31).

\paragraph{Checking the same two scores.}
The recorded margin for \tok{COUNT} compares it with the strongest alternative after the edit. Its gain equals the change in the \tok{COUNT} minus \tok{SUM} gap less the amount by which the strongest alternative exceeds \tok{SUM}. The gain therefore bounds the pairwise change from below, with equality whenever \tok{SUM} remains the strongest alternative. For the 128-neuron edit the smallest gain on an error was 1.13 nats. On all 44 sum requests, \tok{SUM} remained the winner and the gap fell by at least 0.84 nats.

\FloatBarrier
\subsection{Earlier error-selected OLMo audit}
\label{sec:late-audit}

On 32 selected OLMo errors (202 applications of edits, 64 sites), copying the observed word on clean differed from the edited response on 38 continuations, 20 extracted answers and six coherent grades. AP succeeded at ten sites on eight questions. Copy recovered eight sites on seven questions. Adding tested direct routes reached nine sites on all eight. Direct routing repaired 20 questions in 126 releases. These searches allowed repeated attempts and unequal budgets.

We froze 26 delayed records (16 sites, 13 questions) for replay at the archived budgets. Eight missed clean top-five score parity. Full prefill recovered scores but missed all eight offset norms and four edited traces, excluding these records both ways. The verified 18 (8/16 primary and ten repeats) covered ten sites on eight questions, with seven clean and three additional edited BF16 top-score ties.

One override at first divergence matched all 18 edited suffixes forward and 16 clean suffixes in reverse, always matching answers and EOS status. The 72 releases contained 18 distinct responses, all confirmed by independent masked model review. Three forward repairs covered drawing (6754, directly supplying the answer 5) and two egg-sales records (4605, primary and repeat). Both reverse mismatches diverged on egg sales at zero-based response offset 73.

On egg sales, the model generated 12 more unchanged tokens after the edit at position 25. At offset 37, supplying \tok{she} for \tok{there} corrected two-week proceeds from \$24 to \$20. It failed at offset 14. The later margin rose from $-0.03125$ to $+0.03125$ nats. All 24 Gaussian controls matched neurons, projected norm within 2\% and history. Six reproduced the repair, 15 tied and decoded \tok{there}, three favored \tok{there}. One masked arithmetic review covered these controls.

\subsection{External steering comparison}
\label{sec:external}

We reran the released AdaRAS procedure \cite{dong2026adaras} on the authors' 23 AIME-24 test problems after excluding seven probe examples. We used greedy decoding on Qwen3-1.7B (\texttt{70d244cc}, code \texttt{bffc2e36}) with a 32,768-token budget and removed the pilot's two-hour limit. The released threshold triggered repeated 50-neuron steering on 14 problems.

Key matches rose from 13 to 14 (published 11 to 14). Two gains and one loss missed the replay requirement of three repairs and positive net change. EOS completions rose from 18 to 22 and tokens fell from 404,300 to 342,641. Two masked reviewers agreed on all keys and 35/37 distinct coherence grades. Their coherent totals went from nine to eight and nine to ten, respectively. Masked adjudication gave nine to eight.

\subsection{A retrospective probe of when to stop}
\label{sec:probe}

At 244 retrospectively selected Qwen3.5-2B positions we measured a fixed edit's effect on the margin for ending private reasoning without generating edited tokens. Separate equal-budget runs forced closure or continued. Closing alone yielded a correct answer through EOS at 136 positions. The other 108 tied, with no losses. For distinguishing gains from ties, margin change gave ROC AUC 0.767 versus 0.693 for the retrospectively sign-reversed clean margin (strongest rival minus closing token). The difference was 0.074 (descriptive paired 95\% bootstrap interval $[0.009,0.144]$, 2,000 resamples).

\subsection{Rechecking and closing on GSM8K}
\label{sec:recheck}

\paragraph{Two positions in the same response.}
For GSM8K test 363, the late prefix (1,205 tokens) extends the early prefix (969) by 236 clean tokens. The same 16 layer-14 offsets at projected norm 8 changed the closing margin from $-2.66$ to $+2.31$ nats early and $-17.17$ to $-9.52$ late. Early closure gave six hours in 230 tokens. At the late prefix a star displaced \tok{Wait}, yet a differently tokenized \tok{Wait} immediately followed and the model capped at 384. Matched biases reproduced both releases by increasing the closing score early and suppressing \tok{Wait} to match the star gap late. At the early cut with a 512-token budget, a random direction also gave the correct answer, seven tokens later.

\paragraph{Returning to a check.}
Of 12 stored traces, two showed a recurring check with identifiable early and late positions (GSM8K train 5889 and 6274). We supplied equal-length cues to make progress or review the quantities, without an activation edit. On the late flower-bed prefix (6274), the progress cue led to the correct subtotal of 376 after 134 free tokens. The following response included 358 consecutive tokens identical to the checking response, including five repetitions of a 69-token sequence. Both arms reached the 512-token cap. We observed a return to the same issue while the two histories remained distinct.

\paragraph{A useful correction.}
On four questions chosen after inspecting native solutions, we supplied the closing token before and after a correction. On three, both closures succeeded. On the fourth (GSM8K test 1124), the model corrected who gave whom seven items. The forced public answer changed from 56 to the correct 64 even as the closing margin fell from $-11.23$ to $-12.66$ nats. This difference persisted under the shorter common remaining budget. All eight unforced continuations capped.

\paragraph{Delivery under a budget.}
We set aside a 100-question pilot from the official GSM8K test split and searched the other 1,219 archived traces for an intervention position. Correct public endings rose from 20.9\% (255) to 35.8\% (436) with the adaptive edit. It recovered 190 responses that had reached the token limit, lost nine correct answers to that limit and repaired none of the seven wrong completions.

We compared four policies, including clean replay, at the selected prefixes on 244 questions, taking every fifth question in hash order (Table~\ref{tab:stopping-prefixes}). The original responses had 51 correct endings. In clean replay two correct responses capped and one cap became correct. Of the six gains from adaptive AP over matched bias, four followed the same initial token and two followed different initial tokens. One bias cap became a wrong completion.

\begin{table}[htbp]
\centering\small
\caption{Delivery after the selected prefix on 244 GSM8K questions. Correct and wrong answers terminate within the shared token budget. Capped responses reach the limit without EOS.}
\label{tab:stopping-prefixes}
\begin{tabular}{@{}lrrr@{}}
\toprule
Policy & Correct & Wrong & Capped \\
\midrule
Clean replay & 50 & 2 & 192 \\
Adaptive activation edit & 88 & 4 & 152 \\
Bias matched to the closing margin & 82 & 3 & 159 \\
Supplied closing token & 186 & 42 & 16 \\
\bottomrule
\end{tabular}
\end{table}

\FloatBarrier
On a different matched subset of 410 questions, closing at a fixed cutoff of 1,487 thinking tokens delivered 337 correct answers against 149 for the adaptive edit. The cutoff preserved all 149 and used 5,741 fewer response tokens, with 39 wrong endings against six. The two subsets share 82 questions. The margin probe in Appendix~\ref{sec:probe} uses the 244 selected prefixes.

The study by \citet{huang2026single} generated new responses from the prompts for 229 GSM8K stopping questions. All 229 belong to both our 1,219-question sweep and our 410-question cutoff comparison. Of these, 46 also appear among the 244 selected prefixes. Our native run delivered 51 correct answers on the 229 questions and their clean run delivered 52, with 44 correct in both. Each study compares its interventions with its own paired baseline.

\FloatBarrier
\end{document}